\documentclass[letterpaper, 10 pt, journal, twoside]{IEEEtran}
\usepackage{amsthm}
\usepackage{amsmath,amsfonts,amssymb}
\usepackage{algorithm,algpseudocode,algorithmicx}
\usepackage{array}
\usepackage{textcomp}
\usepackage{stfloats}
\usepackage{url}
\usepackage{verbatim}
\usepackage{graphicx, subfigure}

\usepackage{multicol}
\usepackage{multirow}
\usepackage{booktabs}
\usepackage{float}
\usepackage{cite}
\usepackage{siunitx}
\usepackage{tikz}
\usepackage{enumitem}
\usepackage[hidelinks]{hyperref}
\usepackage{colortbl}
\usepackage{threeparttable}
\usepackage{csquotes}

\hypersetup{
	pdftitle={Kinematically Constrained Marching for Optimal Reeds--Shepp Nonholonomic Path Planning on 2-D Cartesian Grids},
	pdfauthor={Ibrahim Ibrahim, Wilm Decré, and Jan Swevers},
	pdfsubject={Accepted author manuscript; DOI: 10.1109/TRO.2026.3695992}
}

\usepackage{orcidlink}
\usepackage{eso-pic}
\usepackage{everypage}
\usepackage{gensymb}
\usepackage{siunitx}

\DeclareMathOperator{\atantwo}{atan2}

\newtheorem{proposition}{Proposition}

\newcolumntype{E}{>{\columncolor{lightgray}}c}
\newcolumntype{F}{c}

\begin{document}

\AddToShipoutPictureFG*{%
	\AtTextLowerLeft{%
		\raisebox{-31pt}{\parbox[b]{\textwidth}{\footnotesize
			\copyright\ 2026 IEEE. Personal use of this material is permitted. Permission from IEEE must be
			obtained for all other uses, in any current or future media, including
			reprinting/republishing this material for advertising or promotional purposes,
			creating new collective works, for resale or redistribution to servers or lists,
			or reuse of any copyrighted component of this work in other works.}}%
	}%
}

\title{Kinematically Constrained Marching for Optimal Reeds--Shepp Nonholonomic Path Planning on 2-D Cartesian Grids}

\author{Ibrahim Ibrahim\,\orcidlink{0000-0001-6840-558X} \emph{Student Member, IEEE},
	\and
	Wilm Decré\,\orcidlink{0000-0002-9724-8103} \emph{Member, IEEE},
	\and
	Jan Swevers\,\orcidlink{0000-0003-2034-5519}

	\thanks{Manuscript received December 3, 2025; revised March 5, 2026; accepted April 22, 2026. This paper was recommended for publication by Associate Editor D. Panagou and Editor J. O'Kane upon evaluation of the reviewers' comments. This work has been carried out within the framework of Flanders Make's SBO project ARENA (Agile \& REliable NAvigation). (Corresponding author: Ibrahim Ibrahim.)}
	\thanks{The authors are with the MECO Research Team, Department of Mechanical Engineering, KU Leuven, 3001 Heverlee, Belgium, and also with Flanders Make@KU Leuven, 3000 Heverlee, Belgium. (e-mail: ibrahim.ibrahim@kuleuven.be; wilm.decre@kuleuven.be; jan.swevers@kuleuven.be).}
	\thanks{This article has supplementary downloadable material available with the version of record.}
	\thanks{Accepted author manuscript. \emph{IEEE Trans. Robot.}, vol.~42, pp.~2215--2230, 2026. \href{https://doi.org/10.1109/TRO.2026.3695992}{DOI: 10.1109/TRO.2026.3695992}.}}

\markboth{IEEE Transactions on Robotics. Accepted Author Manuscript, 2026}
{Ibrahim \MakeLowercase{\textit{et al.}}: Kinematically Constrained Marching for Optimal Reeds--Shepp Nonholonomic Path Planning}

\maketitle

\begin{abstract}
	We present an effective solution for computing locally optimal Reeds--Shepp distances and paths for kinematically-constrained vehicles in environments represented as obstacle-rich 2D Cartesian occupancy grids, addressing the reliance of current methods on discretization and approximation techniques. Our solution leverages a visibility-based marching architecture with continuous analytical expressions for propagating the Reeds--Shepp distance function. We introduce a model to identify reachable and unreachable regions for Reeds--Shepp vehicles, accompanied by a comprehensive representation of the Reeds--Shepp distance function in both cases. Unlike existing approaches, our method computes locally optimal distances and smooth paths globally without discretizing vehicle orientations, motion primitives, or the PDE, and without gradient descent (GD) backtracking, ensuring both accuracy and computational efficiency. Extensive simulations in various environments demonstrate effective improvements over state-of-the-art methods, particularly in complex obstacle-rich scenarios. To facilitate adoption, we provide an open-source solver implemented in C++.
\end{abstract}


\section{Introduction}

\IEEEPARstart{P}{lanning} kinematically-feasible paths for nonholonomic vehicles in obstacle-dense environments is one of the building blocks of autonomous navigation systems. Among these vehicles, car-like robots are particularly significant due to their prevalence in industrial applications such as autonomous driving, warehouse automation, and mobile robotics. These robots are governed by kinematic constraints --- such as limited turning radii and constrained velocities --- that restrict their motion to certain directions and velocities, making path planning challenging.

To address these challenges, specialized algorithms have been developed that account for the unique motion constraints of car-like robots. Traditional path planning algorithms, such as $A^\ast$ and Dijkstra, are not directly applicable because they assume holonomic fully-controllable motion in Euclidean space. Instead, many approaches model car-like robots using the Reeds--Shepp model~\cite{Reeds1990}, which represents motion as a sequence of primitives composed of straight lines and circular arcs. Among the most commonly used planners for nonholonomic vehicles are state lattice~\cite{Pivtoraiko2005EfficientCP} and Hybrid $A^\ast$ based~\cite{Dolgov2008PracticalST} planners. While effective, both of these approaches are limited by discretization and approximation techniques. State lattice planners discretize the state space into a lattice, which leads to suboptimal paths due to the finite resolution of orientation sampling. Hybrid $A^\ast$, though more flexible, still relies on discretization and heuristics, resulting in computational tradeoffs and suboptimal solutions. These limitations make both methods unable to fully address or solve the problem of optimal path planning in complex environments.

\begin{figure}[t]
	\centering
	\begin{subfigure}{}
		\includegraphics[width=4.15cm]{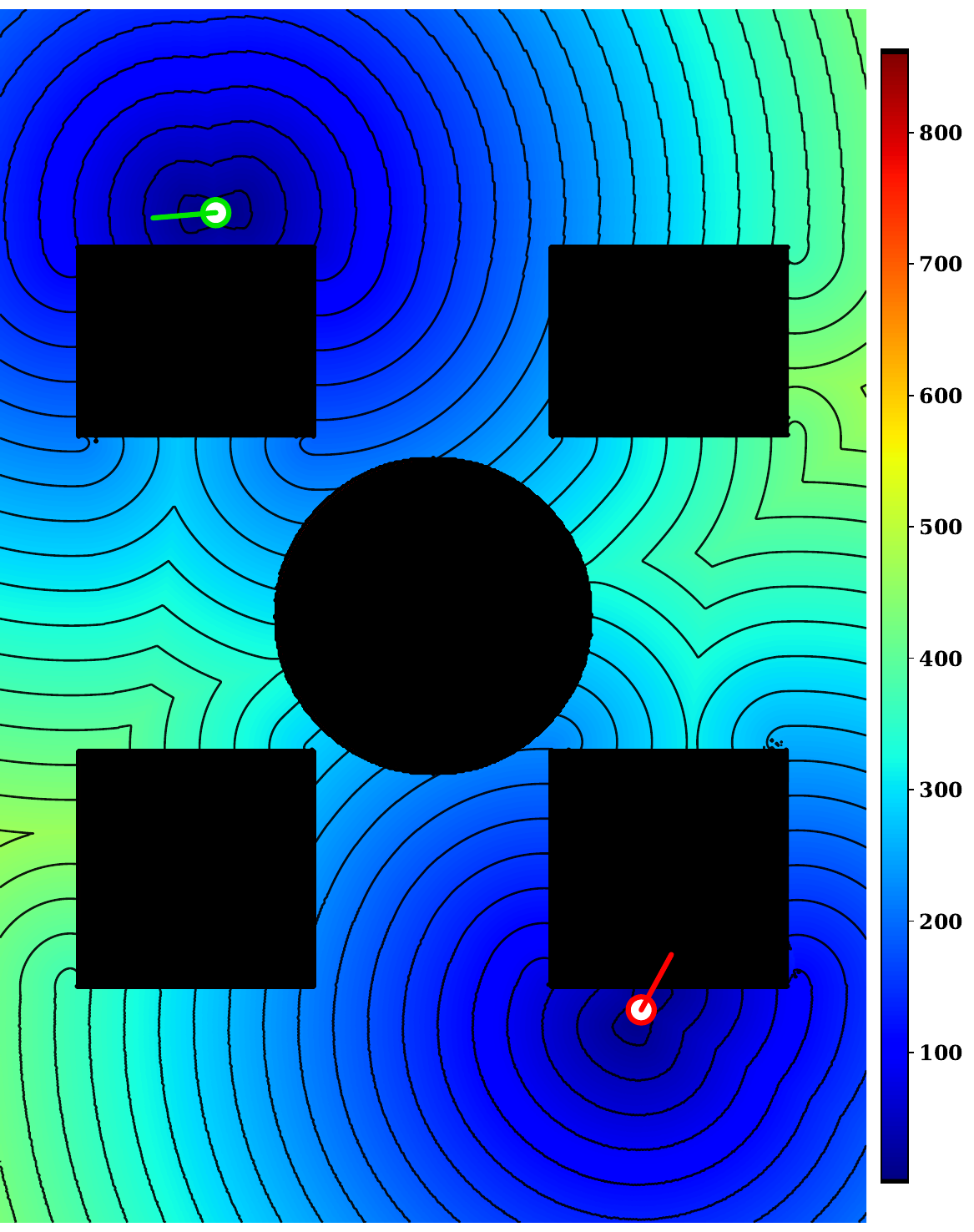}
	\end{subfigure}\hfil
	\begin{subfigure}{}
		\includegraphics[width=4.25cm]{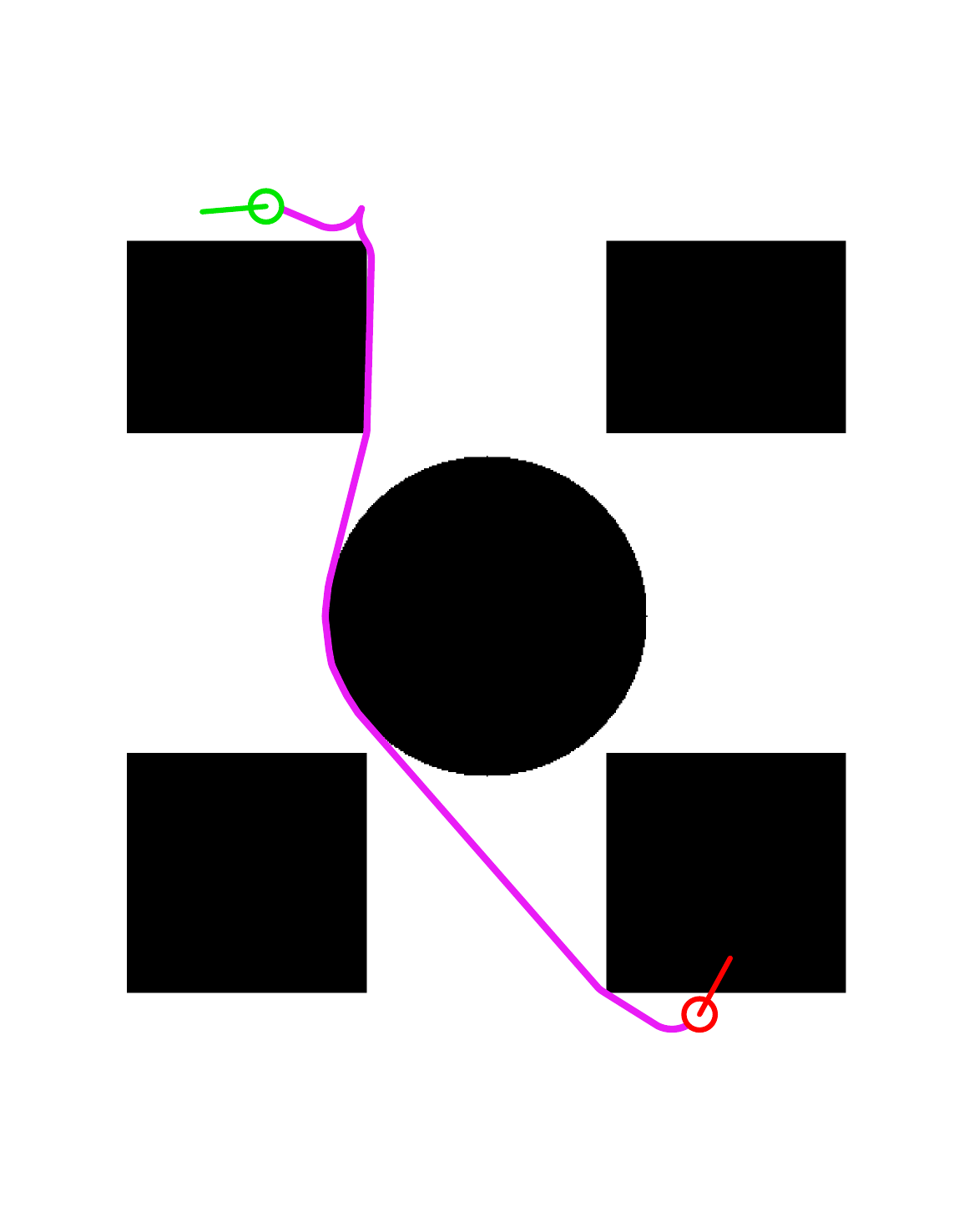}
	\end{subfigure}\hfil
	\caption{Sample result of kinematically-constrained marching on a $551 \times 771$ grid using the proposed approach. The process starts from two random configurations: start (green) and goal (red). Marching continues until the entire grid is covered or the waves meet. The colorbar shows the computed shortest Reeds--Shepp distance, and obstacles are marked in black. Contour lines represent the level sets of the distance function. The optimal path, composed of Reeds--Shepp motion primitives, is shown in magenta on the right. Minimum turning radius: $r = 20$ units.}\label{fig:marching_sample}
\end{figure}

Other approaches, such as Probabilistic Roadmaps~\cite{Kavraki1996Probabilistic} and Rapidly-exploring Random Trees~\cite{LaValle1998RapidlyexploringRT}, sample the configuration space and connect samples to form a roadmap. While these methods are effective in high-dimensional spaces, they lack guarantees of finding the optimal path and often struggle in environments with narrow passages or limited roadmap connectivity. Optimization-based methods, including trajectory optimization and model predictive control, can compute optimal paths but are computationally expensive due to the highly nonlinear and non-convex nature of the problem.

A particularly intriguing alternative involves adapting the Fast Marching Method (FMM) to the anisotropic Reeds--Shepp distance function. However, such methods suffer from several key limitations, as noted by Ibrahim et al.~\cite{ibrahim2024exact}. These approaches rely on coarse discretization techniques that produce only approximate solutions to the Partial Differential Equations (PDE) governing the propagated distance function. Additionally, they use discretized GD for backtracking, which often results in suboptimal paths and significant computational overhead. Furthermore, it has been shown that performance of such methods deteriorates as the complexity of the environment increases.

Lastly, learning-based methods, such as deep reinforcement learning, have shown promise in navigating complex environments but face challenges such as the need for extensive training data and difficulty generalizing effectively to unseen environments and conditions~\cite{REDA2024104630}.

As it stands, no single method in the literature fully addresses all the challenges of kinematically-constrained path planning for nonholonomic vehicles. To this end, we propose a practical solution that combines the strengths of existing methods while overcoming their limitations. In our formulation, the workspace is a standard 2D Cartesian occupancy grid, and grid cells serve only as sampling locations at which we evaluate a continuous Reeds--Shepp distance function. The vehicle’s configuration space and the Reeds--Shepp model itself remain continuous; we do not discretize orientations or the governing PDE, in contrast to lattice-based and FMM-type methods. Our approach computes optimal Reeds--Shepp distances and paths from one or more starting configurations (a configuration is defined as a position and orientation) to all other grid cells. Additionally, it plans optimal Reeds--Shepp paths between any two configurations, as illustrated in Fig.~\ref{fig:marching_sample}.

Our method builds on the marching architecture presented in~\cite{ibrahim2024exact} and evaluates the Reeds--Shepp distance function using continuous analytical expressions rather than approximate or discretized solutions. We employ two mathematical models: one for grid regions that are directly reachable from the starting configuration and another for regions that are not. To distinguish between these regions, we adapt the curvilinear visibility solution from~\cite{ibrahim2024efficient} to determine whether a position can be reached by a Reeds--Shepp vehicle following its shortest-distance motion from the starting configuration.

For directly reachable (free-space) regions, we use the accelerated algorithms introduced in~\cite{ibrahim2025accelerated} to efficiently compute shortest distances and paths. For occluded regions, we strategically place pivots, i.e., grid cells that the vehicle is constrained to pass through while performing a turning maneuver, to enable access to previously unreachable positions. These pivots are restricted to grid-cell centers due to the occupancy-grid representation of the workspace, but the vehicle’s orientations and path segments between pivots remain continuous. They are positioned to minimize the total path length from the starting configuration, passing through the pivots, to the final configuration. The vehicle’s path through each pivot is mathematically modeled as a distance function, and a few iterations of GD are applied to optimize the turning angle at the pivot and achieve the shortest possible path.

Our proposed method addresses the key limitations of existing approaches by computing one-to-all optimal Reeds--Shepp distances and smooth paths on 2D Cartesian grids. Specifically, it provides local optimality guarantees, mitigates discretization-induced inaccuracies, and eliminates the need for GD backtracking, all while preserving computational efficiency. We validate its effectiveness through extensive simulations in various environments, comparing it to state-of-the-art methods.

In summary, our contributions include:
\begin{itemize}
	\item An efficient visibility-based model for identifying reachable and unreachable regions in 2D Cartesian occupancy grids for Reeds--Shepp vehicles.
	\item A comprehensive representation of the Reeds--Shepp distance function using continuous analytical expressions in both free space and occluded space, together with a formal proof of local optimality guarantees.
	\item A method for computing locally optimal Reeds--Shepp distances and paths from one or more starting configurations to all other grid cells, or between arbitrary configurations, without discretizing vehicle orientations, motion primitives, or the PDE, and without GD backtracking, with linear marching and path query complexities.
	\item Extensive numerical simulations demonstrating the effectiveness of the approach in diverse environments, including robustness experiments on noisy and SLAM-derived occupancy grids, scalability tests on maps up to $2000 \times 2000$ cells, and benchmark comparisons against both discretization-based planners (Smac and Hybrid $A^\ast$ in ROS2/Nav2) and a sampling-based Reeds--Shepp RRT$^\ast$ planner implemented with the Open Motion Planning Library.
	\item An open-source C++ solver implementation, facilitating adoption and reproducibility, available at \\ \textbf{\emph{\url{https://github.com/IbrahimSquared/reeds-shepp-marching}}}.
	\item A discussion on the limitations of the current implementation and potential directions for future research.
\end{itemize}



\section{Related Work}\label{sec:related_work}
State lattices were introduced by Pivtoraiko and Kelly~\cite{Pivtoraiko2005EfficientCP} as a framework for formulating nonholonomic motion planning as a graph search problem. The state lattice discretizes the set of all reachable configurations at a given resolution, with edges representing transitions between states enabled by predefined motion primitives. The challenge lies in designing a minimal set of motion primitives that can reconstruct any path within the lattice. State lattice planners rely on discretized increments, with the number of increments (e.g., $16$ orientations at $22.5\degree$ intervals) defining the resolution of the discretized space. Consequently, the planner operates on a discrete subset of the continuous space, which can result in suboptimal paths when the optimal path requires orientations not represented in the lattice. This trade-off between resolution and computational efficiency affects both path quality and performance.

In contrast, Hybrid $A^\ast$ planners, introduced in~\cite{Dolgov2008PracticalST}, dynamically generate motion primitives based on the current state of the system rather than predefining all possible orientations. Within each grid cell, states that fall into the same $(x, y)$ location are merged or pruned, retaining only the most cost-efficient configuration. Search algorithms like $A^\ast$ are guided by heuristics to find non-smooth control actions, leading to precision and steering challenges. To improve accuracy, Reeds--Shepp analytic expansions are used at select nodes, followed by local nonlinear optimization, smoothing, and non-parametric interpolation. Hybrid $A^\ast$ heavily relies on discretization, approximation techniques, and heuristics, resulting in suboptimal paths.

Many variations have been introduced since then. More recently, Wen et al.~\cite{Wen2022CLMAPF} introduced Car-Like Conflict-Based Search (CL-CBS), an efficient solver for multi-agent path finding for car-like robots. CL-CBS applies a body conflict tree to address collisions considering the shape of agents. It also includes a new algorithm, Spatiotemporal Hybrid-State $A^\ast$, as the single-agent path planner to generate paths satisfying both kinematic and spatiotemporal constraints. The authors demonstrate the effectiveness of their approach in various scenarios, including complex environments with multiple agents and obstacles. However, this method inherits the limitations of Hybrid $A^\ast$.

The current open-source state-of-the-art kinematically feasible planner for mobile and surface robots that is implemented in the ROS2 navigation framework, Nav2, is Smac Planner, introduced by Macenski et al.~\cite{macenski2024smac}. Smac Planner is an openly available search-based planning framework with multiple algorithm implementations including $2D-A^\ast$, Hybrid $A^\ast$, and state lattice planners.

FMMs were first introduced by Sethian~\cite{Sethian1996Marching} as a numerical technique for solving the Eikonal equation, which describes the evolution of a front propagating with a speed that depends on the local geometry. FMMs are widely used in computer graphics, computer vision, and robotics for solving various path planning problems, but they are particularly effective for computing shortest paths in environments with complex geometries and obstacles. They are limited by discretization techniques that produce only approximate solutions to the PDE governing the propagated distance function. Moreover, such a marching method is limited by the isotropic nature of the distance function it computes, which is not suitable for nonholonomic vehicles.


Several anisotropic FMMs have been proposed to address this limitation, including those by Mirabeau et al.\cite{Mirebeau2018fast} and Duits et al.\cite{Duits2017ReedsShepp}. Mirabeau et al.\@ design monotone, causal discretizations of the Hamilton-Jacobi-Bellman PDEs in a three-dimensional domain, using sparse, adaptive, and anisotropic stencils constructed via lattice geometry. Duits et al.\cite{Duits2017ReedsShepp} minimize a functional combining curvature and length penalization, computing distance maps with highly anisotropic Finsler metrics approximating Reeds--Shepp distances. Shortest paths are then obtained through GD on the distance map. While effective and extendable to 3D images, these methods remain constrained by their discretization techniques, GD backtracking steps, and tunable parameters that affect stencil shapes, distance accuracy, and path smoothness. Furthermore, there are no currently available open-source implementations of such anisotropic FMMs for robotics applications.

Two-dimensional visibility --- the ability to reach one point from another without colliding with obstacles, through linear, curved, or curvilinear motion --- is a fundamental concept in the proposed framework and crucial for many robotics applications. In 2024, Ibrahim et al.~\cite{ibrahim2024efficient} introduced an efficient visibility solution that poses visibility as a transportable quantity, which is efficiently propagated from a starting position to all other grid cells. This method is based on a first-order upwind scheme for the advection equation, a linear first-order hyperbolic partial differential equation. It is extended in this paper to represent curvilinear visibility, modeling the shortest distance motion of Reeds--Shepp vehicles.

Ibrahim et al.~\cite{ibrahim2024exact} introduced an exact solution for computing globally optimal one-to-all piecewise linear paths using the VBM architecture. The method uses continuous analytical expressions to propagate the Minkowski distance function, which represents the shortest distance between two points in the presence of obstacles. Rather than marching with discretized stencils, it pivots the Minkowski distance function based on the visibility solution. Ibrahim et al.~\cite{ibrahim2025accelerated} also introduced an accelerated algorithm for evaluating Reeds--Shepp distance in free space, achieving over an order of magnitude speedup compared to state-of-the-art methods. The algorithm reduces the minimal set of viable path types and, unlike state-of-the-art methods, evaluates only one path type per query instead of all 46. This is made possible by a new, simpler, and more geometrically intuitive partitioning of the configuration space. The authors also present the Underspecified algorithm, which computes the shortest distance and path between a starting configuration and a final configuration where only the position is specified.

\section{Kinematically-Constrained Visibility-based Marching}\label{sec:K-VBM}
\subsection{High-Level Recipe}\label{subsec:high_level_recipe}
The methodology for computing one-to-all kinematically feasible optimal Reeds--Shepp distances and paths follows a structured sequence of steps. For the case of a single starting configuration, the process begins by computing the visibility of the Reeds--Shepp vehicle. Visibility refers to the set of grid cells directly reachable under the vehicle's kinematic constraints, without requiring additional maneuvers or intermediate turns. This is achieved using an adapted version of the visibility solution from~\cite{ibrahim2024efficient}. Further details about this step are provided in Section~\ref{subsec:RS_visibility}.

Once the directly reachable regions are identified, the next step is to place pivots --- intermediate turning points --- to enable the vehicle to maneuver into previously unreachable regions. These pivots effectively link the unreachable regions to the starting configuration. In this work, a pivot is a fixed grid cell $p \in \mathbb{R}^2$ (a pixel in the 2D Cartesian grid) that the vehicle is constrained to pass through while executing a turning maneuver. Many different paths can share the same pivot position $p$, but each path is allowed to use its own turning maneuver as it passes through $p$. For a given path, we associate the pivot with a pivot configuration $c_p = (p, \theta_p)$, where $\theta_p$ is the vehicle heading at the moment it passes through $p$.

The turning maneuver at a pivot is modeled as a circular arc of fixed turning radius $r$. The heading $\theta_p$ at the pivot defines the tangency direction of this arc and, consequently, the center of the circle along which the vehicle turns. In other words, $\theta_p$ determines where along the circle the vehicle starts and ends its turn when passing through $p$.

We refer to $\theta_p$ as the turning angle at the pivot $p$. Different target cells reachable through the same pivot induce different optimal turning angles, even though they all share the same pivot position. To obtain the shortest path from the starting configuration to each target cell, we treat $\theta_p$ as a continuous optimization variable and minimize the corresponding Reeds--Shepp distance with respect to $\theta_p$ via GD. The analytic expressions for this distance function and the motion model are detailed in Section~\ref{subsec:RS_distance}.

These two steps --- computing visibility and determining pivot-based motions --- are executed simultaneously in an iterative manner using a marching algorithm, which processes grid cells one at a time based on minimum distance, leveraging a priority queue. More information about this process can be found in Section~\ref{subsec:RS_marching}. During the marching process, a hierarchical structure is built, enabling efficient path queries from the starting configuration to any grid cell. Each grid cell stores information about the pivots that connect it back to the starting configuration. Section~\ref{subsec:RS_marching} details this optimal path extraction process. The resulting trajectory is smooth, composed of Reeds--Shepp motion primitives, and can be exported as a JSON file for integration into robotics systems.

In scenarios where two configurations are specified instead of one, the methodology extends naturally. Two expanding waves are initiated --- one from each configuration --- and the process continues until the waves meet. At their intersection, the optimal path connecting the two configurations is reconstructed using the hierarchical structure built during the marching process.

Collision checking in our implementation is carried out using a circular envelope centered at the robot's position. The occupancy grid is pre-inflated by the radius of this envelope, so that the planner effectively operates in the configuration space obtained by the Minkowski sum of the environment obstacles and the robot's circular footprint. This modeling choice is an implementation detail rather than a limitation of the proposed scheme: the marching algorithm itself does not depend on the particular footprint shape and only requires a binary occupancy representation of free space. For non-circular convex footprints (e.g., rectangular or polygonal bases), two practical options are possible: (i) a single conservative 2D inflation that guarantees clearance for all orientations, or (ii) orientation-dependent footprint checks during primitive validation. In option (ii), each candidate local primitive is sampled at a small set of poses, and each sampled pose is collision-checked using a precomputed footprint stencil corresponding to the sampled heading (or nearest heading bin). This heading index is used only for collision lookup; it does not discretize the Reeds--Shepp distance model nor the continuous optimization variable $\theta_p$ used in the pivot update. In this work, a circular envelope is adopted for simplicity and because it is a common approximation for mobile robots in practice. For elongated platforms in narrow environments, it yields a conservative free space.

\subsection{Reeds--Shepp Visibility}\label{subsec:RS_visibility}
The visibility solution presented in~\cite{ibrahim2024efficient} treats visibility as a transportable quantity and advects it according to a vector field that governs the evolution of the PDE, employing an upwind scheme. This vector field can be adapted to transport visibility through curvilinear paths, in particular Reeds--Shepp geodesics --- the shortest distance motion of Reeds--Shepp vehicles without additional maneuvers or pivots. For each grid cell, the angle $\Omega$ is computed such that the resulting Reeds--Shepp path from the starting configuration $c_{0} = (p_{0}, \theta_{0})$ to the final configuration $c_{f} = (p_{f}, \Omega)$ is the shortest possible. Angle $\Omega$ is a function of the turning radius $r$ of the Reeds--Shepp vehicle and is rotationally invariant with respect to the vehicle's frame of reference (pointing $90^\circ$ North), so it may be computed once and stored for reuse --- memoization. Upon vehicle rotations, the angle is extracted from the memoized table using spherical interpolation.

\begin{figure}[t]
	\centering
	\begin{subfigure}{}
		\includegraphics[width=4.25cm]{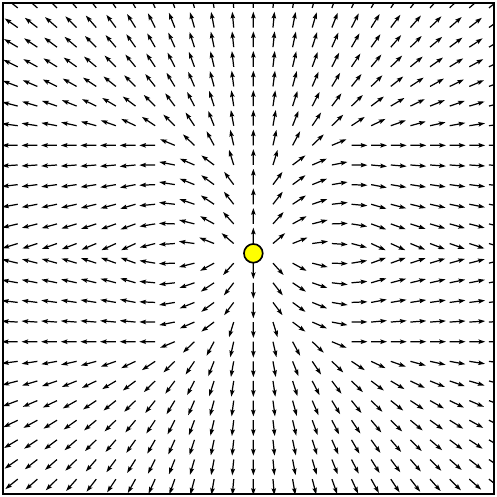}
	\end{subfigure}\hfil
	\begin{subfigure}{}
		\includegraphics[width=4.25cm]{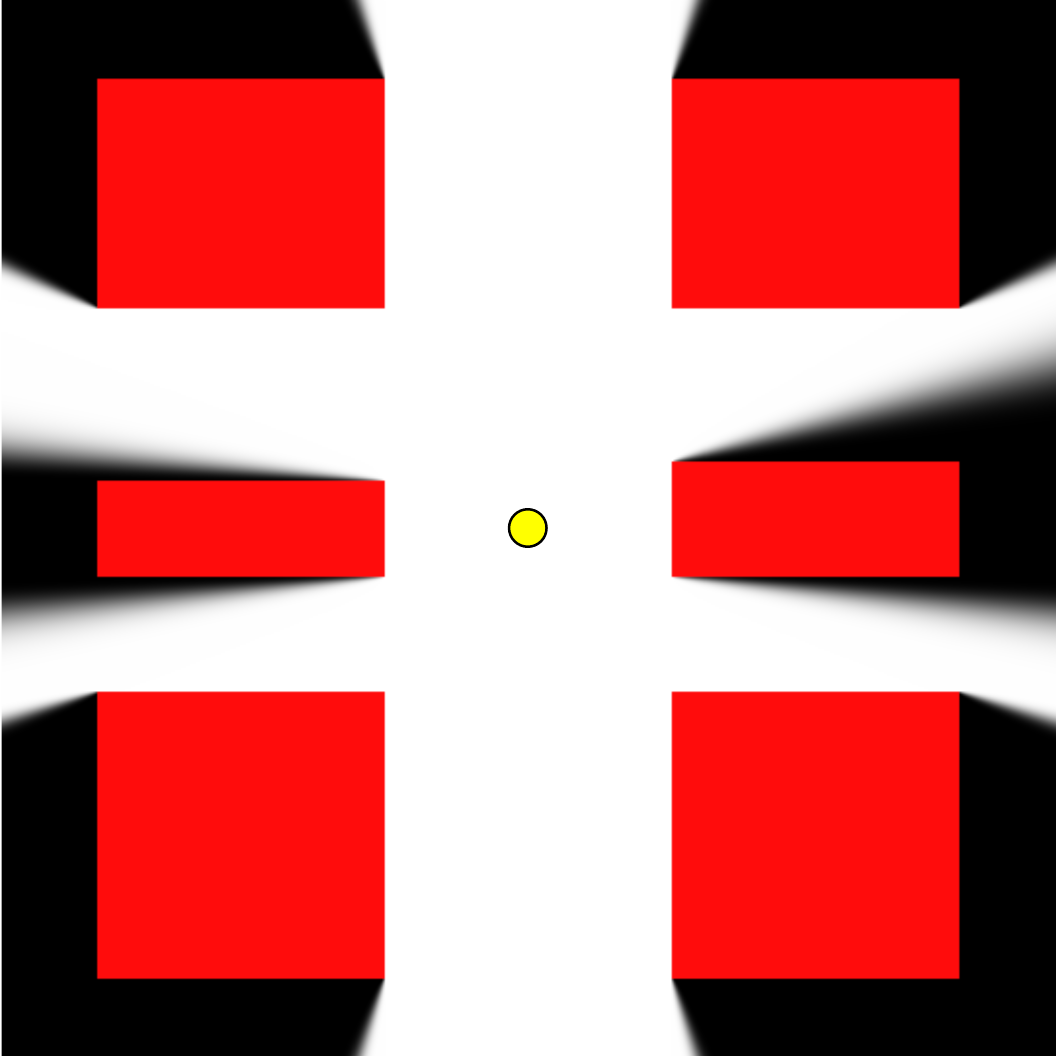}
	\end{subfigure}\hfil
	\caption{Sample vector field that governs the evolution of the PDE that transports the Reeds--Shepp visibility. This vector field is a function of the turning radius $r$. To the right we illustrate the resulting Reeds--Shepp visibility map of a vehicle centered at the yellow dot (pointing $90^\circ$ North), with obstacles shown in red, the reachable regions in white, and unreachable regions in black.}\label{fig:RS_visibility}
\end{figure}

The components of the vector field at each grid cell are computed as the fundamental vector components (e.g., i and j), with each vector oriented according to the unique angle $\Omega$ assigned to the corresponding grid cell $(x, y)$. An example vector field is shown in Fig.~\ref{fig:RS_visibility} on the left, while a sample Reeds--Shepp visibility map computation is illustrated on the right of the same figure. Special attention is given to ensure that the Courant-Friedrichs-Lewy (CFL) condition is satisfied, which is essential for the stability of the numerical scheme. Further implementation details, including how visibility is transported along the vector field directions, how the CFL condition is enforced, and how the vector field is computed from $\Omega$, can be found in the open-source solver.

\subsection{Analytic Reeds--Shepp Turning Distance Functions}\label{subsec:RS_distance}
For the directly reachable space, the Reeds--Shepp distance function is computed using the free-space accelerated algorithms introduced in~\cite{ibrahim2025accelerated}. This distance function can also be precomputed (memoized) for a given turning radius $r$ offline and stored in a table for reuse. Upon rotations, bilinear interpolation is used to extract the distance values from the table.

For regions that are initially unreachable due to obstacles, we introduce pivots --- strategically placed intermediate points that allow the vehicle to maneuver through constrained spaces. These pivots serve as connection points, linking otherwise unreachable regions to the start configuration. To ensure the shortest possible path through a pivot, the vehicle’s turning motion is mathematically modeled. The key challenge is determining the optimal turning angle at the pivot, which dictates when and how the vehicle must turn to minimize travel distance. This is formulated as an optimization problem over a distance function, where GD is applied to iteratively refine the turning angle until a locally optimal maneuver is obtained.

\begin{figure}[t]
	\centering
	\includegraphics[width=8.5cm]{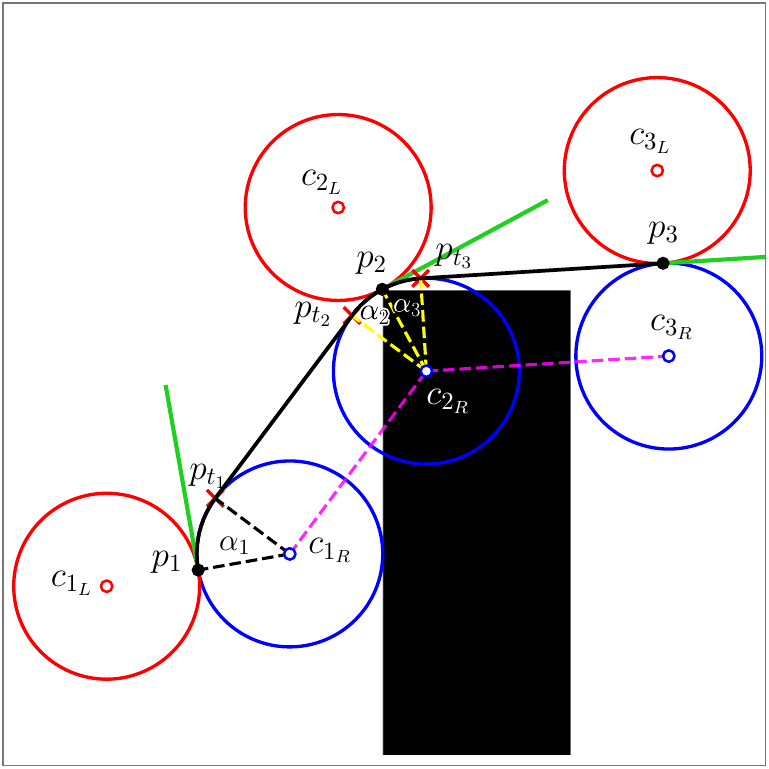}
	\caption{Consider a scenario where the vehicle begins at configuration $c_{1} = (p_{1}, \theta_{1})$ and must maneuver to position $p_{3}$ via the pivot point $p_{2}$. The centers of the right-hand and left-hand turning circles of the vehicle are denoted as $c_{i_{R}}$ and $c_{i_{L}}$, illustrated in blue and red, respectively. Points of tangency, where an arc primitive begins or ends, are labeled as $p_{t_{i}}$. The angle of an arc primitive $i$ is represented by $\alpha_{i}$. The green lines indicate the vehicle's orientation at positions $p_{i}$. The optimal path is indicated as the black line. Obstacles are shown in black, while free space is represented in white.}\label{fig:RR_positive}
\end{figure}

Based on geometrical principles, and as visually depicted in Fig.~\ref{fig:RR_positive}, we identify eight basic maneuver types that provide a structured approach to modeling how the vehicle navigates through a pivot. These types are: $L^{+}L^{+}$, $L^{+}R^{+}$, $R^{+}L^{+}$, $R^{+}R^{+}$, $L^{-}L^{-}$, $L^{-}R^{-}$, $R^{-}L^{-}$, and $R^{-}R^{-}$. Here, $L$ and $R$ denote left and right turns, respectively, while the superscripts $+$ and $-$ represent forward and backward motion. It is important to note that these maneuvers inherently include straight-line segments, even though they are not explicitly named. For example, the $L^{+}L^{+}$ maneuver may involve an initial left turn, a straight-line traversal, another left turn, and a final straight-line segment. Additionally, special cases and edge scenarios are handled separately to ensure robustness.

For the sake of brevity, we only present the analytic expressions for the optimal turning angle for the $R^{+}R^{+}$ maneuver and a discussion of its special cases. The rest of the maneuvers follow a very similar pattern, and the interested reader is referred to the open-source solver for more details.

Consider the case illustrated in Fig.~\ref{fig:RR_positive}, where the vehicle is at the starting configuration $c_{1} = (p_{1}, \theta_{1})$ and must reach the final position $p_{3}$ through the pivot $p_{2}$. The orientations at $p_{2}$ and $p_{3}$ are not specified and are denoted as $\theta_{2}$ and $\theta_{3}$, respectively. Finding the angle $\theta_{2}$ that minimizes the travel distance $D$ is the objective. The underspecified method presented in~\cite{ibrahim2025accelerated} is inapplicable to scenarios with intermediate pivots. Therefore, we must model the vehicle's distance through the pivot as a function of the parameters at hand. Let $D_{1}$ and $D_{2}$ be the distances traveled by the vehicle along the straight lines $p_{t_{1}}p_{t_{2}}$ and $p_{t_{3}}p_{3}$, respectively. The total distance is then:
\begin{equation}
	D = D_{1} + D_{2} + r \left( \alpha_{1} + \alpha_{2} + \alpha_{3} \right),
\end{equation}
where $\alpha_{1}$, $\alpha_{2}$, and $\alpha_{3}$ are the angles of the arc primitives, and $r$ is the turning radius of the vehicle. The optimal turning angle $\theta_{2}$ is the one that minimizes $D$, as we can express $D$ as a function of $\theta_{2}$. $D_{1}$ and $D_{2}$ can be expressed as a function of $\theta_{2}$ as:
\begin{equation}
	\begin{aligned}
		D_{1}(\theta_{2}) & = \left\| p_{t_{1}} - p_{t_{2}} \right\|_{2} = \left\| c_{1_{R}} - c_{2_{R}} \right\|_{2},          \\
		D_{2}(\theta_{2}) & = \sqrt{ \left(x_{3} - c_{2_{R_{x}}}\right)^{2} + \left(y_{3} - c_{2_{R_{y}}}\right)^{2} - r^{2} },
	\end{aligned}
\end{equation}
where $c_{1_{R}}$ is known and is a function of $\theta_{1}$ and $c_{2_{R}}$ is a function of $\theta_{2}$:
\begin{equation}
	\begin{aligned}
		c_{1_{R}} = \left( x_{1} + r \cos(\theta_{1} - \frac{\pi}{2}), y_{1} + r \sin(\theta_{1} - \frac{\pi}{2}) \right), \\
		c_{2_{R}} = \left( x_{2} + r \cos(\theta_{2} - \frac{\pi}{2}), y_{2} + r \sin(\theta_{2} - \frac{\pi}{2}) \right),
	\end{aligned}
\end{equation}
where $p_{i} = (x_{i}, y_{i})$.

The angle $\alpha_{1}$ can be expressed as:
\begin{equation}
	\alpha_{1}(\theta_{2}) = \theta_{1} - \atantwo{\big(c_{2_{R_{y}}} - c_{1_{R_{y}}}, c_{2_{R_{x}}} - c_{1_{R_{x}}} \big)},
\end{equation}
whereas $\alpha_{3}$ can be modeled as:
\begin{equation}
	\begin{aligned}
		\alpha_{3}(\theta_{2}) ={} & \theta_{2} + \arcsin{\left(\frac{r}{H_{2}(\theta_{2})}\right)} \\
		                             & - \atantwo{\big(y_{3} - c_{2_{R_{y}}}, x_{3} - c_{2_{R_{x}}}\big)},
	\end{aligned}
\end{equation}
where $H_{2}(\theta_{2}) = \left\| p_{3} - c_{2_{R}} \right\|_{2}$. Lastly, the angle $\alpha_{2}$ can be obtained as:
\begin{equation}
	\alpha_{2}(\theta_{2}) = \theta_{1} - \alpha_{1} - \theta_{2}.
\end{equation}

Finding the analytical $\theta_{2}$ that minimizes $D$ is a difficult task, as it involves solving transcendental, highly non-linear equations. However, the following implicit relation can be obtained using symbolic algebra software:
\begin{equation*}
	\begin{aligned}
		\theta_{2} = & \; \frac{1}{2} \atantwo\left(y_{3} - c_{2_{R_{y}}}, x_{3} - c_{2_{R_{x}}}\right)
		- \frac{1}{2} \arcsin\left(\frac{r}{H_{2}(\theta_{2})}\right)                                                   \\
		             & + \frac{1}{2} \atantwo\left(c_{2_{R_{y}}} - c_{1_{R_{y}}}, c_{2_{R_{x}}} - c_{1_{R_{x}}}\right),
	\end{aligned}
\end{equation*}
which may be approached by assuming a reasonable initial guess for $\theta_{2}$ and solving the equation:
\begin{equation}
	G(\theta_{2}) = \frac{\partial D}{\partial \theta_{2}} = 0,
\end{equation}
using GD until convergence to less than a specified tolerance. The optimal turning angle $\theta_{2}$ models the rest of the maneuver behaviour since all relevant parameters are written as a function of $\theta_{2}$. Interestingly though, in non-special/edge cases --- as in Fig.~\ref{fig:RR_positive} --- the optimal $\theta_{2}$ coincides with $\alpha_{2} = \alpha_{3}$.

\begin{figure}[ht]
	\centering
	\begin{subfigure}{}
		\includegraphics[width=4.25cm]{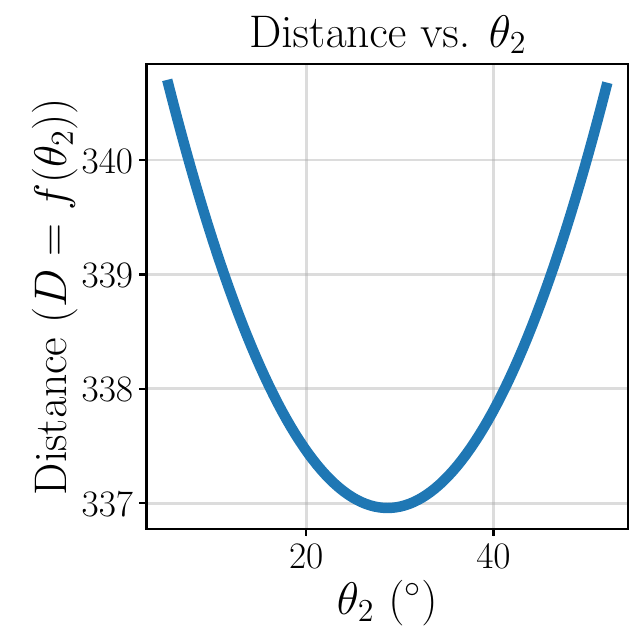}
	\end{subfigure}\hfil
	\begin{subfigure}{}
		\includegraphics[width=4.25cm]{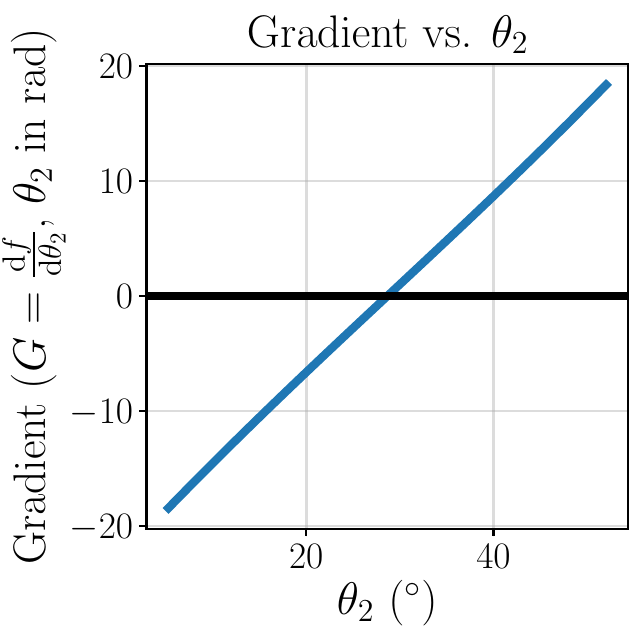}
	\end{subfigure}\hfil
	\caption{Computed $D(\theta_{2})$ to the left and $G(\theta_{2})$ to the right as a function of $\theta_{2}$ for the scenario presented in Fig.~\ref{fig:RR_positive}. $D(\theta_{2})$ is convex and the optimum may be obtained using GD or bisection methods. The optimum is the global minimum in the defined domain $\theta_{2} \in [\theta_{2}^{l}, \theta_{2}^{u}]$.}\label{fig:RR_D_G}
\end{figure}

The domain of interest of $\theta_{2}$ can be defined as $\theta_{2} \in [\theta_{2}^{l}, \theta_{2}^{u}]$, where in this case $\theta_{2}^{l} = \atantwo{(y_{3} - y_{2}, x_{3} - x_{2})}$ such that $p_{2} \equiv p_{t_{3}}$ and $\alpha_{3} = 0^\circ$, and $\theta_{2}^{u}$ is such that $p_{2} \equiv p_{t_{2}}$ and $\alpha_{2} = 0^\circ$. For the representative geometry in Fig.~\ref{fig:RR_positive}, $D(\theta_{2})$ is strictly convex on this interval and therefore has a unique global minimum. Proposition~\ref{prop:pivot_convexity} provides the corresponding derivatives and verifies this case-specific result. We illustrate the computed $D(\theta_{2})$ and the gradient $G(\theta_{2})$ in this case in Fig.~\ref{fig:RR_D_G}. We simulate the model in the domain of interest and show the results in video form in \emph{the supplementary material}.

\begin{proposition}[Convexity of the representative pivot maneuver]\label{prop:pivot_convexity}
	Consider the $R^{+}R^{+}$ geometry shown in Fig.~\ref{fig:RR_positive}, and let its feasible interval be $\Theta = [\theta_{2}^{l}, \theta_{2}^{u}]$.
	The bounds are defined by the geometric limits where the arc primitives vanish:
	\begin{itemize}
		\item Lower bound $\theta_{2}^{l}$: the angle where the third arc length vanishes ($\alpha_{3} = 0^\circ$), explicitly
		      \[
			      \theta_{2}^{l} = \atantwo(y_{3} - y_{2}, x_{3} - x_{2}),
		      \]
		      so that $p_{2} \equiv p_{t_{3}}$.
		\item Upper bound $\theta_{2}^{u}$: the angle where the second arc length vanishes ($\alpha_{2} = 0^\circ$), such that $p_{2} \equiv p_{t_{2}}$.
	\end{itemize}
	For this fixed geometry, the total distance
	\[
		D(\theta_2) = D_{1}(\theta_{2}) + D_{2}(\theta_{2}) + r\big(\alpha_{1}(\theta_{2}) + \alpha_{2}(\theta_{2}) + \alpha_{3}(\theta_{2})\big)
	\]
	is strictly convex on $\Theta$.
	Consequently, $D(\theta_2)$ has a unique global minimizer $\theta_{2}^{\star} \in \Theta$,
	characterized by $G(\theta_{2}^{\star}) = \frac{\partial D}{\partial \theta_{2}}(\theta_{2}^{\star}) = 0$.
\end{proposition}

\begin{proof}
	On the interval $\Theta$, the maneuver type and path topology are fixed:
	no tangencies appear or disappear and the sequence of motion primitives is unchanged.
	The total distance $D(\theta_2)$ is the sum of Euclidean distances (straight segments) and arc lengths.
	The arc lengths $\alpha_i$ are monotonic functions of $\theta_2$ within the geometric limits of the specific maneuver class.
	The straight-line distances $D_1$ and $D_2$ represent the lengths of bitangents between circles (or point-to-circle tangents).
	Geometrically, as the pivot orientation $\theta_2$ rotates monotonically from $\theta_{2}^{l}$ to $\theta_{2}^{u}$, the tangency points $p_{t_i}$ slide monotonically along the turning circles.
	Using the analytic expressions for $D_{1}(\theta_{2})$, $D_{2}(\theta_{2})$ and the arc angles $\alpha_{i}(\theta_{2})$,
	we obtain an explicit formula for the derivative $G(\theta_{2}) = \frac{\partial D}{\partial \theta_{2}}$
	and the second derivative $D''(\theta_{2})$.
	A direct, though algebraically involved, simplification shows that
	\[
		D''(\theta_{2}) > 0 \quad \text{for all } \theta_{2} \in \Theta.
	\]
	Thus $D$ is strictly convex on $\Theta$.
	A strictly convex function on a closed interval has a unique global minimizer in that interval,
	and any point where $G(\theta_{2}) = 0$ is exactly that minimizer.
	Thus, $D(\theta_2)$ possesses a unique global minimum within $\Theta$.
\end{proof}

Special cases arise when dealing with such geometry, specifically when $(p_{2} \in c_{1_{R}})$, $(p_{3} \in c_{2_{R}})$, $((p_{2} \in c_{1_{R}}) \land (p_{3} \in c_{2_{R}}))$, or $((p_{2} \in c_{1_{R}}) \land (p_{3} \in c_{1_{R}}))$. In such cases, the optimal turning angle is easy to compute by solving constrained systems of equations using symbolic algebra software. Further details about computing the optimal turning angle in such cases as well as avoiding numerical singularities can be found in the open-source solver.

\subsection{Kinematically-Constrained Marching}\label{subsec:RS_marching}
As discussed in Section~\ref{subsec:high_level_recipe}, marching involves computing the Reeds--Shepp distance function one grid cell at a time, using a priority queue to process cells on a minimum-distance basis. When the visibility evaluation confirms that a grid cell is directly reachable from the starting configuration, the distance is queried from cached, memoized values provided by the free-space analytic solver described in Section~\ref{subsec:RS_distance}. If a grid cell is not reachable from any locally propagated parent node, a new pivot is created at the last accessible node. This pivot enables a turn maneuver to model the motion from the parent node, through the pivot, to the current grid cell. The pivot then becomes the parent. Conversely, if a grid cell is reachable from at least one parent node, the optimal distances are computed from the ancestors through the parent nodes to the current cell, and the shortest is selected. The parent node with the shortest distance is chosen as the parent for the current grid cell.

The computation of the optimal Reeds--Shepp distance is inherently recursive, with each turning maneuver considering three consecutive waypoints: the current parent node (origin), the pivot, and the destination grid cell. For example, as highlighted in Section~\ref{subsec:RS_distance}, the optimal turning angle is computed for three points, starting with the origin where the orientation $\theta_{1}$ is defined, then through the pivot, and finally to the destination, allowing the destination orientation to be derived implicitly. When the problem involves more than three points, such as five waypoints --- one starting, one final, and three intermediate --- the turning angles are computed iteratively for each intermediate pivot, and the result is stored. These angles are subsequently used in the computations of upcoming waypoints as the starting orientation for the next maneuver. This dynamic programming approach ensures that the optimal path is computed efficiently and accurately.

At the end of the process, when a path needs to be queried, this recursive computation is repeated for every three consecutive waypoints in the hierarchy --- the hierarchy itself is readily available having been computed during the marching process for all grid cells. Initially, the turning angle is computed for the first three waypoints; in the subsequent iteration, the second waypoint becomes the new starting node, the third waypoint becomes the pivot, and the next waypoint becomes the new destination. This process continues until the last waypoint is reached, where the algorithm aligns the last waypoint with the last third waypoint in the recursive sequence. For the case of planning between two configurations, the process is initiated by two expanding waves, one from each configuration, and continues until the waves meet. The optimal path connecting the two configurations is then reconstructed using the hierarchical structure built during the marching process. Having computed all the turning angles for every pivot in the path, the primitives themselves are computed using the accelerated algorithm presented in~\cite{ibrahim2025accelerated}.

The parent node for each grid cell is stored at every iteration, and this information is locally propagated through a matrix, following the architecture proposed in~\cite{ibrahim2024efficient}. A selection mechanism based on the underspecified Reeds--Shepp algorithm decides what maneuver among the eight proposed in Section~\ref{subsec:RS_distance} to use for a given scenario. Essentially, it tests whether a right-side turn or a left-side turn is required based on which half-plane the endpoint lies in relative to the pivot and the parent node. The half-planes are defined by the angle obtained using the underspecified algorithm.

The marching scheme is illustrated in Algorithm~\ref{alg:wavefront}. It is equivalent to the one proposed in~\cite{ibrahim2024exact}, but with the distance function swapped with the Reeds--Shepp distance function (lines $8$ and $11$) and the visibility solution adapted to Reeds--Shepp visibility (line $6$). It is noteworthy that the underlying cost/distance function accommodates further heuristics (e.g.\ penalizing reverse motion, penalizing sharp turns, penalizing distance to obstacles, etc.) that can be used to shape the resulting paths.

\subsection{Complexity Analysis}\label{subsec:RS_complexity}
The proposed method for computing optimal Reeds--Shepp distances and paths uses the same architecture as the VBM introduced in~\cite{ibrahim2024efficient}. The complexity of VBM was shown to be practically $O(n)$, where $n$ is the number of grid cells. This method swaps the distance function used in VBM with the Reeds--Shepp distance function, which is also linear in time. The only additional complexity comes from computing the optimal turning angle at each pivot, which is done using a few iterations of GD (can be set to a fixed number of iterations $k$). The complexity of GD is then $O(k)$, where $k$ is \emph{independent} of the number of grid cells $n$. Therefore, the overall complexity of the proposed method is $O(n)$, which is the same as VBM.\@ The complexity of querying a path is $O(m)$, where $m$ is the number of waypoints in the reconstructed path. The practical complexity of the entire process is $O(n + m)$. It is noteworthy that the theoretical complexity, on the other hand, is $O(n\log{}n + m)$, as the priority queue used in the marching process has a complexity of $O(\log{}n)$.

For orientation-dependent rectangular/polygonal collision checking, the marching architecture remains unchanged and the added cost is multiplicative. If each candidate primitive is sampled at $s$ poses and each sampled pose checks a stencil of $k_{\mathrm{fp}}$ footprint cells, the added collision-checking work per candidate update is $O(s\,k_{\mathrm{fp}})$. With fixed map resolution and robot footprint, $s$ and $k_{\mathrm{fp}}$ are bounded constants, so the empirical scaling with map size remains near-linear in $n$ (as in Sec.~\ref{subsec:scalability}), with larger constant factors. Optionally, precomputing a bank of $n_{\theta}$ orientation stencils yields preprocessing cost $O(n_{\theta}k_{\mathrm{fp}}n)$ and memory $O(n_{\theta}n)$ for cached collision masks, while leaving the continuous optimization over pivot turning angles unchanged.

The proposed method's memory complexity is $O(n)$, as the distance function is stored for each grid cell, and the pivots are stored in a hierarchical structure. The memoized structures are also $O(n)$ in size. The memory complexity of the entire process is then $O(n)$, which is the same as VBM.\@

\begin{algorithm}
	\caption{Visibility-based Marching Algorithm}\label{alg:wavefront}
	\begin{algorithmic}[1]
		\Statex{} \textbf{Define:} $\mathcal{N}_8(\cdot) \equiv{}$ 8-connected neighborhood operator
		\State{} Initialize priority queue $Q$ with starting positions
		\State{} Set initial distances of all starting positions to zero
		\While{$Q$ is not empty}
		\State{}Pop pixel position $p$ with shortest distance from $Q$
		\For{each $n \in \mathcal{N}_8(p)$} \Comment{Iterate over neighbors}
		\State{}Query visibility between $n$ and parent of $p$ --- $g$
		\If{$n$ is visible to $g$}
		\State{} Compute  distance from $g$ to $n$
		\Else{}
		\State{} Create pivot at $p$
		\State{} Compute distance from $g$, through $p$, to $n$
		\EndIf{}
		\State{} Insert $n$ into $Q$ with updated cumulative distance
		\EndFor{}
		\State{}Mark $p$ as updated
		\EndWhile{}
		\State{}Internal Subroutines:
		\begin{itemize}
			\item Propagate information about potential parent nodes $g$ using matrix $\mathcal{C}$
			\item At every step, check nearby updated neighbors for potential parents
			\item Resolve conflicts by selecting out of the visible parents the one causing least overall distance
			\item Check any additional exit criterion
		\end{itemize}
	\end{algorithmic}
\end{algorithm}

\section{Numerical Simulations \& Benchmark Results}\label{sec:results}
We evaluate our method using the Nav2 framework in ROS2, benchmarking it against two existing global planner plugins: the Smac state lattice and Hybrid $A^\ast$ planners~\cite{macenski2024smac}. To ensure a fair comparison, we implement our planner as a plugin within the same framework. We demonstrate the effectiveness of our approach in computing one-to-all optimal Reeds--Shepp distances and paths, generating paths between arbitrary configurations, and outperforming state-of-the-art planners in benchmark tests. The vehicle's turning radius is set to \SI{0.5}{\meter}, with a map resolution of \SI{0.05}{\meter} per pixel, corresponding to $10$ pixels. All experiments were conducted on an Intel\textregistered~Core\texttrademark~i9--13980HX Processor running native Linux. In addition, we compare our method to a sampling-based Reeds--Shepp RRT$^\ast$ planner implemented with Open Motion Planning Library's version of the original Reeds--Shepp solution (OMPL)~\cite{Sucan2012}, which remains the de facto standard implementation for relevant motion planning in robotics.

\begin{figure}[t]
	\centering
	\begin{subfigure}{}
		\includegraphics[width=4.45cm]{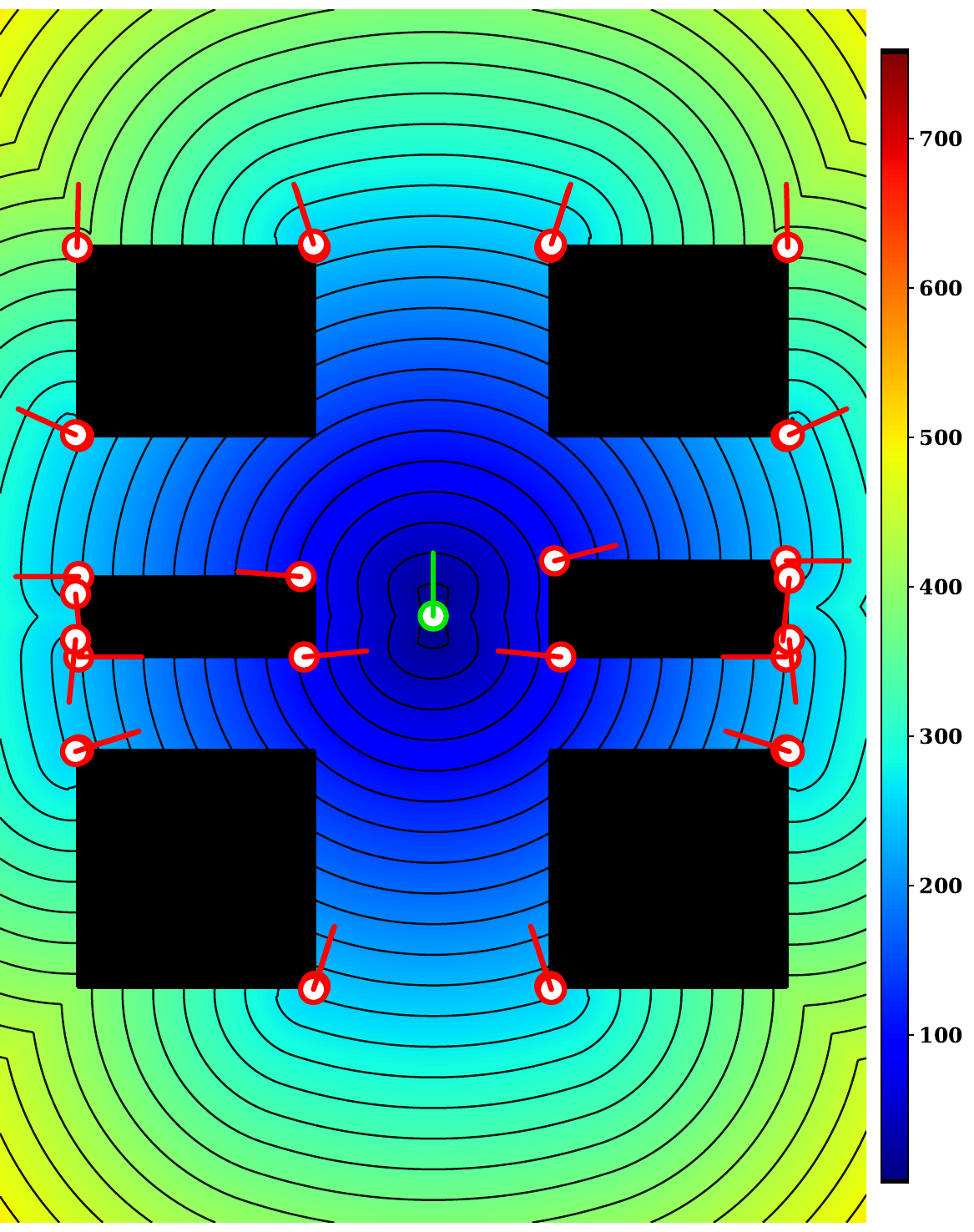}
	\end{subfigure}\hfil
	\begin{subfigure}{}
		\includegraphics[width=4.05cm]{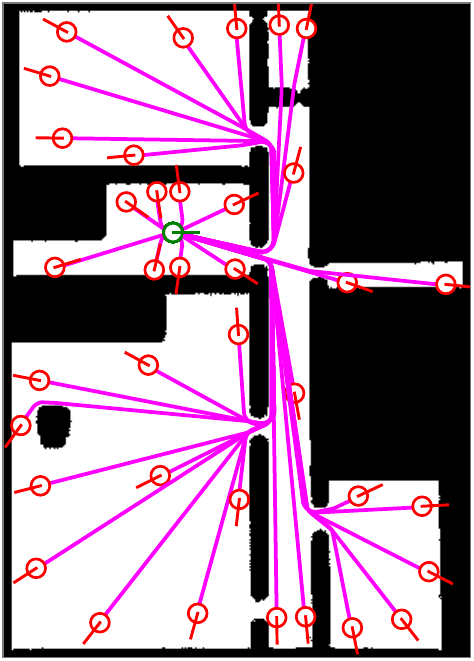}
	\end{subfigure}\hfil
	\caption{One-to-all optimal Reeds--Shepp distance computation on a $551 \times 771$ grid. Left: The computed distance map for a single starting configuration, with level sets illustrating the shortest Reeds--Shepp distances. The starting configuration (green) and placed pivot positions (red) allow navigation through obstacles (black). Right: Multiple queried optimal paths (magenta) connecting the starting configuration to various destinations (red) across a complex environment. Red and green lines at configurations represent headings.}\label{fig:one_to_all}
\end{figure}

\subsection{One-to-All Optimal Reeds--Shepp Distances and Paths}
Figure~\ref{fig:one_to_all} illustrates the results of kinematically-constrained one-to-all distance computation using the proposed method. The left image shows the final Reeds--Shepp distance map for a given starting configuration, along with the pivots placed during the marching process described in Section~\ref{subsec:RS_marching}. The right image visualizes multiple queried optimal paths connecting the starting configuration to various destinations. The final orientation at each destination is determined as part of the path extraction process. Once the pivot hierarchy is computed, paths can be queried efficiently without recalculating pivots, making the approach highly scalable.

\subsection{Performance Versus State-of-the-Art Methods}
The Smac state lattice planner plugin in Nav2 includes a Python script for generating motion primitives based on vehicle constraints, turning radius, discretization resolution, and number of headings. We generate custom state lattices for both \emph{differential} (can turn on the spot, resulting in shorter paths) and \emph{ackermann} (Reeds--Shepp like) vehicle types with $r = \SI{0.5}{\meter}$ and an orientation resolution of $22.5^\circ$ (16 headings), storing them offline for reuse. Additional number of headings had negligible impact on path distances. The Smac planner also incorporates analytical expansion, requiring configuration of a ratio parameter, a cost multiplier, and several other parameters.

Unlike Smac, the Hybrid $A^\ast$ planner does not require precomputed motion primitives or a state lattice but instead relies on tuning multiple heuristics and parameters. These include cost multipliers, angle quantization bins, analytic expansion settings, turning radius, and various penalties such as for reversing, changing direction, and non-straight motions. The cache obstacle heuristic, in particular, is critical for replanning in static environments. We tested different angle quantizations ranging from $64$ to $180$, but the results remained largely unchanged.

\begin{figure}[t]
	\centering
	\begin{subfigure}{}
		\includegraphics[width=4.25cm]{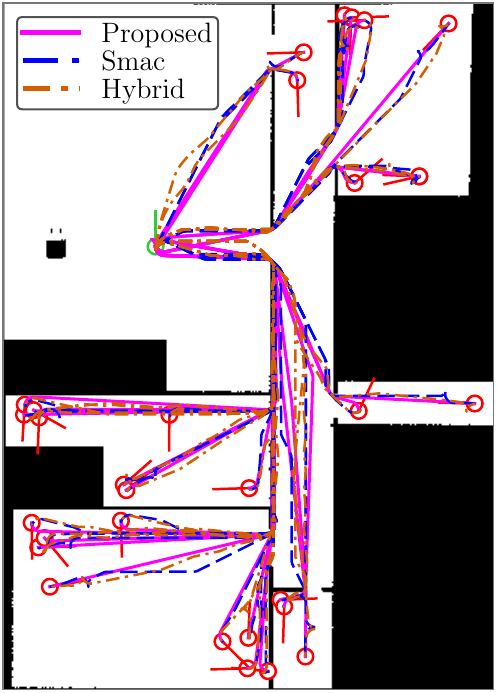}
	\end{subfigure}\hfil
	\begin{subfigure}{}
		\includegraphics[width=4.25cm]{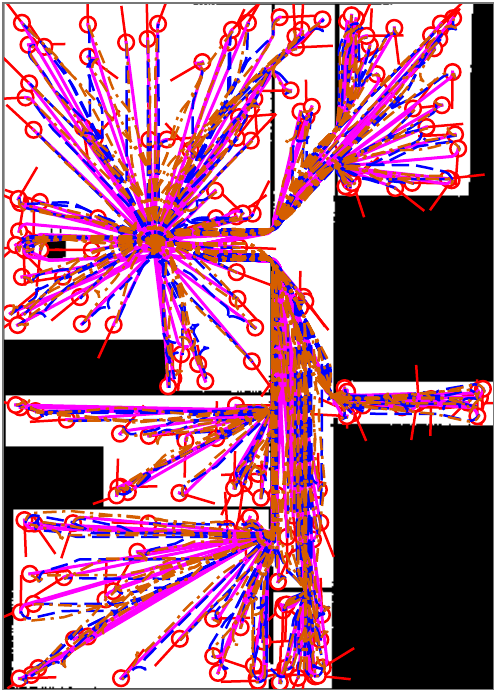}
	\end{subfigure}\hfil

	\vspace{0.8mm}
	\begin{subfigure}{}
		\includegraphics[width=4.25cm]{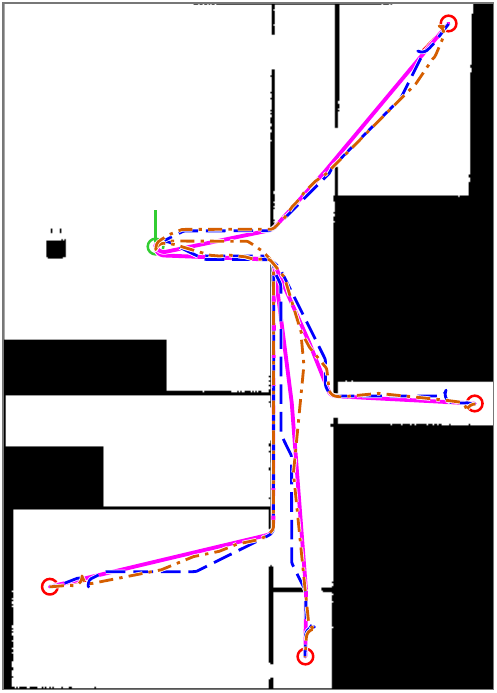}
	\end{subfigure}\hfil
	\begin{subfigure}{}
		\includegraphics[width=4.25cm]{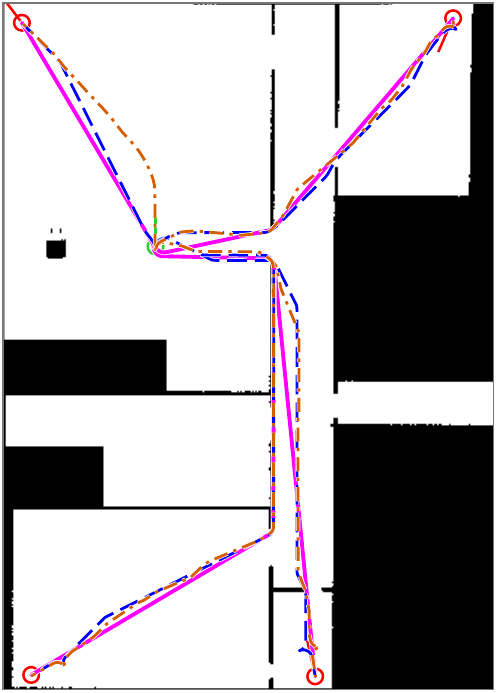}
	\end{subfigure}\hfil
	\caption{Visualization of optimal paths computed by each planner in the $551 \times 771$ grid environment. The starting configuration is indicated in green, and the end configuration for each path is indicated in red. The paths generated by the proposed method are shown as thicker magenta solid lines, those by the Smac planner as blue long-dashed lines, and those by the Hybrid $A^\ast$ planner as orange dash-dot lines; the legend in the upper-left panel applies to all panels. The top row shows aggregate overlays for Experiment A (left) and Experiment D (right). The bottom row shows focused subsets with direction-diverse queries (selected by high path-length gap relative to the proposed method, with one representative per map quadrant when available), making inter-planner path-quality differences more visible while reducing overlay clutter.}\label{fig:all_plots}
\end{figure}

In contrast, our proposed method requires only a single parameter: the visibility threshold. This value, ranging from $0$ to $1$, determines when a grid cell is considered visible and reachable. A threshold of $0.5$ is geometrically accurate~\cite{ibrahim2024efficient}, while lower values overestimate visibility, and higher values underestimate it. This simplicity makes the proposed method significantly easier to configure than the other two planners. We set the number of GD iterations $k$ to $5$, and the convergence tolerance to $10^{-1}$ (pixels per degree), which was sufficient for accurate results.

\begin{figure}[t]
	\centering
	\begin{subfigure}{}
		\includegraphics[width=4.25cm]{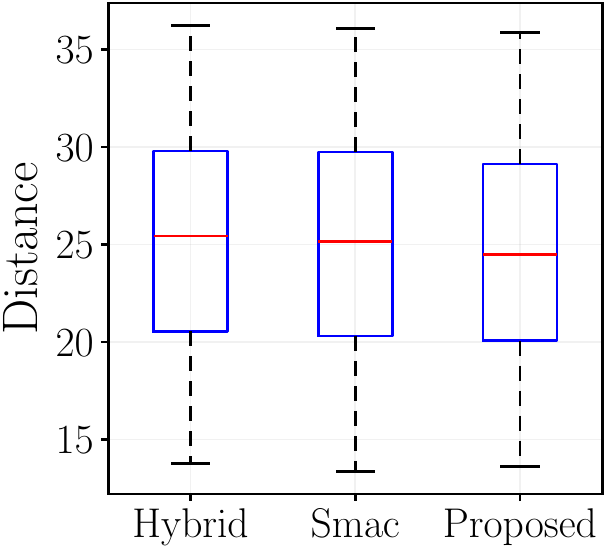}
	\end{subfigure}\hfil
	\begin{subfigure}{}
		\includegraphics[width=4.25cm]{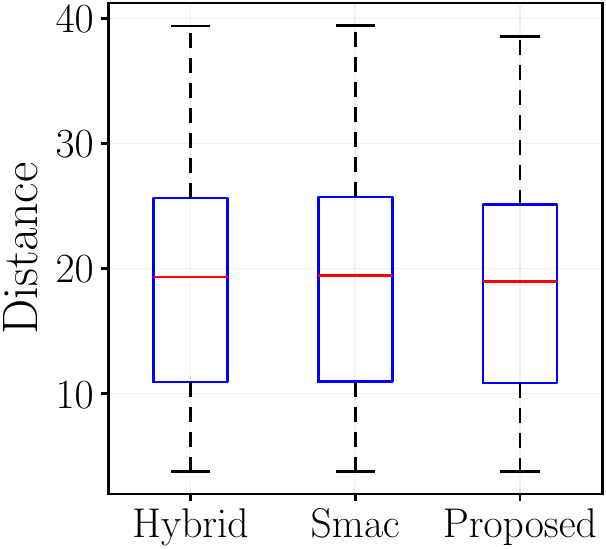}
	\end{subfigure}\hfil
	\caption{Boxplots comparing the distribution of distances for the three planners across Experiment A (left) and Experiment D (right). The boxes represent the interquartile range, with the median indicated by the line inside each box.}\label{fig:benchmarks}
\end{figure}

All three methods were evaluated in a $551 \times{} 771$ grid environment (Fig.~\ref{fig:all_plots}). Four sets of experiments were conducted, consisting of $33$, $50$, $65$, and $195$ tests per method. Statistical results for Experiments A and D are illustrated in boxplots in Fig.\ref{fig:benchmarks}, showing the distribution and variability of distances. Table~\ref{tab:metrics} provides a numerical summary of the average and total distances. The proposed method consistently achieved the shortest distances, demonstrating its effectiveness and optimality over the Smac and Hybrid $A^\ast$ planners. More on computation time in~\ref{subsec:computation_time}.

\begin{table*}[t]
	\centering
	\caption{Path evaluation metrics for each planner in Experiments A--D (proposed, Smac, Hybrid $A^\ast$). Sampling-based Reeds--Shepp benchmarks (RRT$^\ast$, RRTConnect) are reported separately in Table~\ref{tab:rrt_benchmark_summary}.}{}\label{tab:metrics}
	\renewcommand{\arraystretch}{1.2} 
	\setlength{\tabcolsep}{6pt} 
	\small
	\begin{tabular}{lcccccccccc}
		\toprule
		                        & \multicolumn{4}{c}{\textbf{Experiment A (33 paths)}} &                   & \multicolumn{4}{c}{\textbf{Experiment B (50 paths)}}                                                                                               \\
		\cmidrule(lr){2-5} \cmidrule(lr){7-10}
		\textbf{Planner}        & Avg. Dist.                                           & Total Dist.       & Roughness                                             & Mean Curv.     &  & Avg. Dist.      & Total Dist.       & Roughness       & Mean Curv.     \\
		\midrule
		Proposed                & \textbf{24.797}                                      & \textbf{818.314}  & \textbf{22.742}                                       & \textbf{0.229} &  & \textbf{20.252} & \textbf{1012.583} & \textbf{18.510} & \textbf{0.196} \\
		Smac (\emph{diff})      & 25.198                                               & 831.545           & 49.356                                                & 0.328          &  & 20.608          & 1030.395          & 30.192          & 0.274          \\
		Hybrid $A^\ast$         & 25.377                                               & 837.447           & 77.231                                                & 0.395          &  & 20.732          & 1036.610          & 59.316          & 0.384          \\
		\midrule
		                        & \multicolumn{4}{c}{\textbf{Experiment C (65 paths)}} &                   & \multicolumn{4}{c}{\textbf{Experiment D (195 paths)}}                                                                                              \\
		\cmidrule(lr){2-5} \cmidrule(lr){7-10}
		\textbf{Planner}        & Avg. Dist.                                           & Total Dist.       & Roughness                                             & Mean Curv.     &  & Avg. Dist.      & Total Dist.       & Roughness       & Mean Curv.     \\
		\midrule
		Proposed                & \textbf{17.380}                                      & \textbf{1129.726} & \textbf{20.041}                                       & \textbf{0.250} &  & \textbf{18.708} & \textbf{3647.991} & \textbf{21.057} & \textbf{0.250} \\
		Smac (\emph{ackermann}) & 17.814                                               & 1157.907          & 36.592                                                & 0.415          &  & 19.126          & 3729.524          & 36.030          & 0.364          \\
		Hybrid $A^\ast$         & 17.768                                               & 1154.906          & 49.007                                                & 0.446          &  & 19.081          & 3720.872          & 57.654          & 0.430          \\
		\bottomrule
	\end{tabular}
\end{table*}

A closer look at Fig.~\ref{fig:all_plots} reveals that, compared to Smac and Hybrid $A^\ast$ planners --- which produce \enquote{staircase-like} paths with more turns --- our method generates smoother and more efficient trajectories. This difference emphasizes the role of graph connectivity in path planning. Discrete planners like Smac, Hybrid $A^\ast$, and $A^\ast$ are constrained by their graph's connectivity, forcing paths to follow predefined directions or angles, which results in more turns. In contrast, our approach allows direct connections between nodes across open areas, yielding smoother paths with fewer turns. This flexibility is similar to that of any-angle planners, which also produce smoother paths compared to other Euclidean distance planners.

The improvement in smoothness is quantitatively supported by the lower roughness and mean curvature metrics in Table~\ref{tab:metrics}. To ensure a fair comparison, we computed these metrics with equal path resolution across all experiments. Roughness was evaluated by summing the absolute differences of curvature values along the path. Specifically, curvature at each waypoint was approximated using three consecutive points $(x_1, y_1)$, $(x_2, y_2)$, and $(x_3, y_3)$, with curvature defined as:
\begin{equation}
	\kappa = \frac{2 \left( (x_1 - x_2)(y_3 - y_2) - (y_1 - y_2)(x_3 - x_2) \right)}{d_1 d_2 d_3}
\end{equation}
where $d_1$, $d_2$, and $d_3$ are the Euclidean distances between consecutive waypoints. The roughness metric was then computed as the sum of absolute differences between successive curvature values along the path. This formulation captures local path bending and provides a meaningful measure of smoothness across different planning approaches.

\subsection{Comparison with Sampling-Based Reeds--Shepp RRT$^\ast$}
The Smac and Hybrid~$A^\ast$ planners considered in the previous subsection are designed specifically for occupancy-grid navigation and are therefore the most natural baselines for our visibility-based marching method.
Beyond graph- and lattice-based planners, sampling-based algorithms such as RRT$^\ast$ are a standard choice for kinematically-constrained motion planning in continuous configuration spaces. These methods are asymptotically optimal (in the limit of unbounded computation time), but their performance at finite time budgets depends strongly on sampling density, termination criteria, and collision-checking. Moreover, they typically operate on continuous state spaces rather than directly on occupancy grids and are used more commonly in high-dimensional (e.g., six degrees of freedom manipulators) or complex-geometry (e.g., 3D drone environments) settings than as primary global planners in dense $2$D grid navigation.

\begin{figure}[t]
	\centering
	\begin{subfigure}{}
		\includegraphics[width=4.2cm]{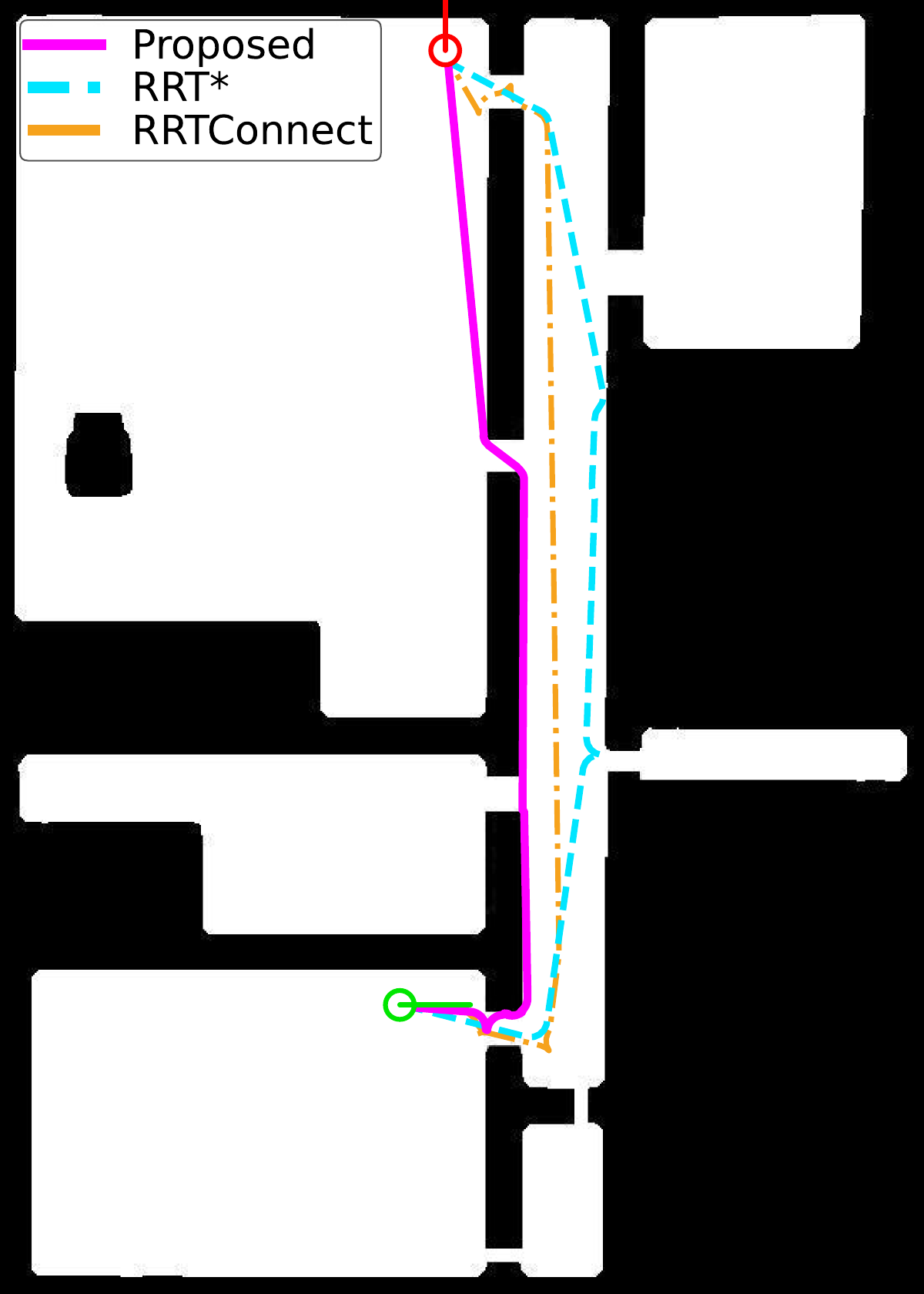}
	\end{subfigure}\hfil
	\begin{subfigure}{}
		\includegraphics[width=4.2cm]{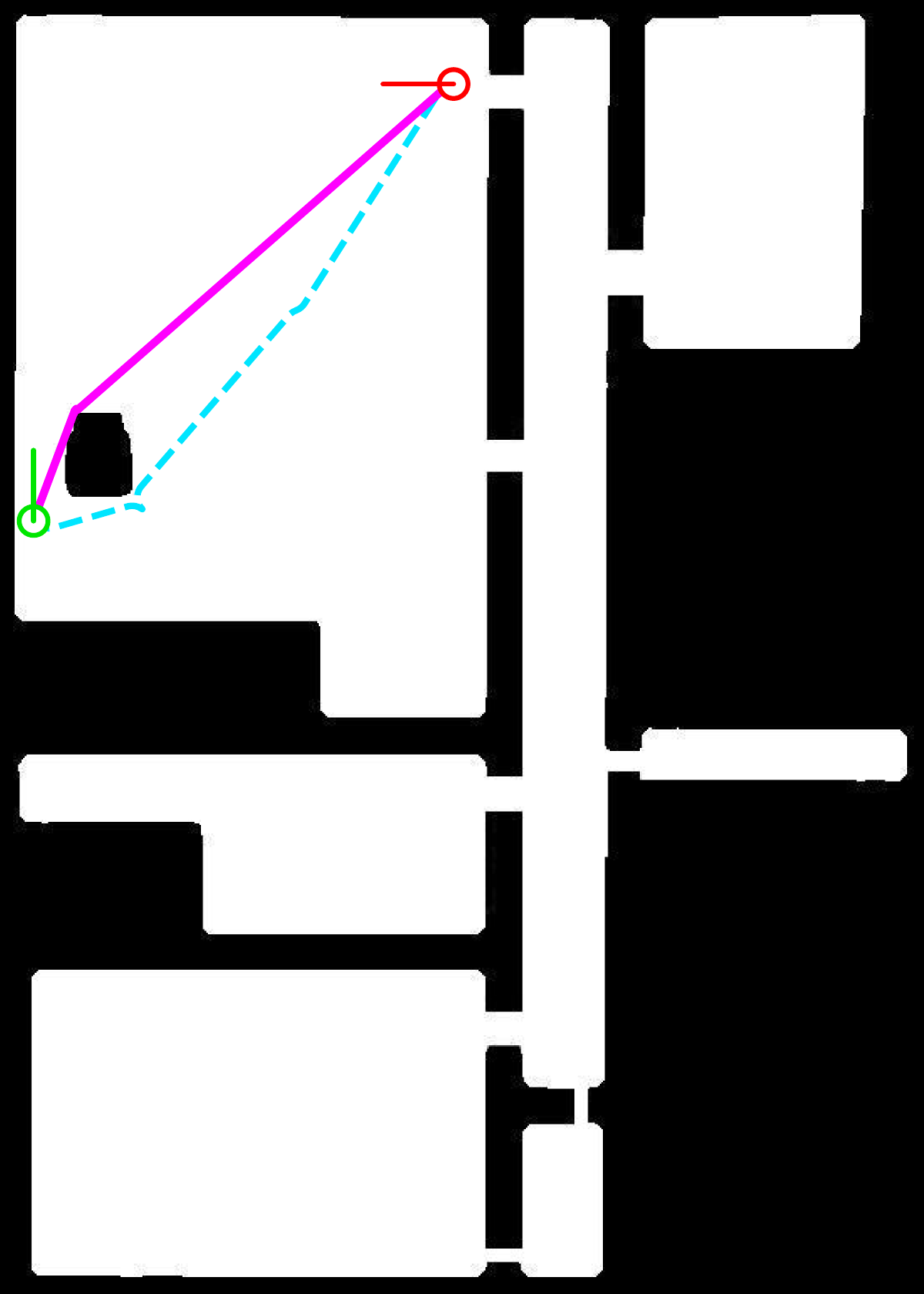}
	\end{subfigure}\hfil
	\vspace{0.5mm}

	\begin{subfigure}{}
		\includegraphics[width=4.2cm]{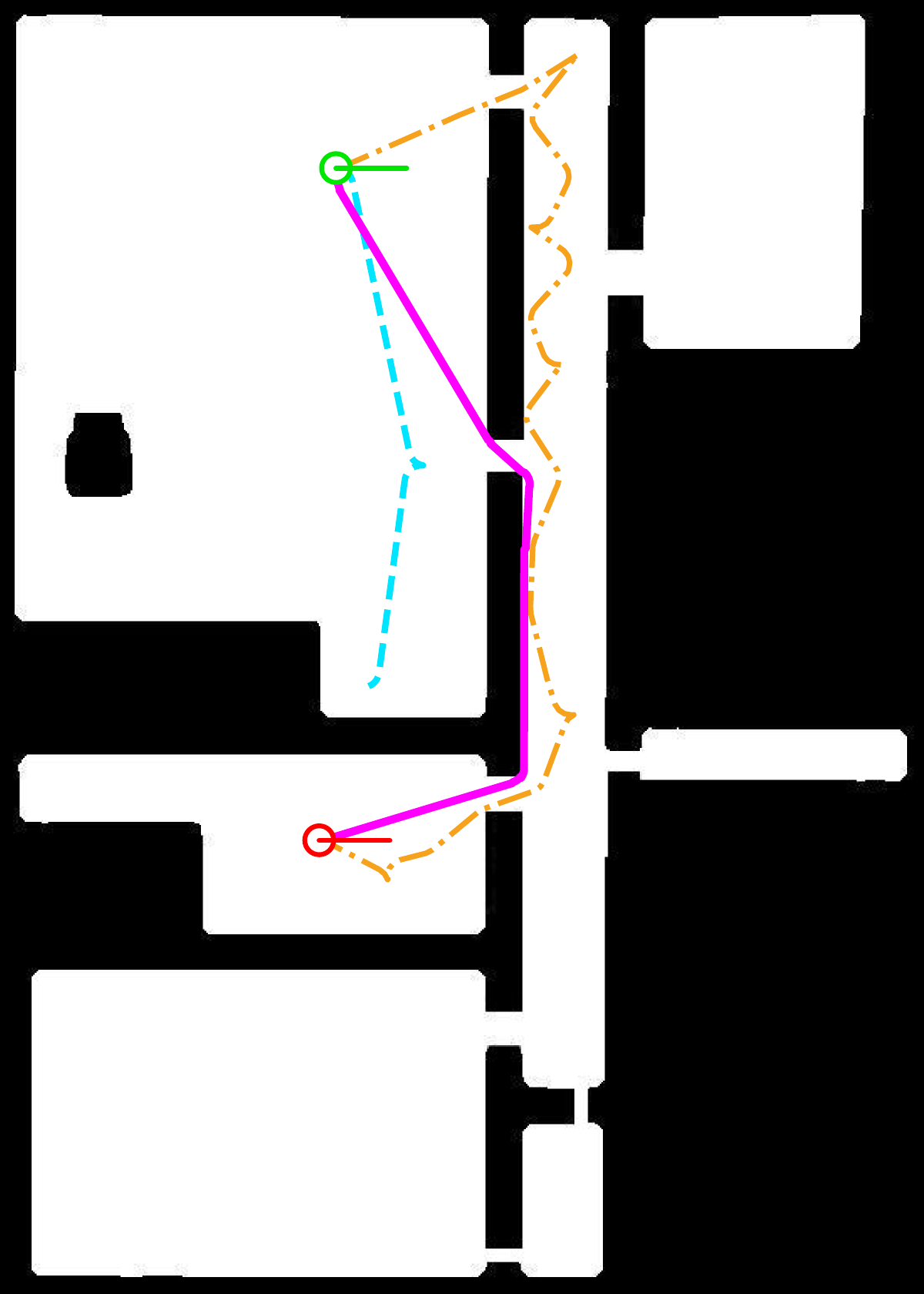}
	\end{subfigure}\hfil
	\begin{subfigure}{}
		\includegraphics[width=4.2cm]{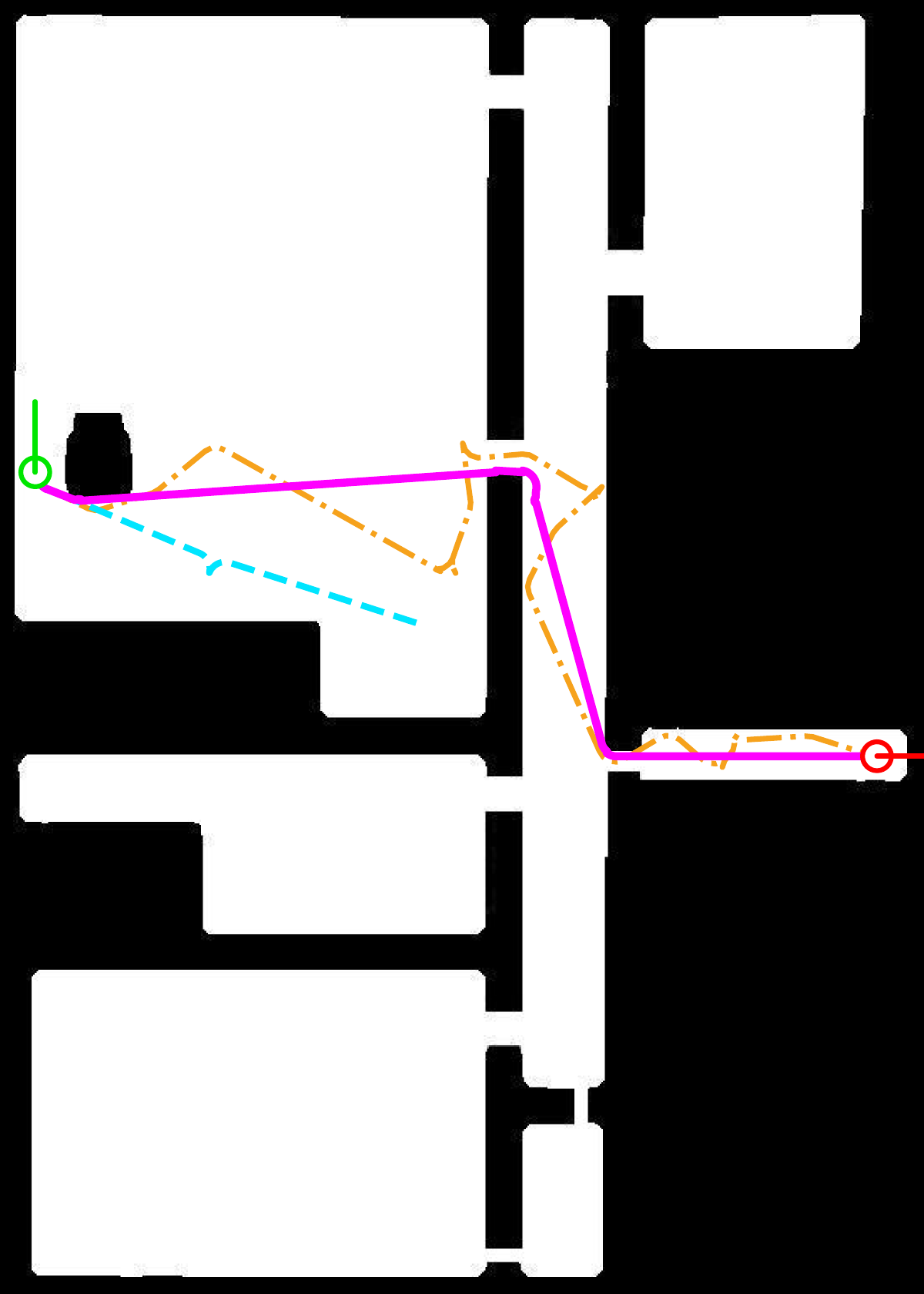}
	\end{subfigure}\hfil
	\vspace{0.5mm}

	\begin{subfigure}{}
		\includegraphics[width=4.2cm]{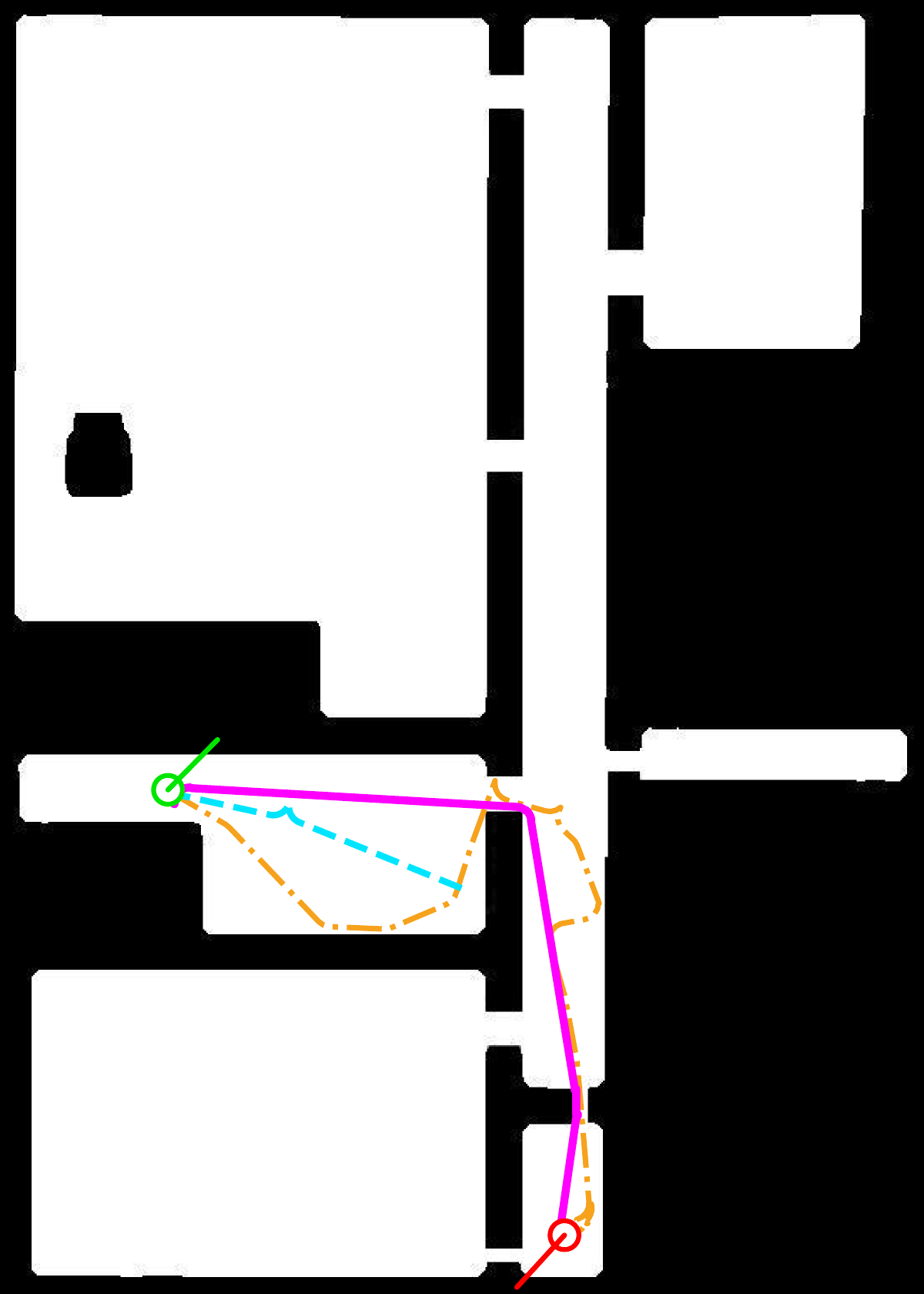}
	\end{subfigure}\hfil
	\begin{subfigure}{}
		\includegraphics[width=4.2cm]{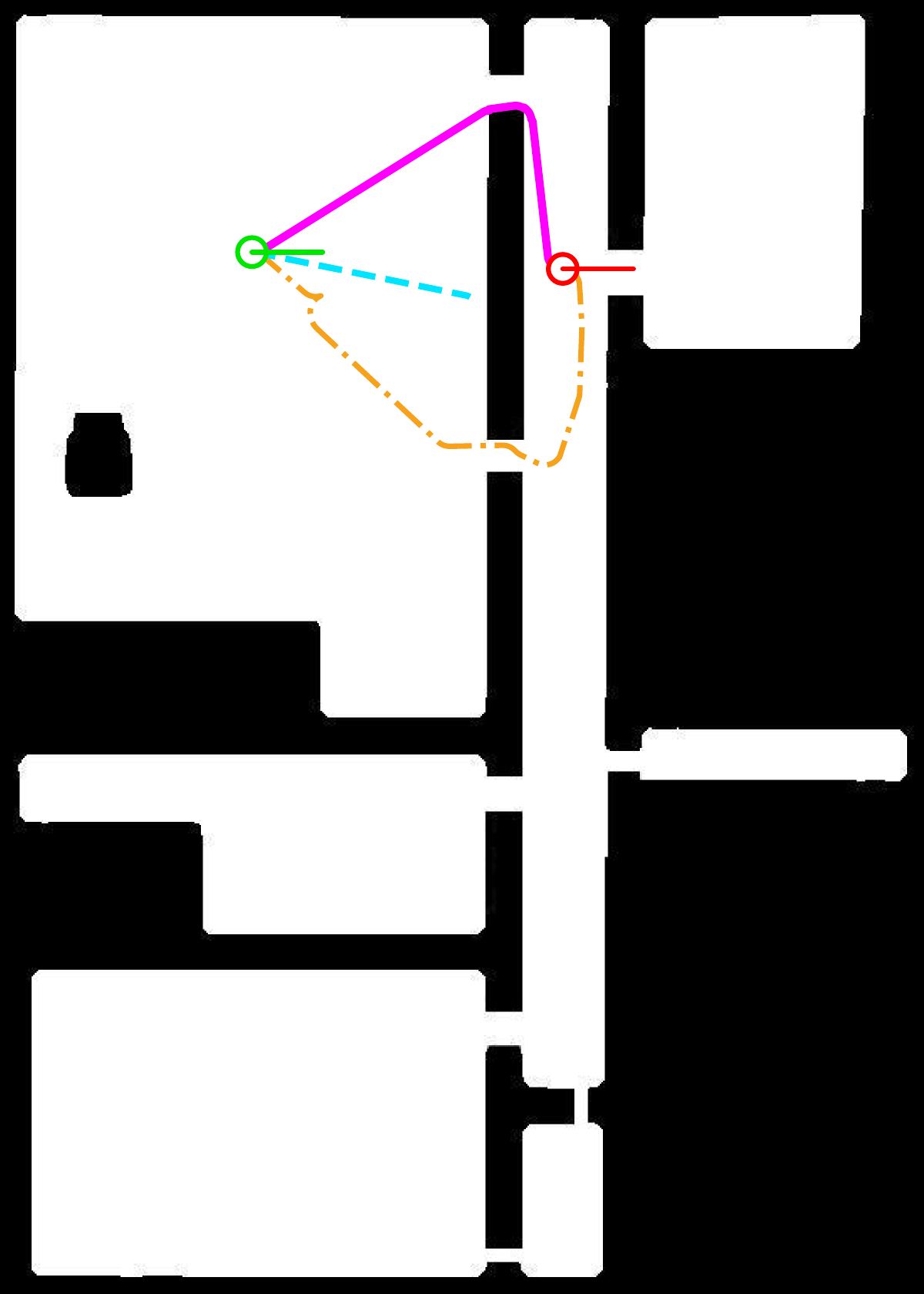}
	\end{subfigure}\hfil
	\caption{Qualitative comparison between the proposed method (magenta solid), OMPL Reeds--Shepp RRT$^\ast$ (cyan dashed), and OMPL Reeds--Shepp RRTConnect (orange dash-dot) on the benchmark occupancy grid; the legend in the first panel applies to all panels. Start and goal are shown as pose markers with heading arrows (green: start, red: goal). Panels are arranged row-wise as pairs $(5,9)$, $(1,4)$, and $(2,8)$. Under the \SI{100}{\milli\second} budget, pair-level behavior is consistent with Table~\ref{tab:rrt_benchmark_summary}: RRT$^\ast$ reaches the goal tolerance only in a small subset of cases, while RRTConnect reaches more cases but with substantially longer paths than the proposed method.}\label{fig:rrt_qualitative}
\end{figure}

To complement the grid-aligned baselines discussed earlier, we implemented Reeds--Shepp variants of both RRT$^\ast$ and RRTConnect using the OMPL library. The planners operate in an $\mathrm{SE}(2)$ state space modeled by \texttt{ReedsSheppStateSpace}, with the same minimum turning radius as in our Nav2 experiments and collision checks performed against the occupancy grid derived from the map in Fig.~\ref{fig:one_to_all} on the right. The start and goal configurations are taken from ten benchmark pairs on the same map and with the same kinematic constraints as our method. We use OMPL's standard single-tree RRT$^\ast$ (path-length objective): random state sampling with nearest-neighbor extension and rewiring, and also OMPL's bidirectional RRTConnect. In contrast to RRT$^\ast$, RRTConnect is locally greedy for rapid tree connection (the \texttt{CONNECT} step) rather than for path-quality optimization: it is still sampling-based/random overall, but typically returns an early feasible connection and is not asymptotically optimal. In our setup we use plain OMPL RRTConnect without an additional path-quality optimization pass; to reduce excessive long-branch connections from the default auto-range, we set the planner range to $40$ pixels on this map scale. For each \{start, goal\} pair, we allocate a fixed per-query planning budget of \SI{100}{\milli\second}: an initial call to \texttt{solve} with a \SI{10}{\milli\second} time limit (to obtain a first solution if possible), followed by additional calls up to the total budget to allow refinement. After planning, the resulting Reeds--Shepp path is interpolated and evaluated in terms of path length, wall-clock planning time, and a goal-reaching condition that requires both positional and heading agreement within a small tolerance. Representative overlays are shown in Fig.~\ref{fig:rrt_qualitative}. Because Table~\ref{tab:metrics} summarizes the distinct A--D experiment protocol used for Smac/Hybrid/proposed comparisons, we report this dedicated ten-query sampling-based benchmark separately in Table~\ref{tab:rrt_benchmark_summary}.

\begin{table}[t]
	\centering
	\caption{Dedicated ten-query benchmark summary for the OMPL Reeds--Shepp sampling-based comparison. This protocol is separate from the A--D experiments in Table~\ref{tab:metrics}. Mean gap is computed on successful queries only.}\label{tab:rrt_benchmark_summary}
	\footnotesize
	\setlength{\tabcolsep}{3pt}
	\begin{tabular}{lccc}
		\toprule
		\textbf{Metric} & \textbf{Proposed} & \textbf{RRT$^\ast$} & \textbf{RRTConnect} \\
		\midrule
		Goal reach      & 10/10             & 2/10                & 7/10                \\
		Success (\%)    & 100.0             & 20.0                & 70.0                \\
		Mean time (ms)  & 0.424             & 100.343             & 36.570              \\
		Mean gap (\%)   & 0.0               & 7.86                & 42.95               \\
		\bottomrule
	\end{tabular}
\end{table}

Under this setting, the sampling-based planners show the expected finite-budget tradeoffs. RRT$^\ast$ spends nearly the full budget per query and reaches the goal tolerance in only two of ten cases, but with comparatively moderate length gaps on those successes. With the tuned range parameter above, RRTConnect reaches seven of ten cases and is faster on average than RRT$^\ast$, but its path-length gaps remain substantially larger than those of the proposed method. In contrast, our visibility-based marching method returns a valid path for all ten queries, with query times on the order of a few hundred microseconds once the distance map has been precomputed (cf. Table~\ref{tab:time_per_query}). As probabilistically complete samplers, both RRT$^\ast$ and RRTConnect are expected to increase success probability as the planning budget grows; the failing panels in Fig.~\ref{fig:rrt_qualitative} already show partial trajectories progressing toward goal regions, consistent with timeout-limited behavior under the fixed \SI{100}{\milli\second} cap.

These experiments illustrate the complementary roles of sampling-based and grid-based planners. RRT$^\ast$ and RRTConnect with Reeds--Shepp kinematics are well suited to problems where longer planning times are acceptable and complex continuous geometries dominate. In the evaluated dense occupancy-grid benchmark and fixed \SI{100}{\milli\second} budget, however, the visibility-based marching approach provides higher reliability (see Section~\ref{subsec:robustness}), better finite-time path quality, and significantly lower per-query cost than these standard OMPL sampling-based baselines. We do not evaluate more advanced RRT variants in this work; extending the comparison to such variants is left for future work.

\subsection{Computation Time \& Applications}\label{subsec:computation_time}
Generating motion primitives for the Smac state lattice planner took \SI{66.175}{\second} for the differential vehicle type and \SI{66.391}{\second} for the ackermann type, both with a turning radius of \SI{0.5}{\meter} and $8$ headings. The time increased to \SI{246.7028}{\second} and \SI{244.879}{\second} for $64$ headings, as listed in Table~\ref{tab:smac_times}.
\begin{table}[t]
	\centering
	\sisetup{table-format=6.3}
	\caption{Execution Time for Motion Primitive Generation in the Smac State Lattice Plugin (Turning Radius: \SI{0.5}{\meter}).}\label{tab:smac_times}
	\begin{tabular}{llS}
		\toprule
		\textbf{Configuration}                   & \textbf{Headings} & \textbf{Time (\si{\second})} \\
		\midrule
		\multirow{2}{*}{Smac (\emph{diff})}      & 8                 & 66.175                       \\
		                                         & 64                & 246.703                      \\
		\midrule
		\multirow{2}{*}{Smac (\emph{ackermann})} & 8                 & 66.391                       \\
		                                         & 64                & 244.879                      \\
		\bottomrule
	\end{tabular}
	\vspace{0.5em}
\end{table}

\begin{table*}[t]
	\centering
	\caption{Statistical query-time summary across three maps (\si{\micro\second}). For each planner and map we report the number of runs $n_{\mathrm{runs}}$, minimum, maximum, mean, and 95\% confidence-interval half-width $\mathrm{CI}_{95}=1.96 \times s_q/\sqrt{n_{\mathrm{runs}}}$, where $s_q$ is the sample standard deviation of query time. The map-dependent marching preprocessing time for the proposed method can be obtained from Fig.~\ref{fig:scaling_march} using slope $1.04$ and anchor $T_{\mathrm{march}}(551 \times 771)=\SI{280}{\milli\second}$. Total first-query time is $T_{\mathrm{total}}=T_{\mathrm{march}}+T_{\mathrm{query}}$ for the proposed method and $T_{\mathrm{total}}=T_{\mathrm{query}}$ for Smac/Hybrid.}\label{tab:time_per_query}
	\scriptsize
	\setlength{\tabcolsep}{4pt}
	\begin{tabular}{lllrSSSSS}
		\toprule
		\textbf{Map}                                          & \textbf{Size (rows $\times$ cols)}           & \textbf{Planner} & \textbf{$n_{\mathrm{runs}}$} & {\textbf{Min}} & {\textbf{Max}} & {\textbf{Mean}} & {\textbf{CI$_{95}$}} & {\textbf{Total First Query}} \\
		\midrule
		\multirow{3}{*}{Benchmark (Fig.~\ref{fig:all_plots})} & \multirow{3}{*}{$551 \times 771$ ($424821$)} & Proposed         & \multirow{3}{*}{90}          & 80             & 579            & \textbf{270.9}  & 24.6                 & 280270.9                     \\
		                                                      &                                              & Smac             &                              & 637            & 337834         & 31762.4         & 10322.1              & 31762.4                      \\
		                                                      &                                              & Hybrid $A^\ast$  &                              & 526            & 550096         & 32984.9         & 13886.6              & 32984.9                      \\
		\midrule
		\multirow{3}{*}{Lommel (ROS 2D SLAM)}                 & \multirow{3}{*}{$693 \times 947$ ($656271$)} & Proposed         & \multirow{3}{*}{34}          & 74             & 232            & \textbf{140.4}  & 12.8                 & 440279.9                     \\
		                                                      &                                              & Smac             &                              & 411            & 112071         & 14801.4         & 8828.4               & 14801.4                      \\
		                                                      &                                              & Hybrid $A^\ast$  &                              & 112            & 157570         & 16615.7         & 12163.1              & 16615.7                      \\
		\midrule
		\multirow{3}{*}{Lab (Fig.~\ref{fig:2x4}, left two)}   & \multirow{3}{*}{$646 \times 893$ ($576878$)} & Proposed         & \multirow{3}{*}{32}          & 108            & 398            & \textbf{214.4}  & 24.0                 & 385117.3                     \\
		                                                      &                                              & Smac             &                              & 852            & 801869         & 133156.6        & 98833.8              & 133156.6                     \\
		                                                      &                                              & Hybrid $A^\ast$  &                              & 892            & 667329         & 112637.6        & 79073.0              & 112637.6                     \\
		\bottomrule
	\end{tabular}
	\par\smallskip
	\parbox{\linewidth}{\footnotesize\textit{Note:} All three maps are occupancy grids obtained by a custom in-house 2D ROS SLAM pipeline.}
\end{table*}

Table~\ref{tab:time_per_query} addresses the concern that timings should be statistical and evaluated across multiple environments rather than a single random case. For the proposed method, query time remains in the sub-millisecond regime across all three maps (mean between \SI{140.4}{\micro\second} and \SI{270.9}{\micro\second}). For single-shot planning on previously unseen maps, the total first-query time is dominated by the one-time marching preprocessing stage (\SI{280.0}{\milli\second}, \SI{440.1}{\milli\second}, and \SI{384.9}{\milli\second} for the three maps, respectively, as can be obtained from Fig.~\ref{fig:scaling_march}), after which subsequent queries remain microsecond-level. Smac and Hybrid $A^\ast$ do not require map-dependent marching preprocessing and therefore their first-query cost equals their per-query planning time.

For single-configuration-to-single-configuration planning, marching through the entire grid may be excessive. A more targeted approach is employed by introducing a stopping criterion where two wavefronts propagate from the start and goal locations, terminating upon intersection. At this point, a path can be reconstructed by merging the solutions of both waves using the same approach described in this work. Additionally, since the original marching method closely resembles Dijkstra’s algorithm, a greedy variant can be explored to accelerate pathfinding in scenarios where full-grid coverage is unnecessary.

The precomputed distance maps enable dynamic task allocation algorithms to assign tasks to the nearest available robot, improving fleet performance when dealing with many autonomous vehicles. Additionally, the global availability of optimal paths facilitates proactive traffic management (e.g. Fig.~\ref{fig:one_to_all} \& Fig.~\ref{fig:all_plots})., helping to predict and mitigate congestion before it leads to delays or collisions. In large-scale deployments, such as fulfillment centers with thousands of locations and hundreds of robots handling millions of tasks per day, these advantages become particularly valuable.

While full-grid marching incurs an upfront computational cost, the method remains viable for global path planning applications, where update rates above \SI{1}{\Hz} are generally sufficient, as the global planner is rarely the system bottleneck. Moreover, the planner consistently provides higher-quality paths that are both smoother and more efficient than those produced by conventional discretization and heuristic-based planners. This makes it particularly well-suited for scenarios requiring frequent path computations or global environmental awareness, such as fleet coordination, large-scale task allocation, and dynamic replanning in evolving environments.




\subsection{Robustness to Noisy Occupancy Grids and Real-World Maps}
\label{subsec:robustness}

The examples in Figs.~\ref{fig:marching_sample},~\ref{fig:one_to_all}, and~\ref{fig:all_plots} illustrate the behavior of the proposed kinematically-constrained marching scheme on idealized occupancy grids. In order to address the concern that real maps are noisy and rarely provide exact obstacle boundaries, we perform an additional robustness study on both synthetically corrupted grids and occupancy maps obtained from a real 2D SLAM pipeline in ROS.

\subsubsection{Synthetic noise on a structured occupancy grid}

We first consider the structured $551 \times 771$ occupancy grid shown to the right in Fig.~\ref{fig:one_to_all} and define two distinct sets of \{start, goal\} configurations, referred to as set~A and set~B. These four configurations are chosen such that the resulting optimal paths traverse long corridors and narrow passages, making them sensitive to changes in obstacle geometry. For each set we evaluate the proposed marching scheme on the nominal (noise-free) map and on ten noisy maps obtained by perturbing the occupancy grid (injecting noise).

Two types of corruption are applied directly to the binary occupancy grid. The first is a structural perturbation of obstacle boundaries. We apply a morphological dilation operation, using disk kernels with defined radii of $1$ and $2$ pixels respectively, which expand the occupied regions by the specified radius. This dilation inflates obstacles and perturbs corridor widths, locally closing or narrowing passages. The second type of corruption is a stochastic salt-and-pepper noise model: each free cell is flipped to occupied and each occupied cell is flipped to free with a fixed probability $\mathcal{P}$. In the low-noise setting, we use a dilation radius of $1$ cell and $\mathcal{P} = 0.01$; in the high-noise setting, we increase the radius to $2$ cells and the flip probability to $\mathcal{P} = 0.05$. For each noise level and each \{start, goal\} set, we generate five independent noisy maps (five random seeds), yielding ten noisy realizations per set in addition to the original map.

\begin{figure}[!t]
	\centering
	\setlength{\tabcolsep}{1pt}

	\begin{tabular}{cc}
		\includegraphics[width=0.48\columnwidth]{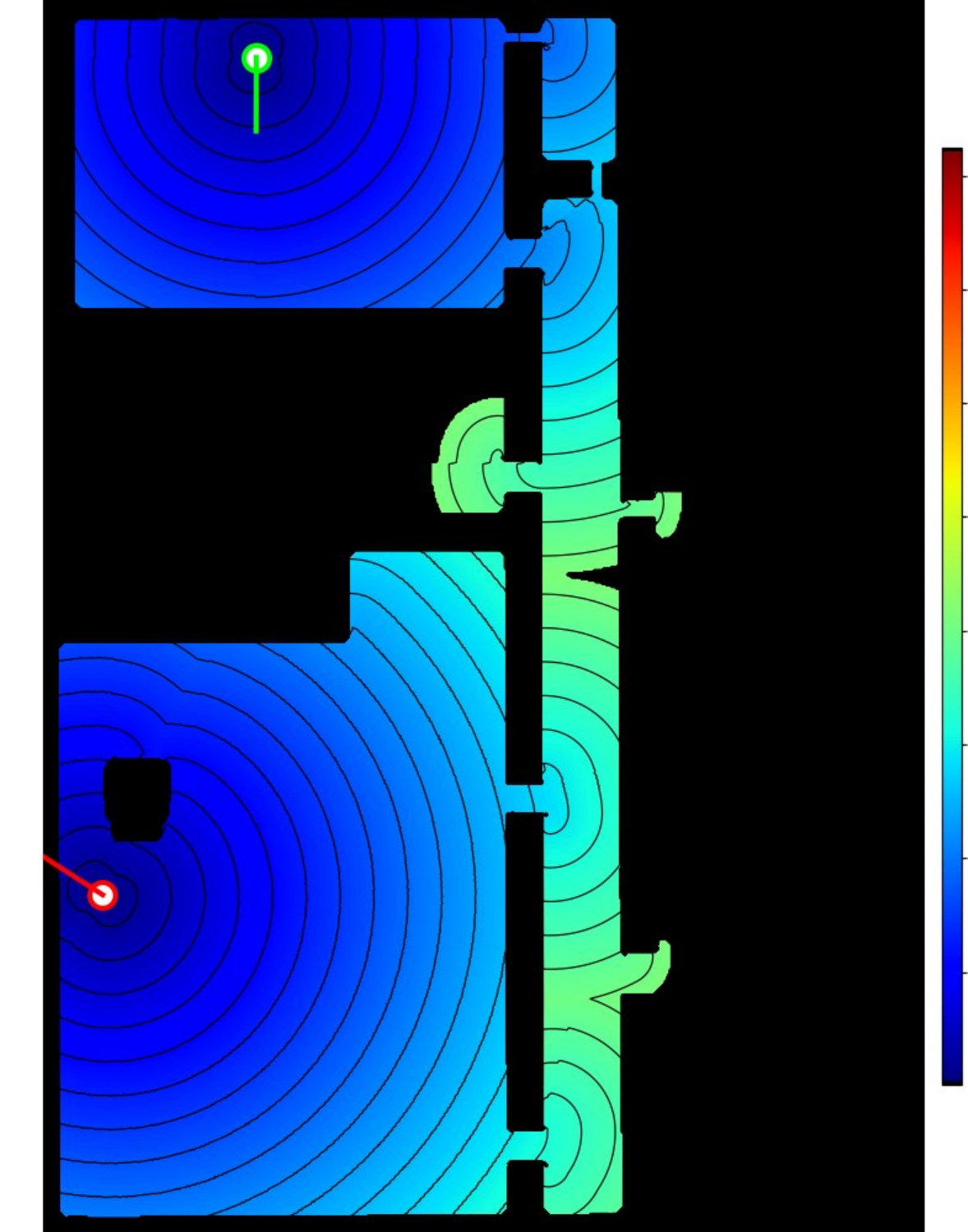}    &
		\includegraphics[width=0.48\columnwidth]{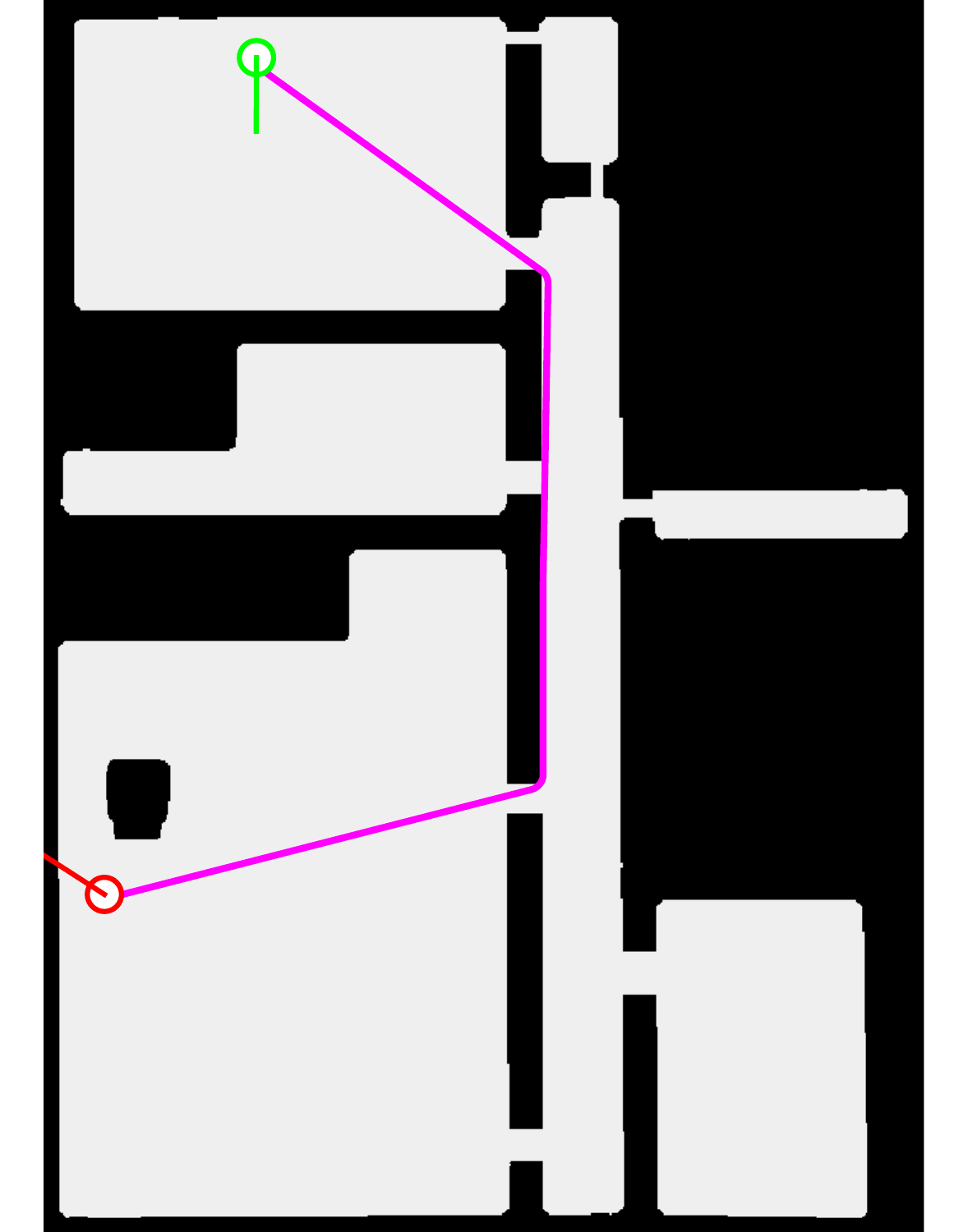}    \\
		\includegraphics[width=0.48\columnwidth]{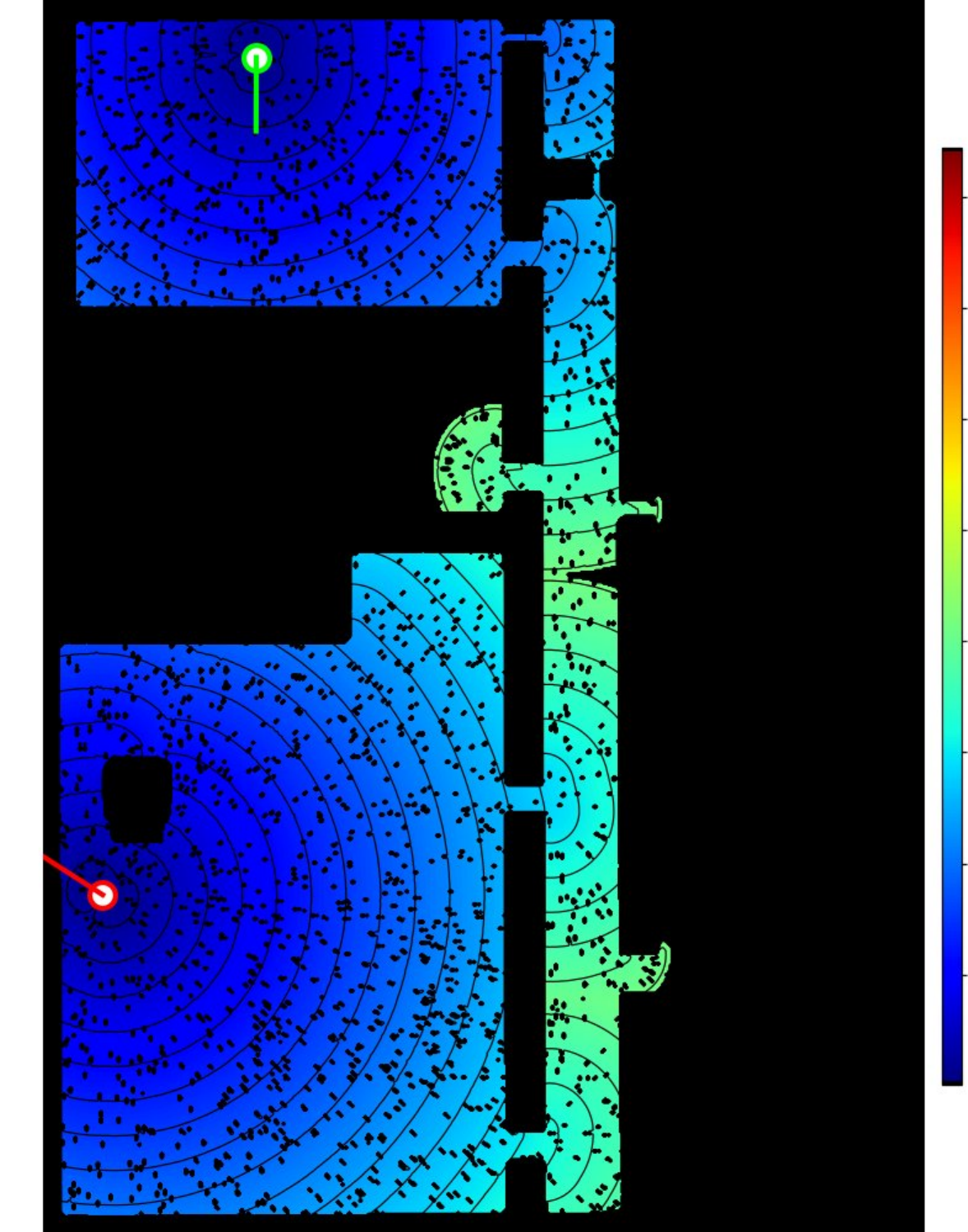} &
		\includegraphics[width=0.48\columnwidth]{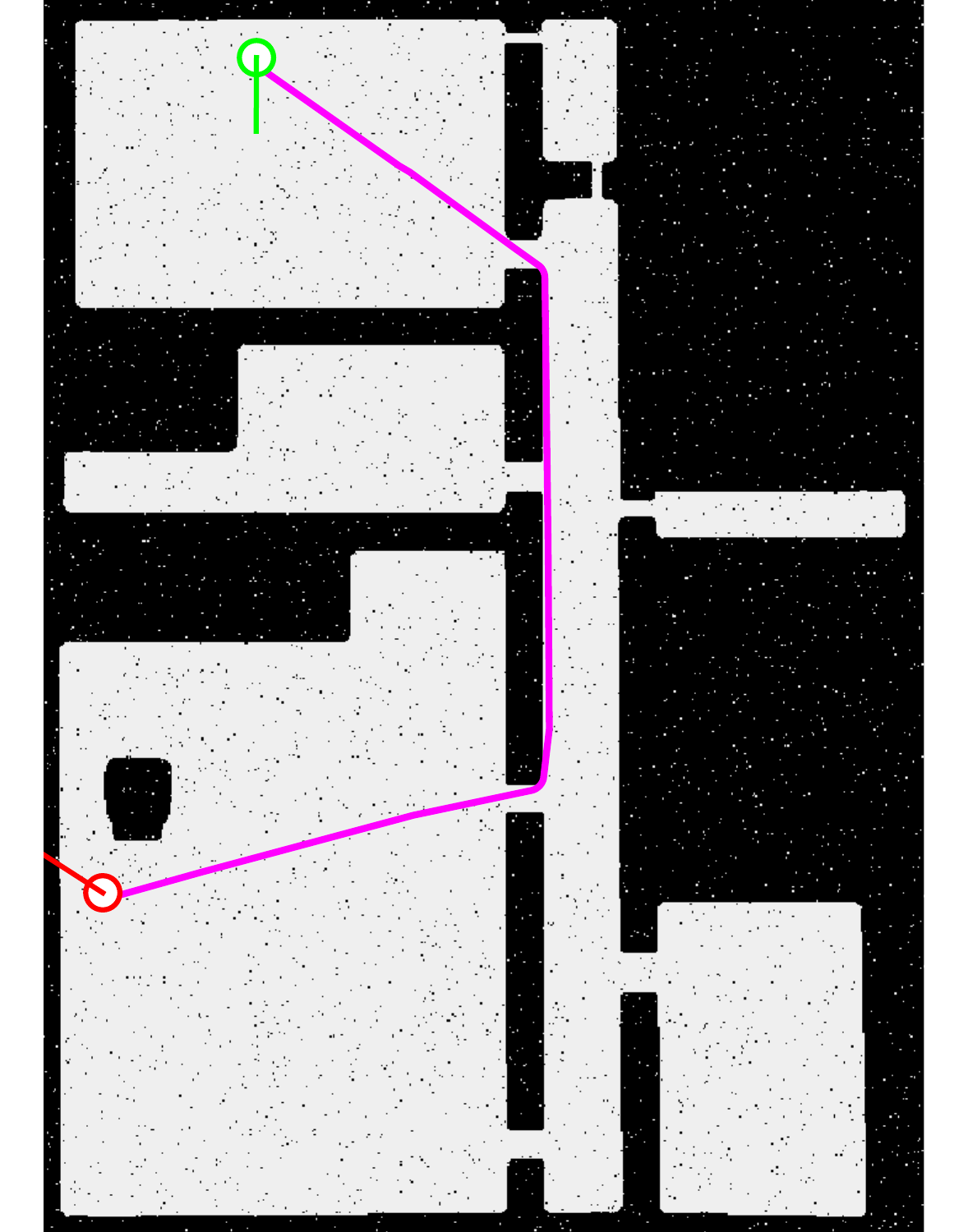} \\
		\includegraphics[width=0.48\columnwidth]{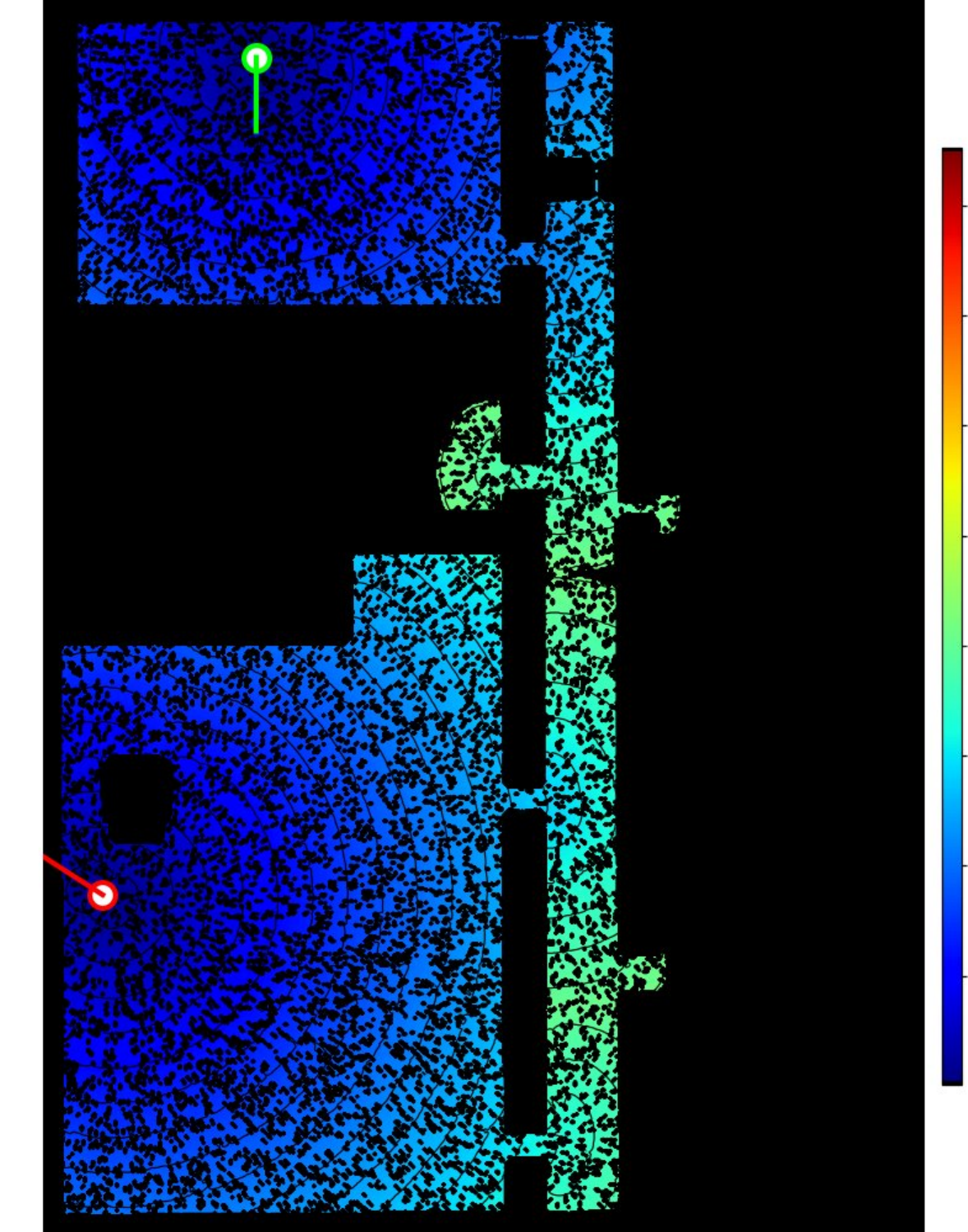} &
		\includegraphics[width=0.48\columnwidth]{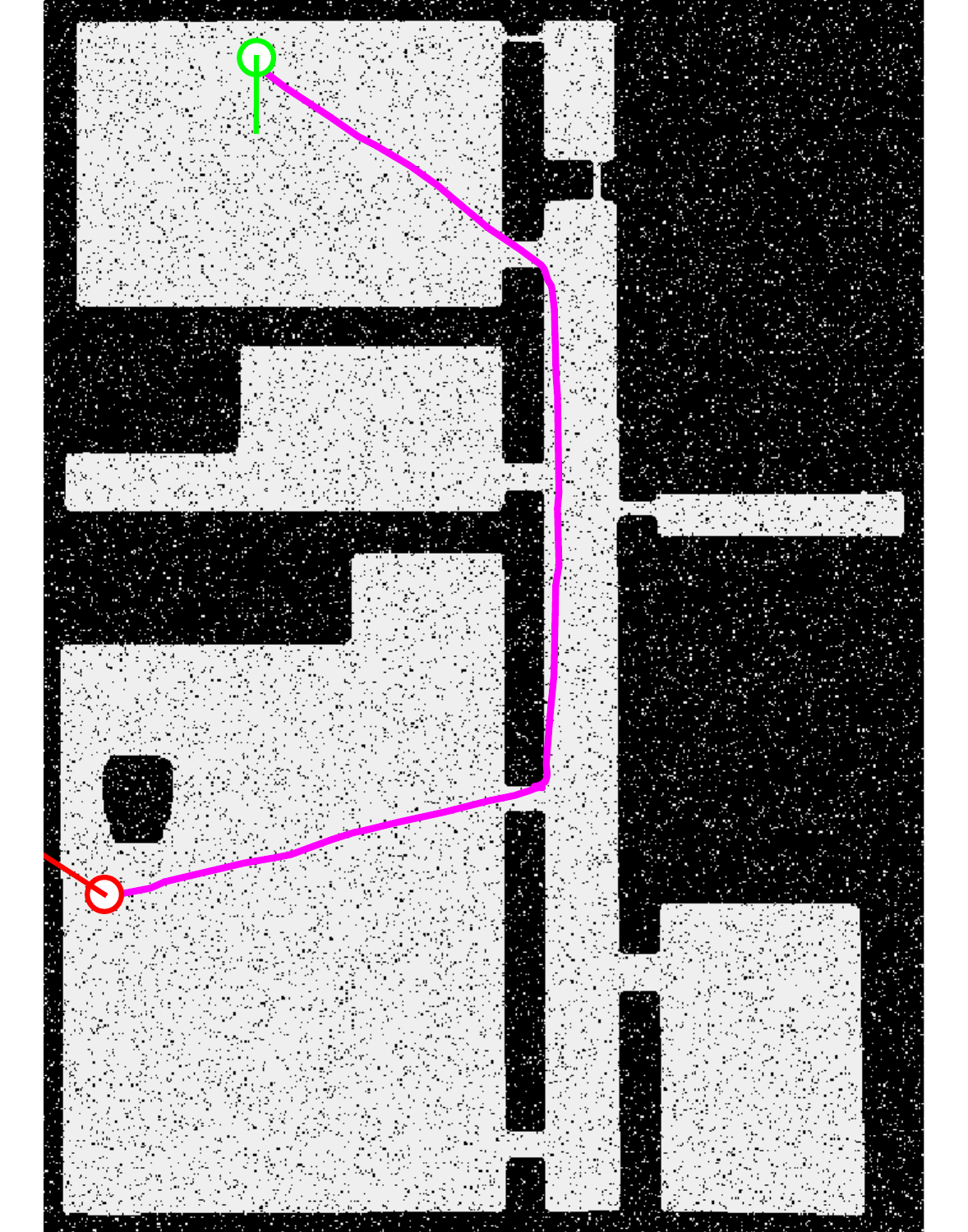} \\
	\end{tabular}
	\caption{Robustness of kinematically-constrained marching on a structured $551 \times 771$ occupancy grid for \{start, goal\} set~A under increasing map noise. Each row shows a pair of results: the left image depicts the computed Reeds--Shepp distance map with start and goal configurations marked in green and red, respectively; the right image shows the corresponding occupancy grid with the reconstructed optimal path overlaid in magenta. Obstacles are marked in black, and contour lines represent level sets of the distance function. The first row corresponds to the original (noise-free) map. The second and third rows show representative noisy realizations obtained by combining structural obstacle dilation (disk radius $1$ and $2$ cells, respectively) with salt-and-pepper noise that flips free and occupied cells with probability $\mathcal{P} = 0.01$ and $\mathcal{P} = 0.05$. In all cases, the marching process completes and a collision-free, kinematically feasible Reeds--Shepp path is recovered. For set~A, the nominal path length is $829.3$ units; the average deviation over five noisy realizations is only $+0.9$~units (low noise) and $+17.2$~units (high noise). Minimum turning radius: $r = 10$ units.}

	\label{fig:robustness_A}
\end{figure}

\begin{figure}[ht!]
	\centering
	\setlength{\tabcolsep}{1pt}

	\begin{tabular}{cc}
		\includegraphics[width=0.48\columnwidth]{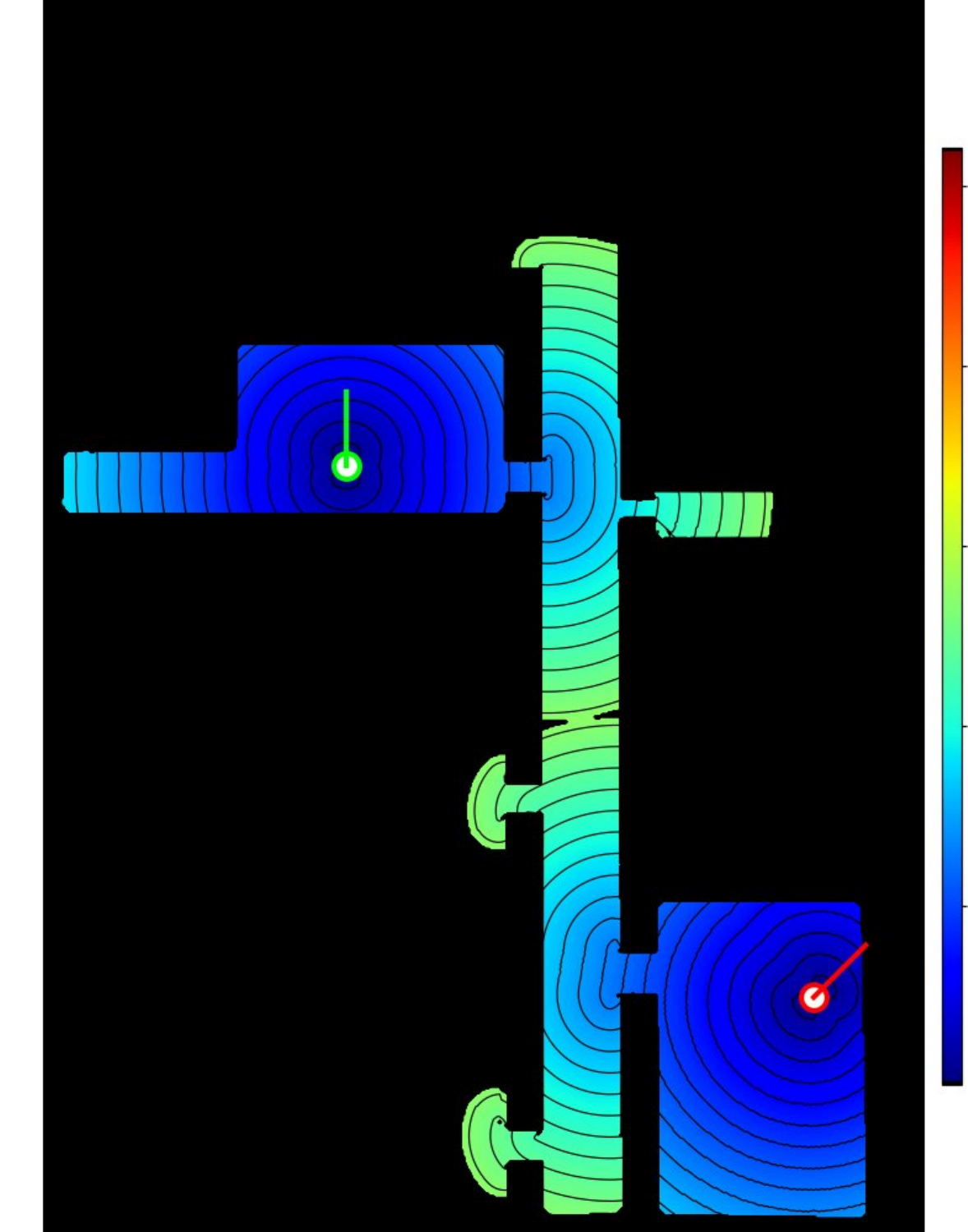}    &
		\includegraphics[width=0.48\columnwidth]{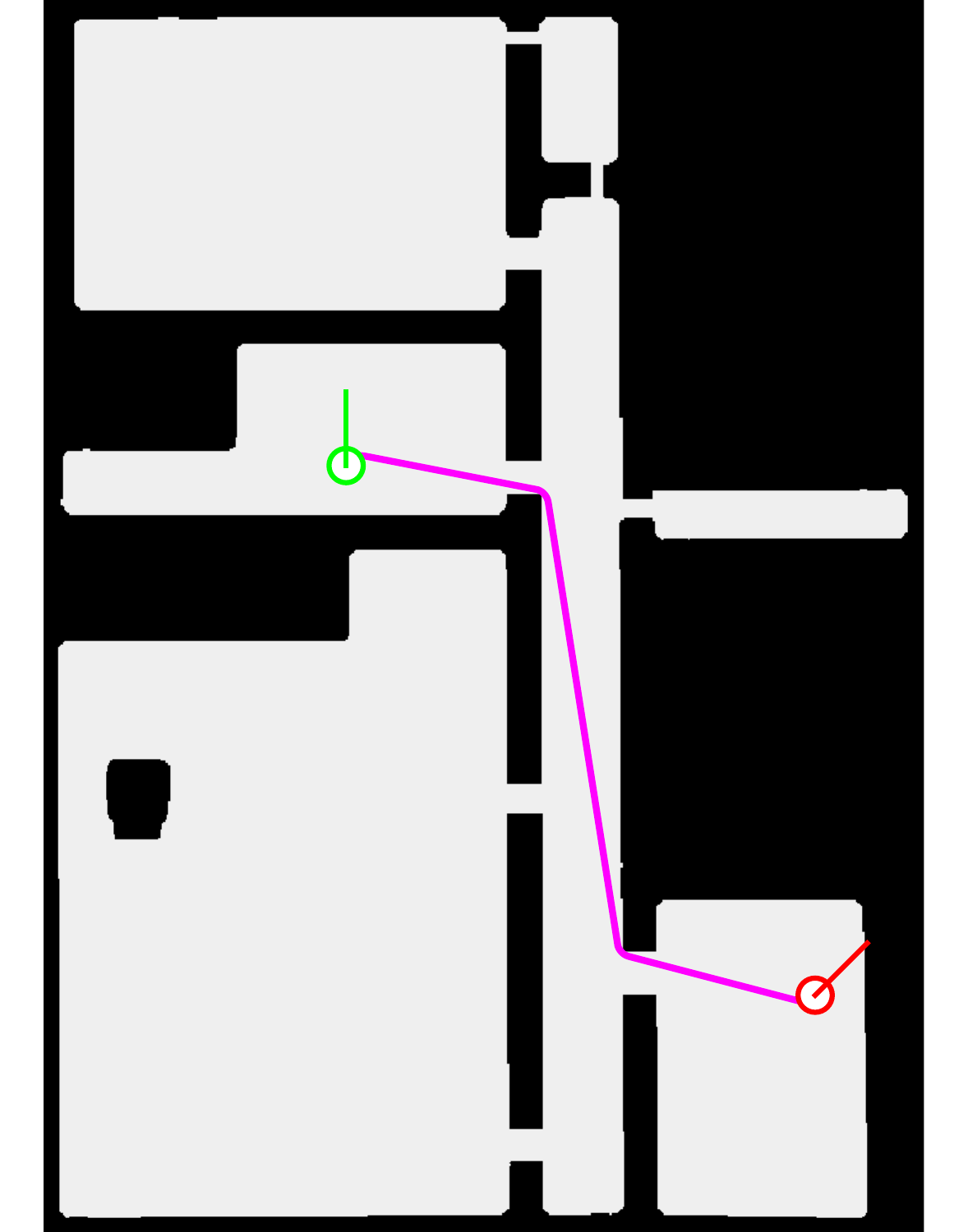}    \\
		\includegraphics[width=0.48\columnwidth]{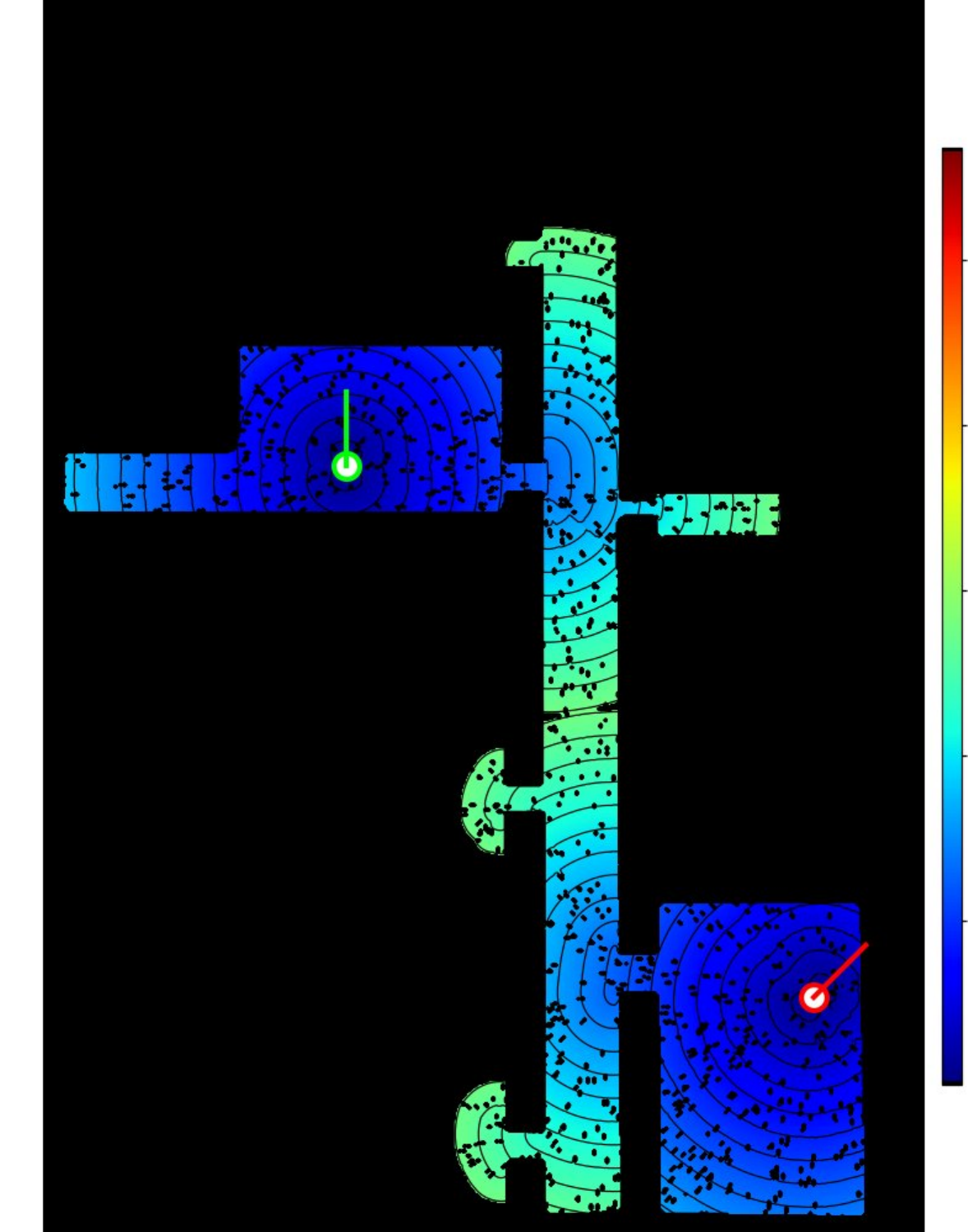} &
		\includegraphics[width=0.48\columnwidth]{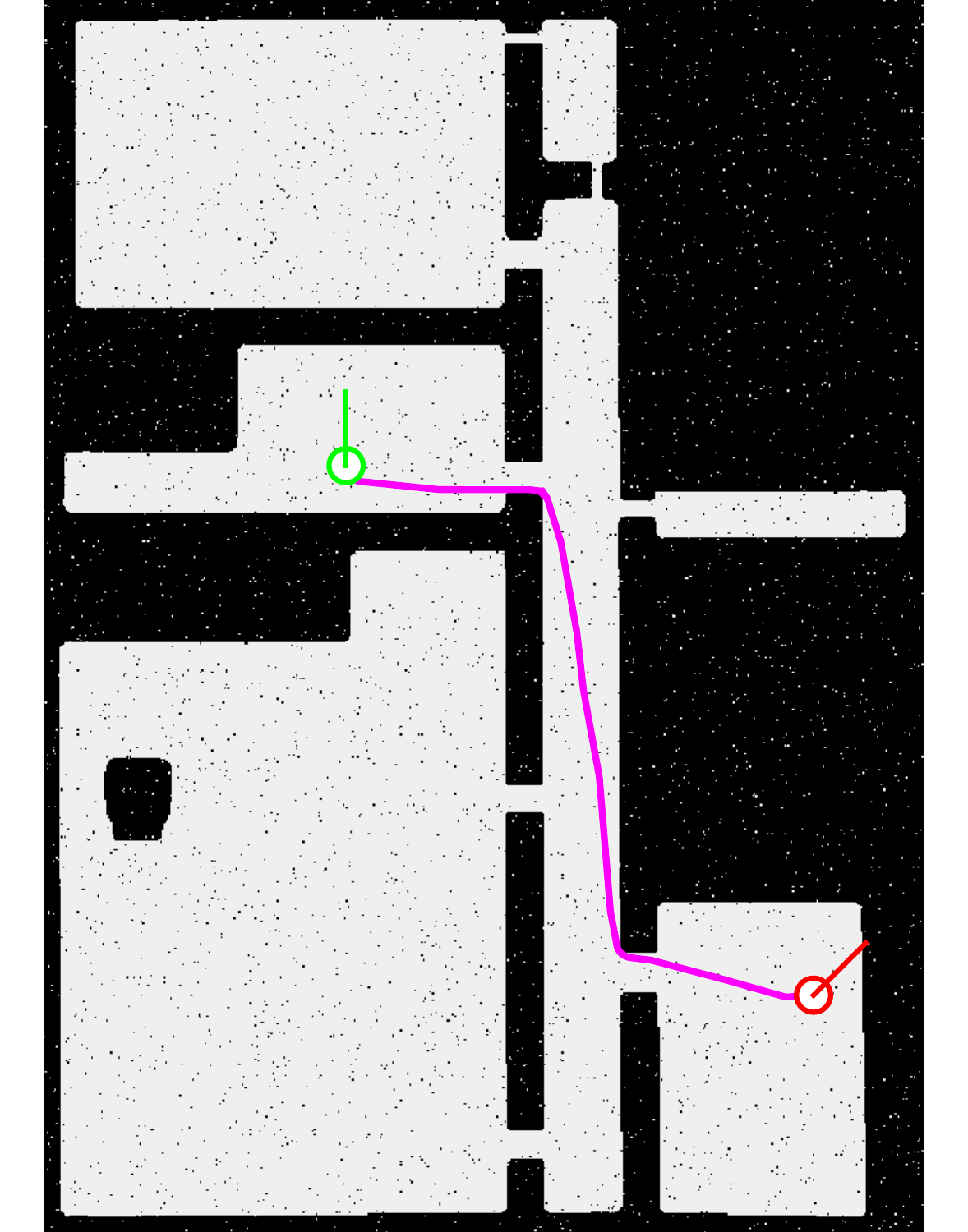} \\
		\includegraphics[width=0.48\columnwidth]{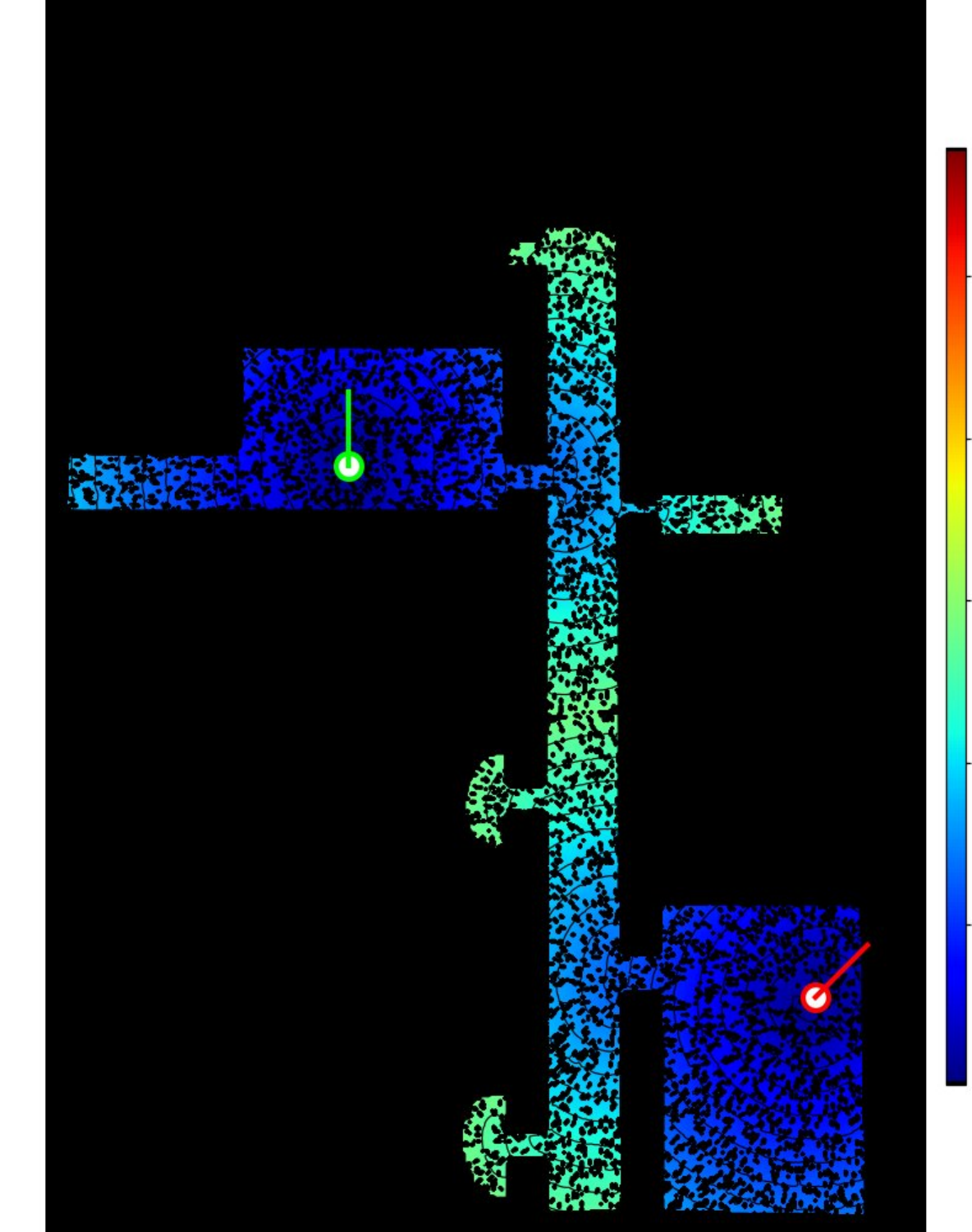} &
		\includegraphics[width=0.48\columnwidth]{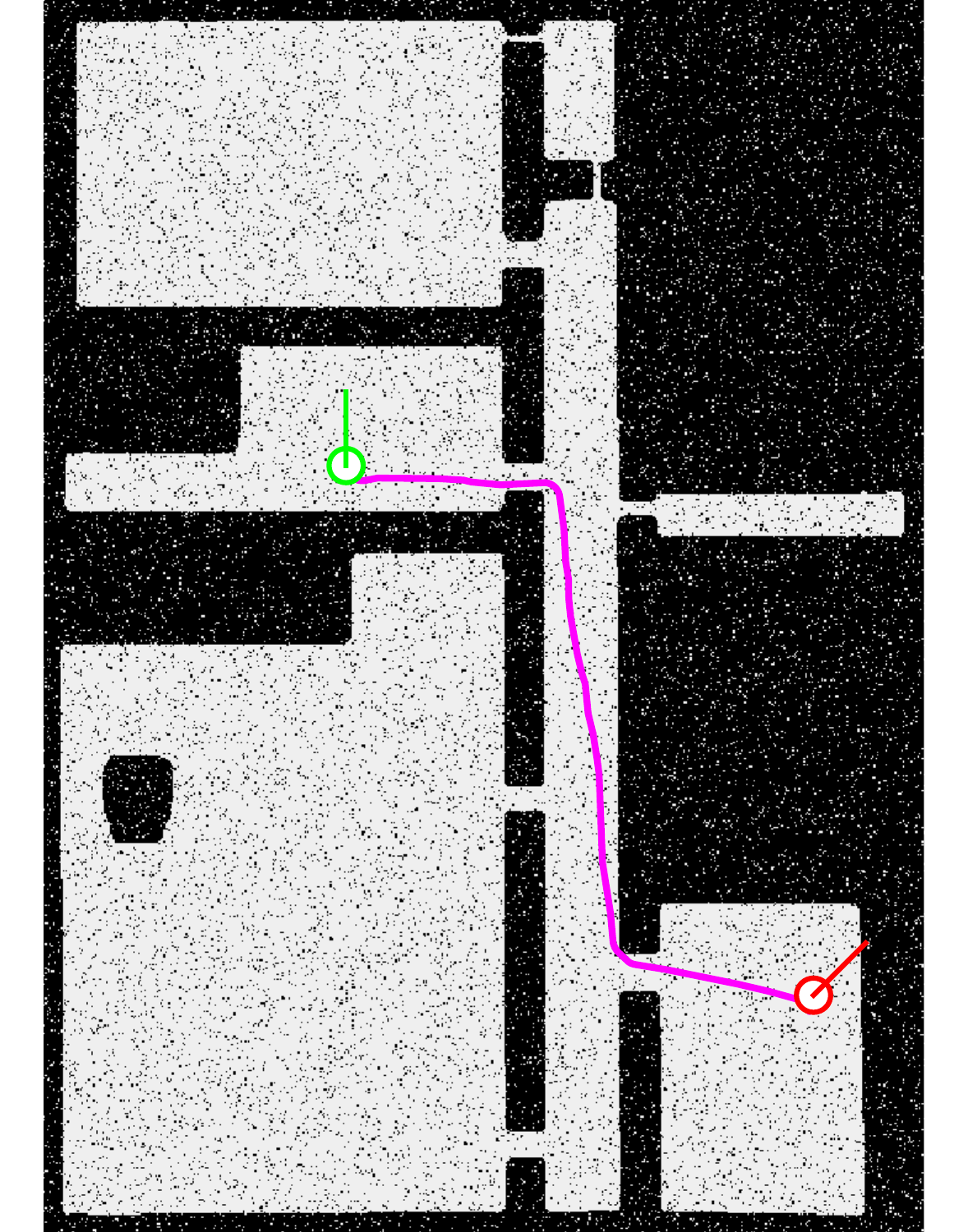} \\
	\end{tabular}

	\caption{Robustness of kinematically-constrained marching on the same structured $551 \times 771$ occupancy grid for a different \{start, goal\} pair (set~B). The layout matches Fig.~\ref{fig:robustness_A}: each row shows a distance map (left) and the corresponding occupancy grid with the optimal Reeds--Shepp path (right). The first row uses the original map, while the second and third rows illustrate representative noisy maps obtained by dilating obstacles with disk radii $1$ and $2$ cells and injecting salt-and-pepper noise with flip probabilities $\mathcal{P} = 0.01$ and $\mathcal{P} = 0.05$, respectively. Despite the substantial clutter introduced into the occupancy grid, marching converges in all experiments and returns collision-free, kinematically feasible paths that adapt to the perturbed geometry. For set~B, the nominal path length is $548.9$ units; over five noisy realizations per level, the mean deviation is $+13.2$~units for the low-noise case and $+18.1$~units for the high-noise case. Minimum turning radius: $r = 10$ units.}
	\label{fig:robustness_B}
\end{figure}

Figures~\ref{fig:robustness_A} and~\ref{fig:robustness_B} show representative results for sets~A and~B, respectively. In both figures, the first row corresponds to the original map, while the second and third rows illustrate a single noisy realization for the low- and high-noise settings. The left column in each row displays the computed Reeds--Shepp distance map with start and goal configurations marked in green and red, respectively, and contour lines indicating the level sets of the distance function. The right column shows the corresponding occupancy grid with the reconstructed optimal Reeds--Shepp path overlaid in magenta.

Across all experiments (two \{start, goal\} sets, two noise levels and types, and five random seeds per level), the proposed algorithm converged without numerical issues. In every case, the distance field propagated over the relevant region of the grid and the algorithm successfully reconstructed a collision-free, kinematically feasible Reeds--Shepp path between the prescribed start and goal configurations. The empirical success rate is thus $100\%$ over the twenty noisy maps evaluated. Marching was set to terminate when the start and goal wavefronts met so not all grid cells were processed.

We also quantify the effect of map noise on the resulting path lengths. For set~A, the nominal path length on the original map is $829.3$~units. Over the five low-noise realizations (radius~1, $\mathcal{P} = 0.01$), the mean deviation from this nominal value is only $+0.9$~units, corresponding to a relative change of approximately $0.11\%$. For the five high-noise realizations (radius~2, $\mathcal{P} = 0.05$), the mean deviation increases to $+17.2$~units, or about $2.1\%$. For set~B, the nominal path length is $548.9$~units. The average deviation is $+13.2$~units ($\approx 2.4\%$) in the low-noise case and $+18.1$~units ($\approx 3.3\%$) in the high-noise case. Despite the aggressive salt-and-pepper noise and structural distortion of the obstacles, the computed paths remain close in cost to the nominal solution and adapt smoothly to the perturbed geometry.


These observations highlight several desirable properties of the proposed method. First, the visibility-based marching scheme underlying our Reeds--Shepp solver is monotone and numerically stable, so local perturbations of the occupancy grid primarily affect the distance function locally and do not cause divergence, oscillations, or other numerical instabilities. Second, the Reeds--Shepp update step relies on closed-form expressions involving trigonometric and transcendental functions (e.g., \texttt{asin}, \texttt{acos}, \texttt{atan2}, square roots, and divisions). Our implementation explicitly guards against singular and degenerate cases by clamping arguments, handling limiting configurations, and avoiding undefined operations (such as square roots of negative values or divisions by quantities close to zero). As a result, the marching algorithm remains well-defined over the full configuration space and, in thousands of runs on maps with hundreds of thousands to millions of grid cells, we did not observe numerical breakdowns or catastrophic failures. At the same time, it is important to note that the planner treats the occupancy grid as ground truth: if the map underestimates obstacle extents, any grid-based planner---including ours---may produce a path that would intersect the true geometry. The noisy-map experiments therefore demonstrate algorithmic robustness of the marching scheme and its implementation to mapping artifacts and trigonometric edge cases, rather than guaranteed safety under arbitrarily erroneous maps.

\subsubsection{Real-world occupancy grids from ROS SLAM}

\begin{figure*}[t]
	\centering

	\includegraphics[width=0.24\textwidth]{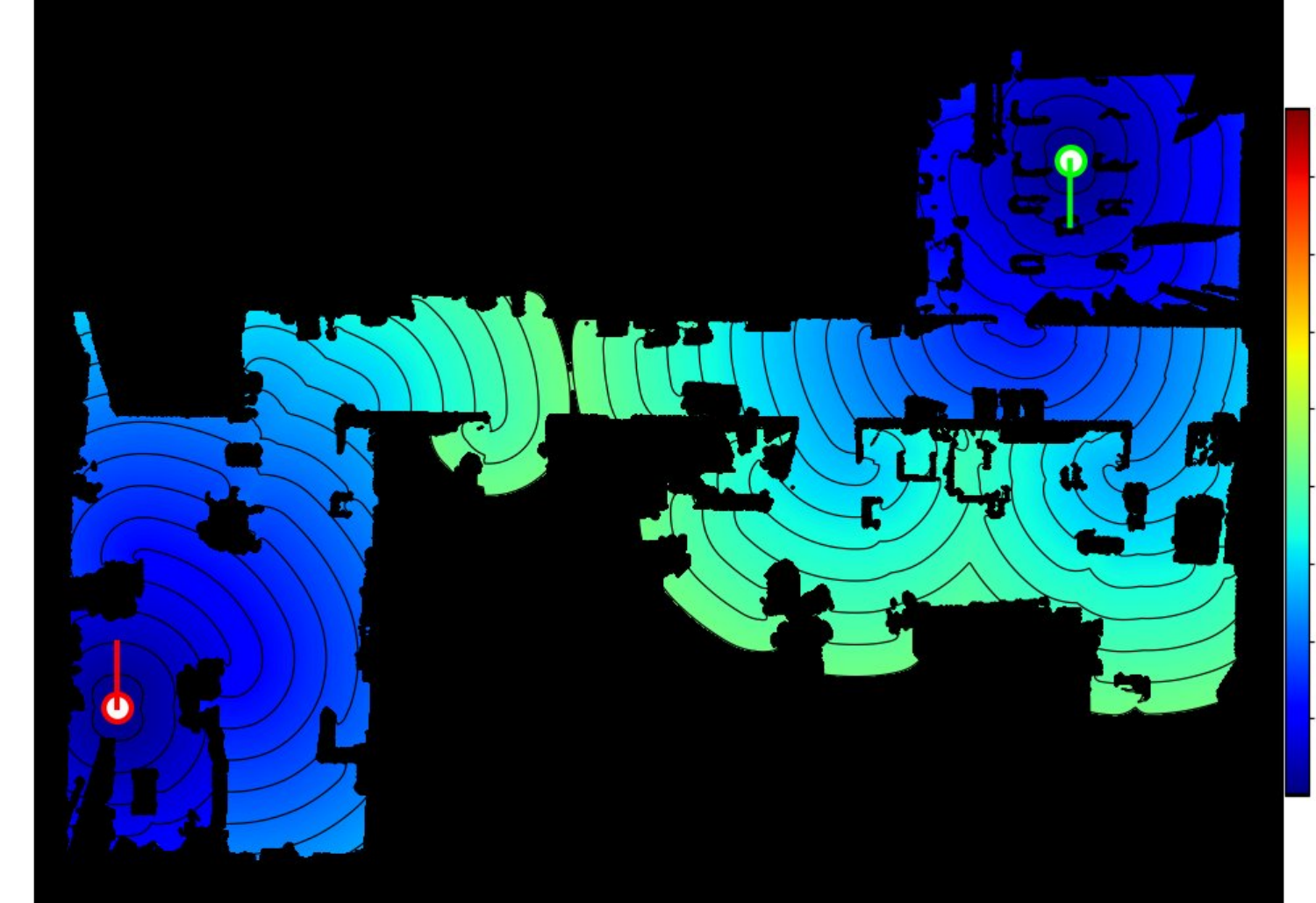}\hfill
	\includegraphics[width=0.24\textwidth]{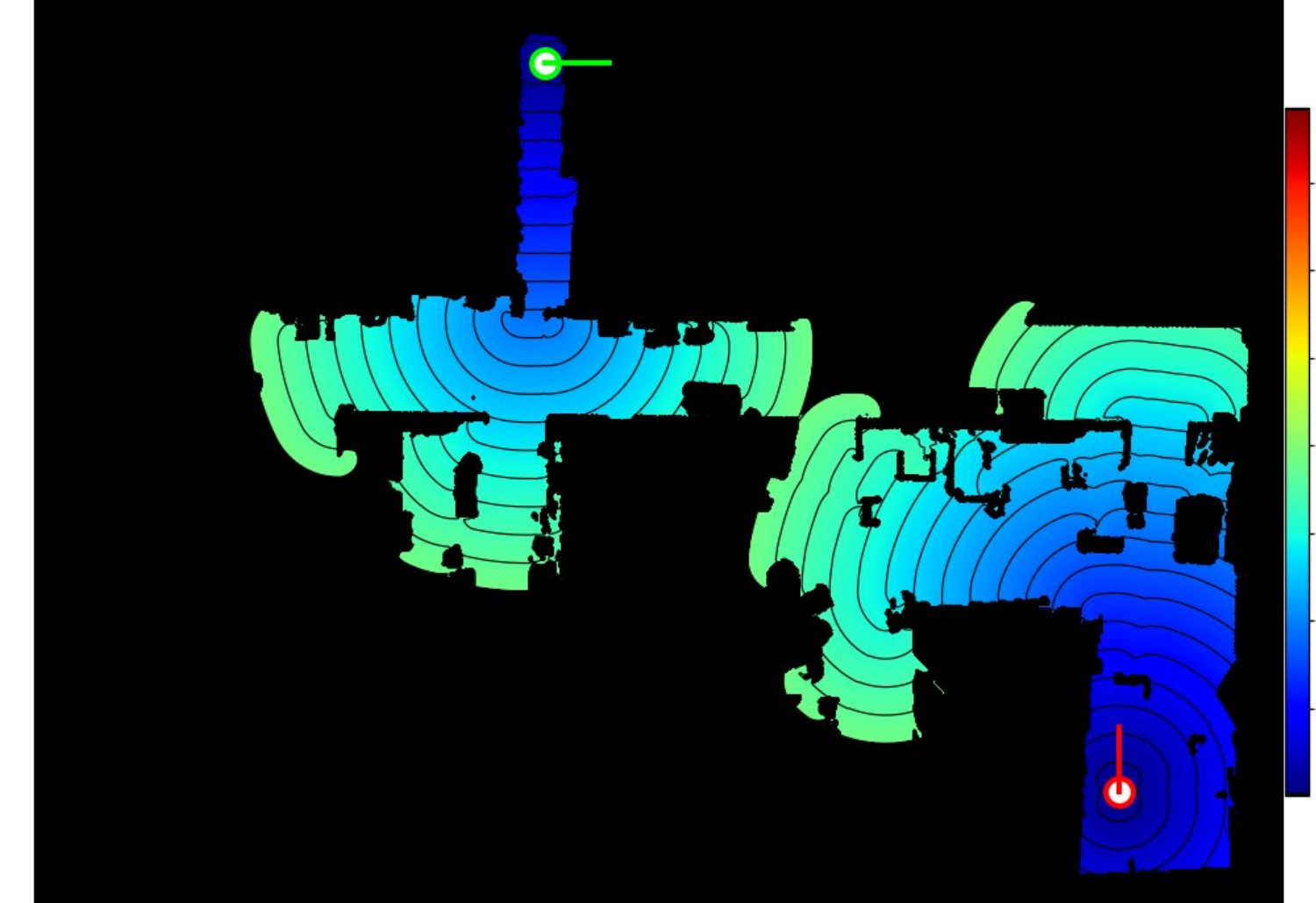}\hfill
	\includegraphics[width=0.24\textwidth]{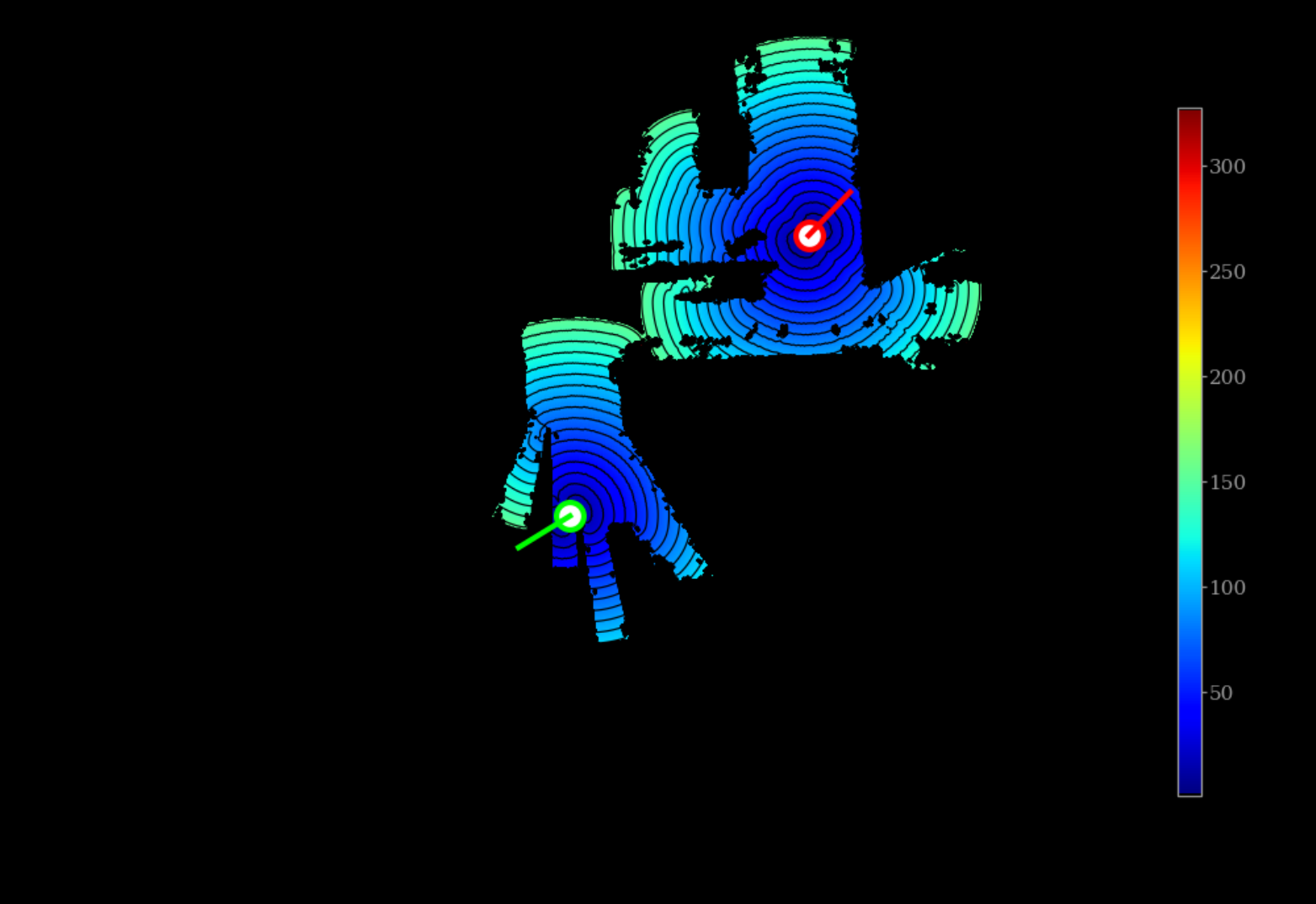}\hfill
	\includegraphics[width=0.24\textwidth]{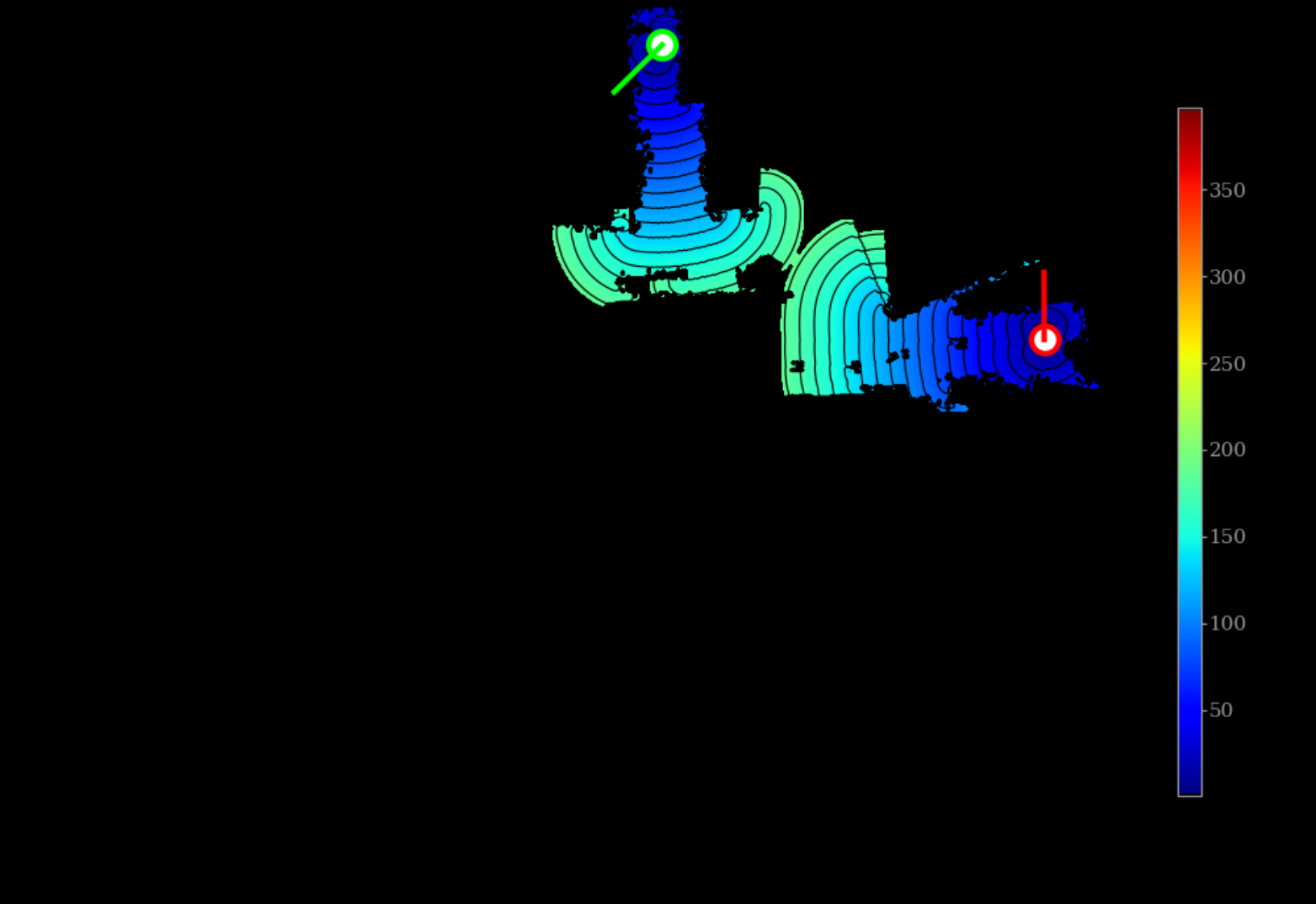}\\[0.8em]

	\includegraphics[width=0.24\textwidth]{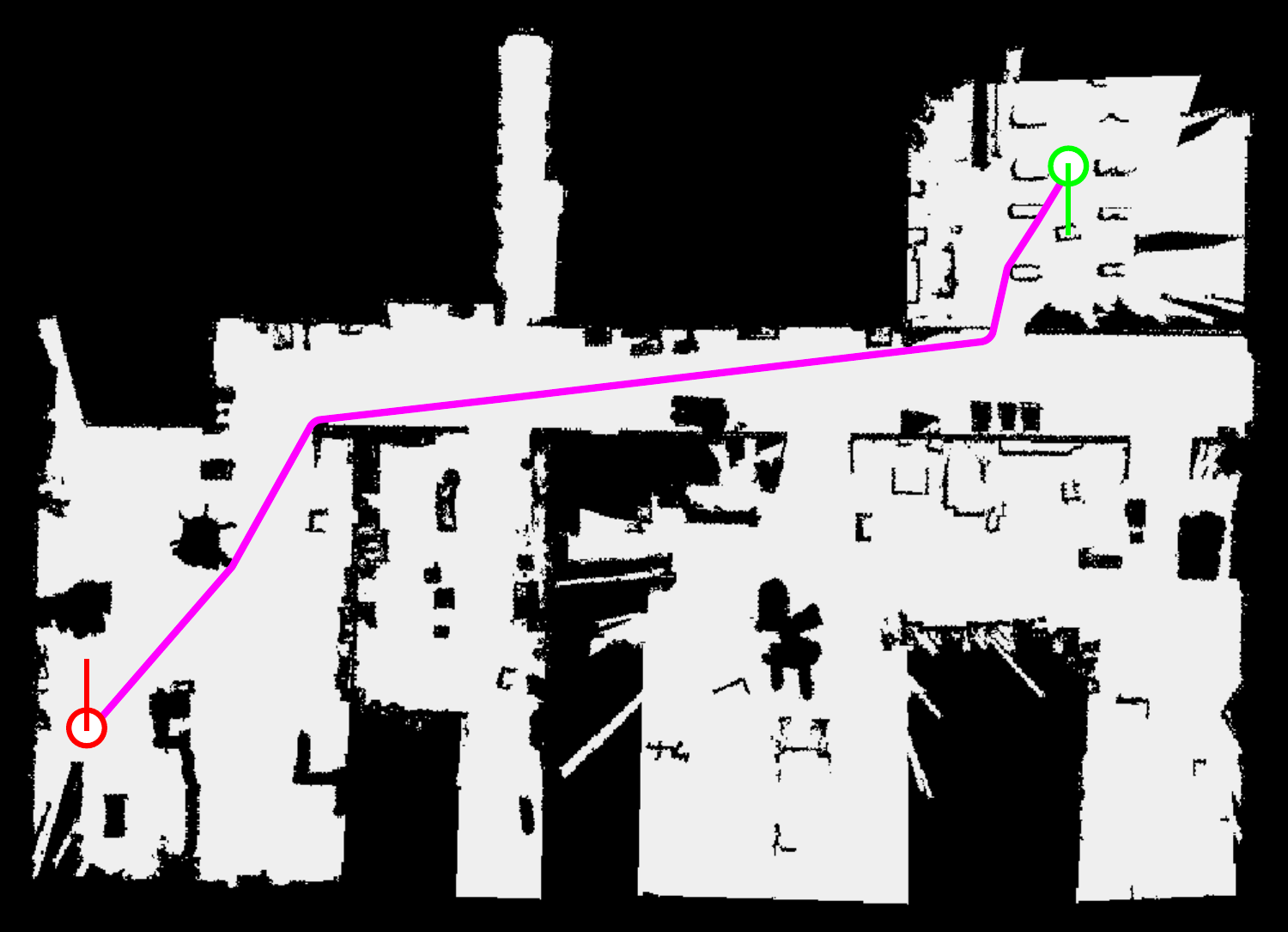}\hfill
	\includegraphics[width=0.24\textwidth]{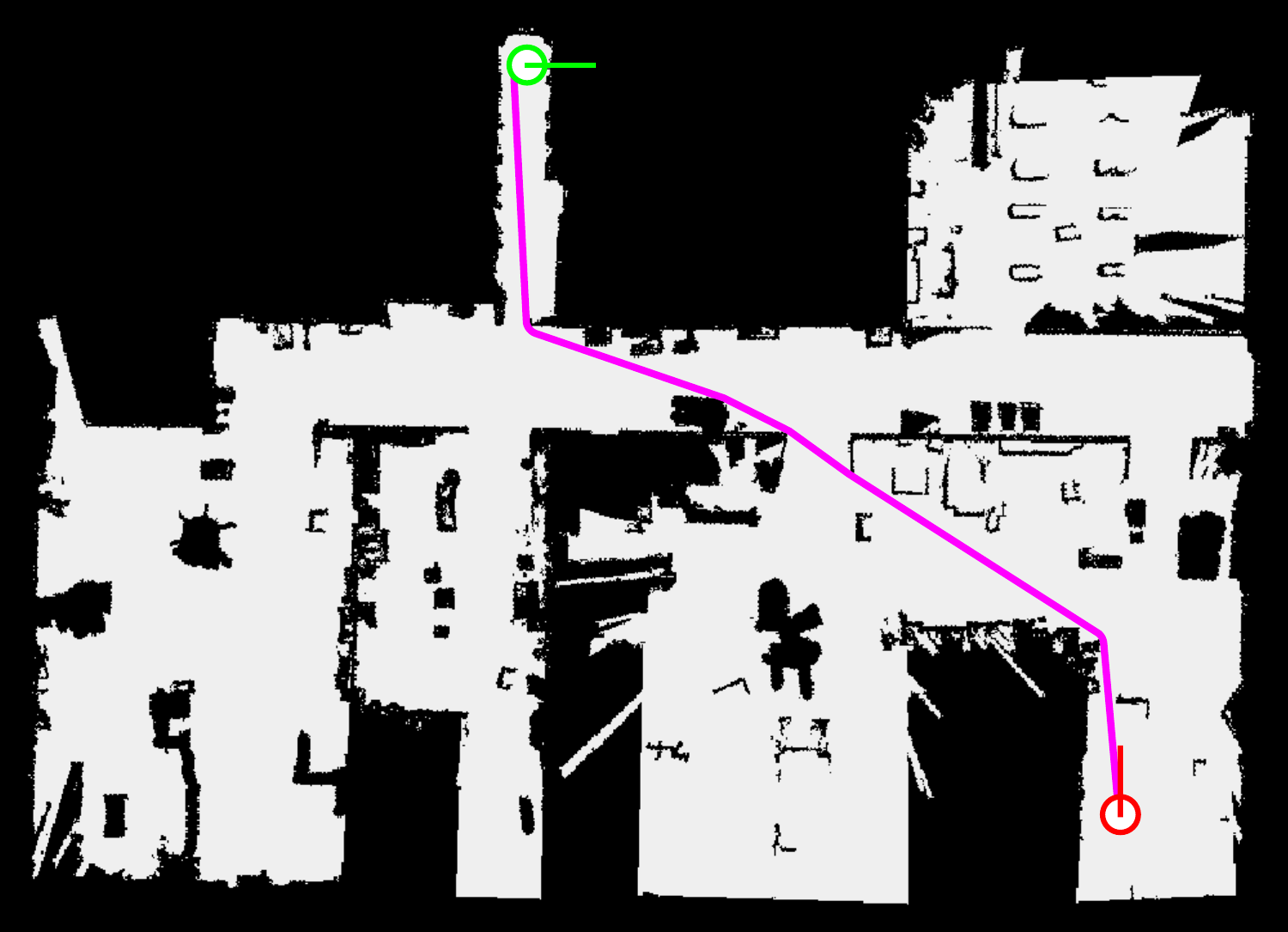}\hfill
	\includegraphics[width=0.24\textwidth]{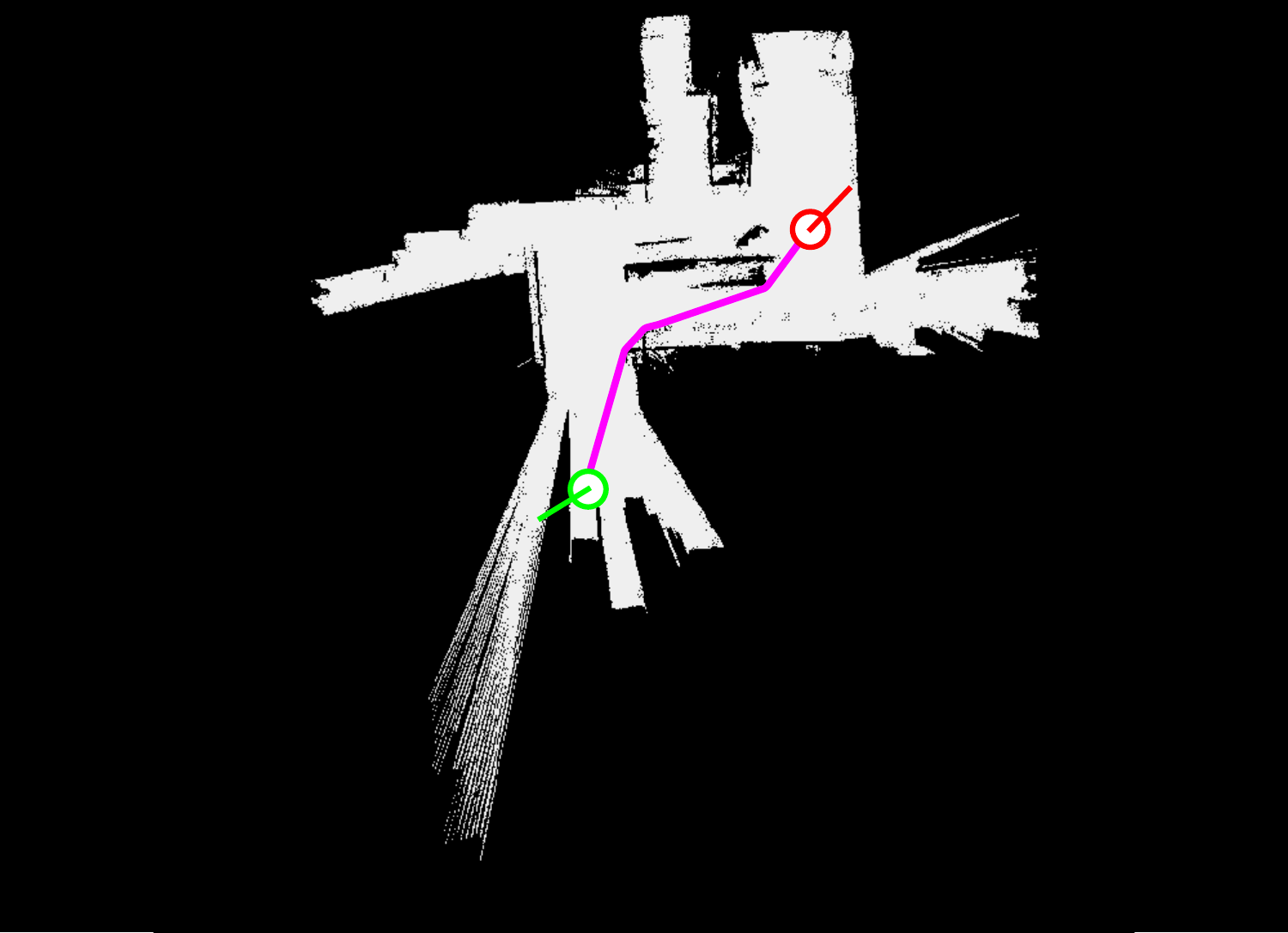}\hfill
	\includegraphics[width=0.24\textwidth]{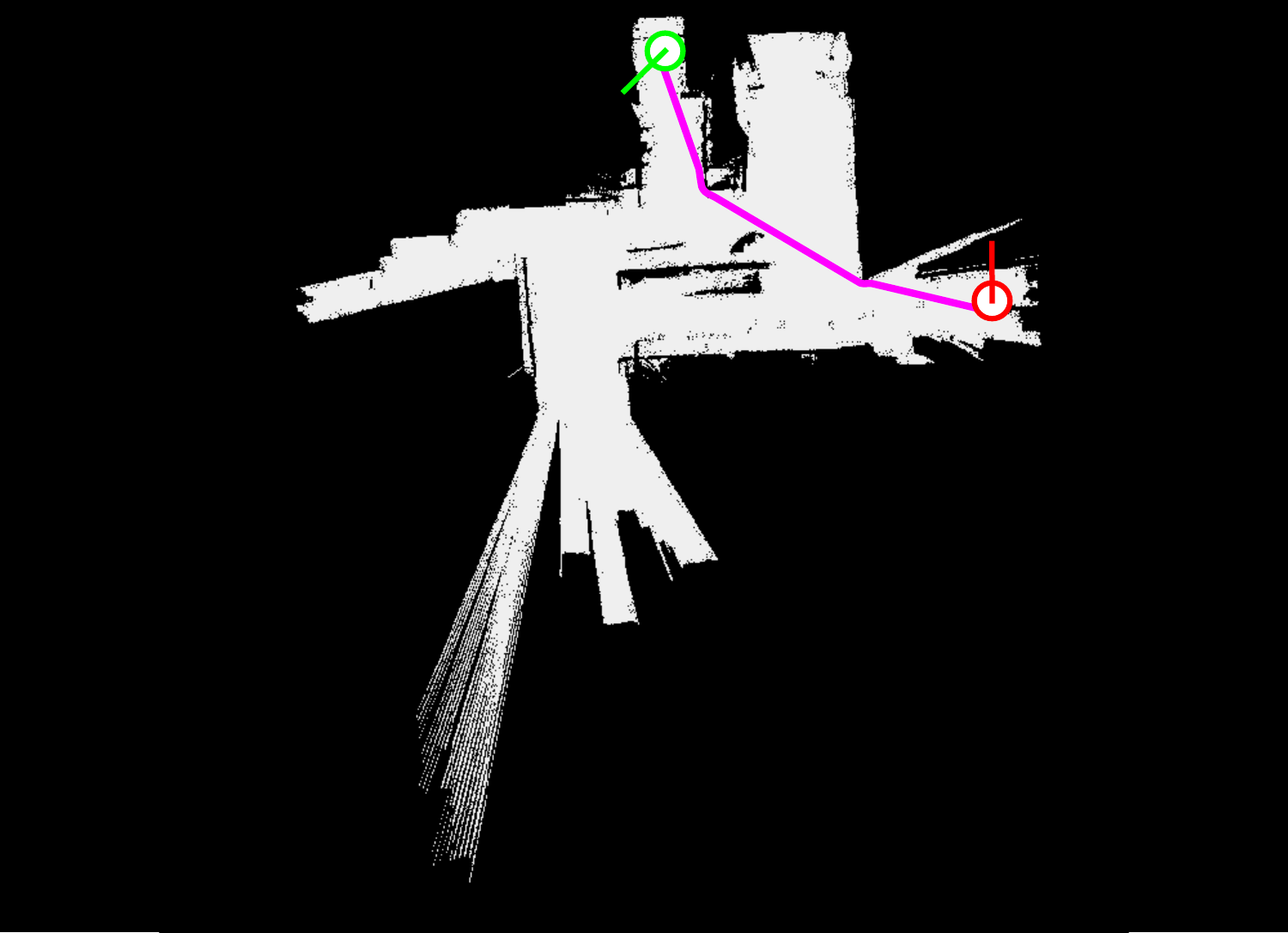}

	\caption{Examples of kinematically-constrained marching on occupancy grids obtained from real environments using a 2D SLAM pipeline in ROS. The top row shows the computed Reeds--Shepp distance maps for four representative \{start, goal\} configurations in two different mapped environments; start and goal configurations are marked in green and red, respectively, and contour lines depict level sets of the distance function. The bottom row shows the corresponding occupancy grids with the reconstructed optimal Reeds--Shepp paths overlaid in magenta. The maps exhibit typical artifacts from real-world sensing and mapping, including irregular obstacle boundaries, missing data, and spurious occupied cells. Nevertheless, the marching process converges in all cases and produces smooth, kinematically feasible paths through the cluttered free space. Minimum turning radius: $r = 10$ units.}
	\label{fig:2x4}
\end{figure*}

To further evaluate performance on realistic maps, we apply the proposed solver to occupancy grids constructed from laser range data using a 2D SLAM pipeline in ROS. As noted in the table note for Table~\ref{tab:time_per_query}, all real-world maps used here were obtained with a custom in-house ROS 2D SLAM pipeline. Figure~\ref{fig:2x4} shows four representative \{start, goal\} configurations drawn from two distinct mapped environments. The top row displays the corresponding Reeds--Shepp distance maps, while the bottom row shows the occupancy grids with the optimal paths overlaid. These maps exhibit typical real-world imperfections, including irregular obstacle boundaries, missing returns, and spurious occupied cells due to sensor noise and dynamic objects. Marching is also terminated when the start and goal wavefronts meet, so not all grid cells are processed.

Despite these artifacts, the marching process again converges in all cases and produces smooth, kinematically feasible Reeds--Shepp paths that navigate around clutter and through narrow passages. Consistent with the preceding salt-and-pepper and dilation perturbation study, we observe no qualitatively different solver behavior on these SLAM maps within the evaluated scenarios: convergence is preserved and path geometry adapts to local map irregularities in the same manner. Combined with the synthetic-noise experiments on the structured grid, these results indicate that the proposed method is not limited to ideal polygonal environments and remains practically robust on noisy occupancy grids produced by standard mapping systems.

\subsection{Scalability with Map Size}
\label{subsec:scalability}

Section~\ref{subsec:RS_complexity} shows that the proposed visibility-based marching method has practical complexity $O(n)$ in the number of grid cells $n$, with theoretical complexity $O(n \log n)$ due to the priority queue, and path query complexity $O(m)$ in the number of waypoints $m$ in the reconstructed path. We now provide an empirical study of scalability with respect to map size.

We construct a base $100 \times 100$ occupancy grid and generate larger maps by uniformly scaling this grid up to $2000 \times 2000$ cells using nearest-neighbor interpolation. This yields maps with $n$ ranging from $10^{4}$ to $4 \times 10^{6}$ grid cells, which corresponds to a \SI{100}{\meter} $\times{}$ \SI{100}{\meter} environment at a resolution of \SI{0.05}{\meter} per cell. For each map size, we keep the same start and goal configurations in normalized coordinates and scale the minimum turning radius proportionally to the map size (so that the relative vehicle footprint remains constant). For each grid size we run the Reeds--Shepp marching procedure five times and record the total marching time. We also measure the time required to perform a path query from the precomputed distance and parent information. All timings are averaged over the five runs.

\begin{figure}[t]
	\centering
	\includegraphics[width=\columnwidth]{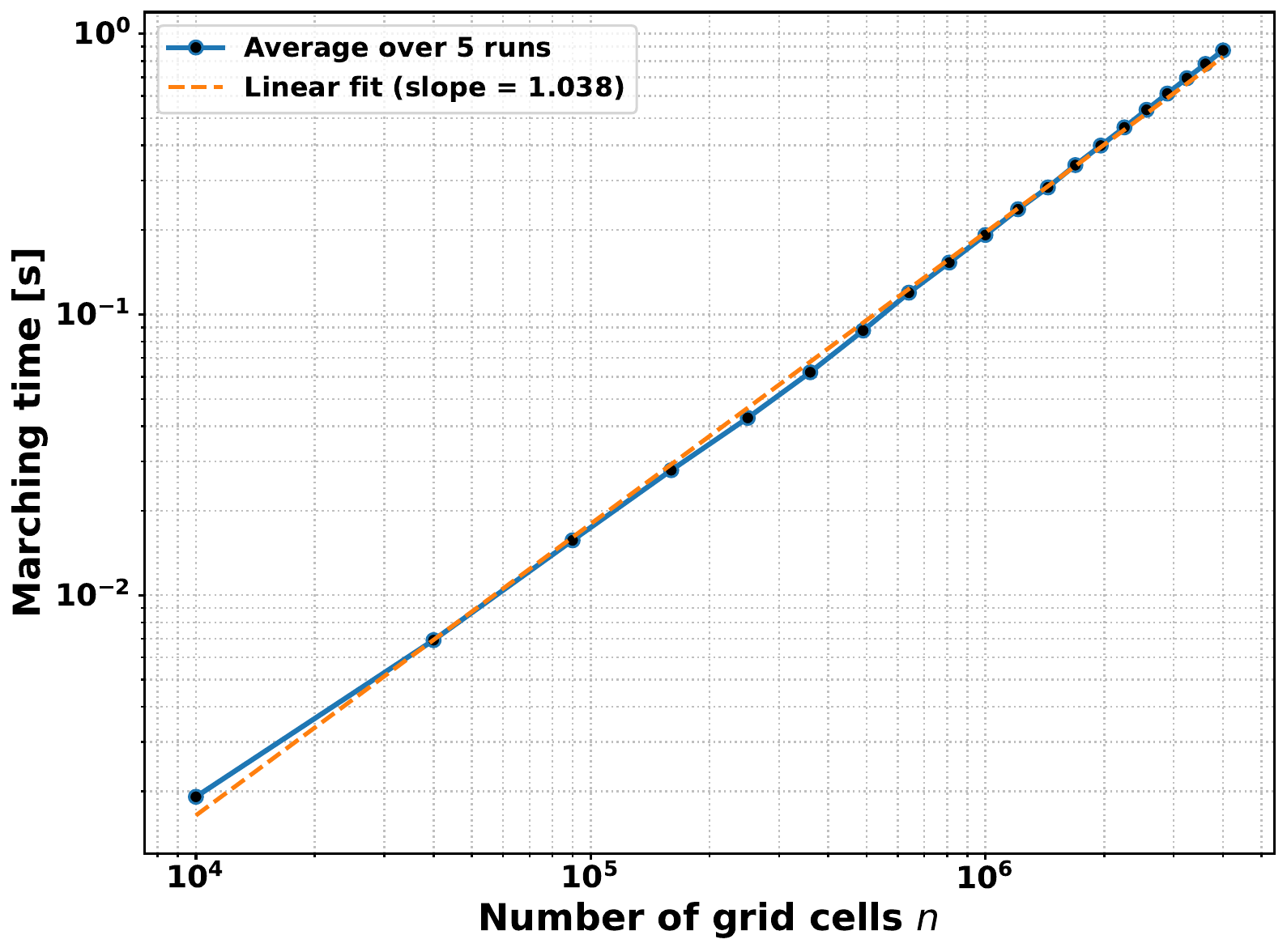}
	\caption{Scaling of Reeds--Shepp marching time with the number of grid cells $n$. The dashed line shows a linear fit in log--log space with slope $\approx 1.04$, confirming near-linear complexity.}
	\label{fig:scaling_march}
\end{figure}

\begin{figure}[t]
	\centering
	\includegraphics[width=\columnwidth]{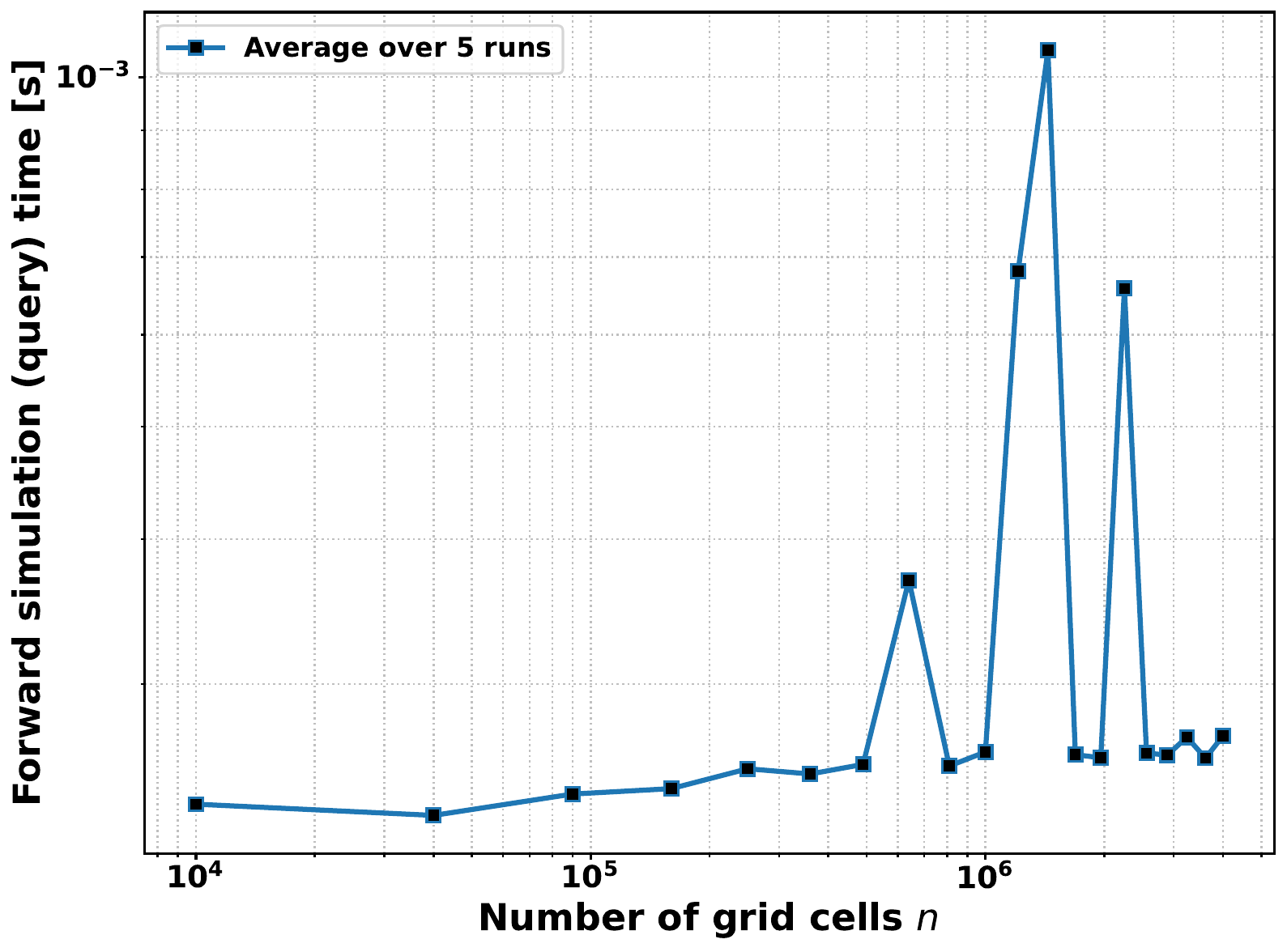}
	\caption{Scaling of Reeds--Shepp path query time with the number of grid cells $n$. The query time remains essentially constant across all map sizes, consistent with the $O(m)$ complexity of the forward simulation step.}
	\label{fig:scaling_query}
\end{figure}

Figure~\ref{fig:scaling_march} shows the resulting Reeds--Shepp marching time as a function of the number of grid cells $n$ on a log-log scale. The data follow a nearly straight line, and a linear regression in the $(\log n, \log T)$ plane yields a slope of approximately $1.04$. On the largest grid with $4 \times 10^{6}$ cells, the marching time remains on the order of tenths of a second on our test machine. These results empirically confirm the near-linear scaling predicted by the analysis in Sec.~\ref{subsec:RS_complexity} and demonstrate that the method remains practical for large-scale environments.

Figure~\ref{fig:scaling_query} reports the corresponding path query times as a function of $n$ using a semilog-$x$ plot. In contrast to the marching time, the query time exhibits no systematic growth with map size and remains on the order of $10^{-4}$\,s across all grid sizes, with small fluctuations attributable to measurement noise and system scheduling. This behavior is consistent with the $O(m)$ complexity of the forward simulation step, which depends primarily on the path length rather than the total number of grid cells.

Taken together, these experiments provide direct empirical evidence that the proposed Reeds--Shepp marching algorithm scales linearly with map size and that path queries are effectively independent of the size of the underlying grid. This complements the theoretical complexity analysis and demonstrates that the method can handle large occupancy grids typical of real robotic environments.

\section{Conclusion, Limitations, \& Future Work}\label{sec:conclusion}
In this work, we present a novel method for computing locally optimal Reeds--Shepp distances and paths in complex environments. The proposed method uses a visibility-based approach to identify directly reachable regions and places pivots that enable the vehicle to access previously unreachable areas. The optimal turning angle at each pivot is computed via a GD approach on the distance function, which models the vehicle's motion during turns. The method is implemented as a kinematically-constrained marching algorithm that simultaneously computes visibility and determines pivot-based motions. Each queried trajectory is smooth, composed of Reeds--Shepp motion primitives, and can be exported as a JSON file for integration into robotics systems. We demonstrate the effectiveness of our method in one-to-all optimal Reeds--Shepp distance computation, path generation between arbitrary configurations, and benchmarking against state-of-the-art planners. The proposed method outperforms the Smac and Hybrid $A^\ast$ planners, achieving shorter distances and more optimal paths.

Although we focus on Reeds–Shepp vehicles in this work, the marching architecture itself is more general. Extending it to Dubins vehicles (forward-only motion) amounts to using the Dubins distance function and reachable-region characterization instead of the Reeds–Shepp counterparts, while leaving the visibility-based marching, pivot placement, and path reconstruction unchanged. More specifically, this requires (i) a local distance model in free space (available in closed form, see Section~\ref{subsec:RS_distance}), (ii) a characterization of reachable vs. unreachable regions through visibility (computing the vector field for Dubins --- see Section~\ref{subsec:RS_visibility}), and (iii) a parametric description of shortest paths through pivots (similar to Reeds--Shepp --- also available, see Section~\ref{subsec:RS_distance}). More broadly, any kinematic model that admits a shortest-path structure and a local distance function could be integrated by replacing the distance-function generator and handling model-specific edge cases. We leave a systematic evaluation of these extensions to future work.

The proposed method shows promise for global path planning but has limitations. While not critical, it computes one-to-one paths more slowly than mature, optimized methods, as it is designed to determine shortest distances to all grid cells. A greedy variant could significantly improve speed, the same way $V^\ast$ significantly improves speed over VBM~\cite{ibrahim2024exact}.

Like other geometry-driven planners, the current implementation can be numerically sensitive to map noise and to certain degenerate geometric configurations, beyond the rectilinear indoor environments it has been primarily tuned and tested on (e.g., very small or highly curved obstacles, or situations where the turning radius is comparable to obstacle features). In our experiments on typical occupancy grids with mostly rectangular objects, the vast majority of pixels are handled robustly; the remaining rare edge cases are mainly due to numerical subtleties in the evaluation of transcendental, trigonometric expressions and incomplete regularization of such cases in the present prototype. These issues are implementation-level robustness aspects rather than limitations of the underlying marching formulation and will be addressed in future work.

In addition, our current implementation uses a circular envelope for collision checking, which is a conservative approximation for elongated, rectangular robots in narrow passages. Extending the implementation to orientation-dependent rectangular (or polygonal) footprints via configuration-space inflation constitutes an interesting direction for future work, along with incorporating vehicle dynamics and safety constraints into the planning process.

\section*{Acknowledgments}
The authors acknowledge that a preliminary non-peer-reviewed presentation of part of this work was given at the 44th Benelux Meeting on Systems and Control, Egmond aan Zee, The Netherlands, March 2025. The presentation was linked to a one-page abstract and only included preliminary results.

\bibliographystyle{bibtex/IEEEtran}
\bibliography{bibtex/IEEEabrv, bibtex/bibliography}

\vspace{11pt}
\begin{IEEEbiography}[{\includegraphics[width=1in,height=1.25in,clip,keepaspectratio]{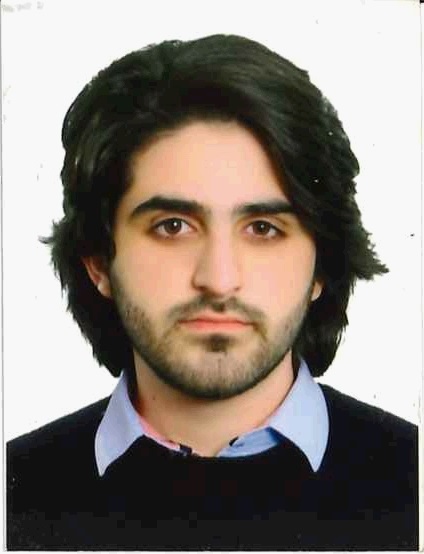}}]{Ibrahim Ibrahim}
	(Student Member, IEEE) received a B.E. in mechanical engineering from Lebanese American University, Byblos, Lebanon, in 2018, and the M.S. degree in automation and control engineering from Politecnico di Milano, Milano MI, Italy, in 2021. He was an exchange student at ETH Zürich, Zürich, Switzerland{}, in 2021. He is currently working toward the Ph.D. degree in engineering science at KU Leuven, Belgium since September 2022.

	His research interests include motion planning, navigation, and optimization for robots and autonomous ground vehicles.
\end{IEEEbiography}

\begin{IEEEbiography}[{\includegraphics[width=1in,height=1.25in,clip,keepaspectratio]{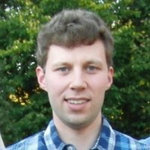}}]{Wilm Decré}
	(Member, IEEE) received the B.S., M.S., and the Ph.D. degrees in Mechanical Engineering from KU Leuven, Belgium in 2004, 2006, and 2011, respectively. He is a research manager at the Department of Mechanical Engineering of KU Leuven, Belgium.

	His research interests include sensor- and optimization-based control of robot systems, numerical optimization algorithms and applications, learning and optimal control and estimation, and real-time and embedded software design.
\end{IEEEbiography}

\begin{IEEEbiography}[{\includegraphics[width=1in,height=1.25in,clip,keepaspectratio]{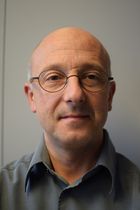}}]{Jan Swevers}
	received the M.S. degree in Electrical Engineering and the Ph.D. degree in Mechanical Engineering from KU Leuven in 1986 and 1992 respectively. He is full professor at the Department of Mechanical Engineering of KU Leuven, Belgium.

	His research interests include real-time/embedded optimization based control and iterative learning control of mechatronic systems including robotic manipulators, advanced friction modelling and compensation, optimal experiment design and identification of nonlinear mechatronic systems, and robust feedback control design for linear time-invariant and parameter-varying systems.
\end{IEEEbiography}

\vfill

\end{document}